\documentclass[twoside,11pt]{article}

\usepackage{xcolor}
\usepackage{amsmath}

\usepackage{blindtext}

\usepackage[preprint]{jmlr2e}

\usepackage{lastpage}

\firstpageno{1}

\DeclareSymbolFont{bbold}{U}{bbold}{m}{n}
\DeclareSymbolFontAlphabet{\mathbbold}{bbold}
\usepackage{bbm} 
\DeclareMathOperator*{\argmin}{arg\,min} 

\DeclareFontFamily{U}{mathx}{}
\DeclareFontShape{U}{mathx}{m}{n}{<-> mathx10}{}
\DeclareSymbolFont{mathx}{U}{mathx}{m}{n}
\DeclareMathAccent{\widecheck}{0}{mathx}{"71}

\begin{document}

\title{The Data Processing Inequality, its Gap and the Connection to Conditional Expectation}

\author{\name Raphael Sayer\email raphael.sayer@uni-tuebingen.de \\
       \addr Department of Computer Science\\
       University of Tuebingen\\
       \AND
       \name Robert C. Williamson  \\
       \addr Department of Computer Science\\
       University of Tuebingen\\
}
\editor{My editor}

\maketitle

\begin{abstract}
We provide a novel proof for the data processing inequality for $f$-divergences exploiting the homogeneity of the convex perspective transform and the partition property of $f$-divergences, showing the statement in full generality. Furthermore, we investigate the gap of the data processing inequality which can be written as an integral over one-dimensional Bregman divergences and state conditions for when the gap is zero. Moreover, we show that in a data corruption setting the gap can be written as the minimal expected Bregman loss between the (conditional expectation of the) likelihood ratio and a measurable function that has only access to the corrupted signal. In particular, we demonstrate that the minimum in the projection theorem for conditional expectation for square integrable random variables can be written as the gap of the data processing inequality between $\chi^2$-divergences. Finally, we proof the data processing inequality for sub-$\sigma$-algebras, substituting the Markov kernel condition by a conditional expectation condition, which is a strict generalization of the classical inequality. 
\end{abstract}


\section{Introduction}
The data processing inequality (DPI) is one of the most fundamental theorems in information theory. Indeed, \cite[p.20]{InformationTheoryBook} write in their exceptional treatise of the subject that the data processing inequality is "arguably the central pillar of information theory [...]". The DPI basically formalizes the intuitive notion that a signal can never become better by corruption and is responsible for the prominent position of $f$-divergences among the vast amount of divergences and measures of information. The proof of the DPI usually uses an argument that lifts the divergences to the product space and then steps down to the corrupted space. We can avoid that altogether by using the representation in terms of the perspective transform and then exploiting its homogeneity. This results in an elegant, clear and simple proof. To show the claim in full generality we make use of the $f$-divergence's property that they can be represented in terms of finite measurable partitions. However, the DPI does not hold for all commonly used divergences. A prominent example being the Bregman divergences, which for instance contain the squared error loss and the KL divergence, and that do not satisfy the DPI (except for KL divergence). Nevertheless they are an interesting class of divergences to study due to their natural connection to proper losses and their property to elicit the conditional expectation (which we extend to weaker integrability assumptions and the non-differentiable case). \cite{DPIGap} has shown that the DPI gap for $f$-divergences can be expressed in terms of an integral over one dimensional Bregman divergences. Intuitively the DPI gap can be understood as the irreducible error, that is, the loss of information, when corrupting given data by a Markov kernel. We generalize the results of the aforementioned paper and then investigate conditions under which the gap is zero. Furthermore, exploiting the properties of Bregman divergences to elicit the conditional mean, we can rephrase the gap as an optimization problem. In particular, since the squared error loss is a Bregman divergence, we can show that the minimum in the projection theorem for conditional expectation is given by the DPI gap of $\chi^2$-divergences. In the last section, we study the connection between sub-$\sigma$-algebras and the DPI. In particular, we show that the classical DPI, which is presented using a Markov kernel, can be generalized to a setting where we can replace the Markov kernel condition by a conditional expectation condition and then show the DPI w.r.t. sub-$\sigma$-algebras without any kernel.

\section{$f$-Divergences and Bregman Divergences}
Divergences are usually understood to be functions that measure the "distance" or dissimilarity between two probability distributions.
In this section we want to look at two different types of divergences that are of importance for different reasons: First, the $f$-divergences that satisfy the data processing inequality and are therefore commonly regarded as measures of information and, second, the Bregman divergences, which do not satisfy the data processing inequality in general but owe their significance to their geometric form. We begin with a basic definition of divergences.
\begin{definition}[Divergence]
\label{Def:Divergence}
    Let $(\mathcal{X}, \Sigma_{\mathcal{X}})$ be a measurable space and $\Delta=\Delta(\mathcal{X}, \Sigma_{\mathcal{X}})$ the set of all probability measures. Then, we call a function $d:\Delta\times\Delta\rightarrow \bar{\mathbb{R}}$ a divergence if 
    \begin{itemize}
        \item[1.)] $d(x, y)\geq 0, \quad \text{for all } x, y\in\mathcal{X}$
        \item[2.)] $d(x, y) =0$ \text{if and only if} $x=y$ 
    \end{itemize}
\end{definition}

\subsection{$f$-Divergence}
$f$-divergences are a central pillar of a modern approach to information theory as put forward by \cite{InformationTheoryBook}. They were introduced independently by \cite{csiszar1967f-divergence} and \cite{Ali_Silvey_f-divergence} as a generalization of the KL divergence and are defined as
\begin{definition}[$f$-Divergence]
    Let $P, Q$ be probability measures on the space $(\mathcal{X}, \mathcal{F})$. Let $f:(0, \infty)\rightarrow \mathbb{R}$ be a convex function with $f(1)=0$. Then, if $P\ll Q$, the Radon-Nikodym derivative $dP/dQ:\mathcal{X}\rightarrow [0, \infty)$ exists and the $f$-Divergence is defined by
    \begin{align}
        D_f(P, Q):=
        \int_{\mathcal{X}} f\left(\frac{dP}{dQ}(x)\right)Q(dx).
    \end{align}
    Otherwise, if $P\not\ll Q$, we set $D_f(P, Q):=\infty$. By convention, $f(0):=\lim_{x\searrow 0} f(x)$.
\end{definition}
\begin{remark}
\label{remark:f_div_non_negative}
We remark that the demand $f(1)=0$ is adopted as a convention to ensure that the $f$-divergence is 0 whenever $P=Q$ to obtain a more distance-like behavior - although, of course, the $f$-divergence is not a distance, as it lacks symmetry in general. Moreover, $f(1)=0$ (together with the convexity of $f$) ensures the non-negativity of the $f$-divergence, since Jensen's inequality shows $D_f(P, Q)=\int f(dP/dQ)dQ\geq f\left(\int dP/dQ dQ\right)=f(1)=0$. Furthermore, for an $f$ that is strictly convex at 1\footnote{That is, for all $x, y \in [0, \infty)$ and $\lambda \in (0,1)$ such that $\lambda x+(1-\lambda)y=1$ it holds that $f(1)<\lambda f(x)+(1-\lambda)f(y)$}, $D_f(P, Q)=0$ if and only if $P=Q$. For a proof see \cite[Theorem 7.5]{InformationTheoryBook}. Thus, the $f$-divergence fulfills all requirements of definition \ref{Def:Divergence} and is thus a divergence in the sense of that definition. It is straightforward to see that $f$ and $g(x)=f(x)+c(x-1)$, $c\in\mathbb{R}$ generate the same $f$-divergence, that is, $D_f(P, Q)=D_g(P, Q)$ for all $P, Q$. Since $f$ is convex, at any interior point $x_0$ of its domain there exists a vector $v_{x_0}\in\mathbb{R}$, called a subgradient, that satisfies $f(x)\geq f(x_0)+v_{x_0}(x-x_0)$. For $x_0=1$ we get $f(x)\geq v_{1}(x-1)\iff f(x)-v_{1}(x-1)\geq0$. Thus, $g=f(x)-v_{1}(x-1)$ is non-negative and such that $D_g(P, Q)=D_f(P, Q)$ for all $P,Q$. Consequently, we can always assume $f$ to be a non-negative function. If $f$ is differentiable, then in the above considerations $v_{1}=f'(1)$, that is, $g=f(x)-f'(1)(x-1)\geq0$. Since $g$ is non-negative and $g(1)=0$ it follows that $g$ has a minimum at $x=1$ and hence $g'(1)=0$. For these reasons, it is standard to assume $f$ to be non-negative with $f'(1)=0$. For instance the generating function of the KL divergence is $f(x)=x\log x$ with $f'(x)=\log x +1$. We can instead use as well $g(x)=x\log x -x+1$ which is non-negative and generates the KL divergence as well and has derivative $f'(x)=\log x$.
\end{remark}
Another import property of $f$-divergences is that they are jointly convex, that is, that the map $(P, Q)\mapsto D_f(P, Q)$ is convex. This will be touched upon later when discussing the data processing inequality.
\\

In the event that $P$ is not absolutely continuous with respect to $Q$ we can always find a $\sigma$-finite measure on $(\mathcal{X}, \Sigma_{\mathcal{X}})$ that dominates both $P$ and $Q$ (take $\mu=\frac{1}{2}(P+Q)$) and hence the Radon-Nikodym derivatives $p=dP/d\mu$ and $q=dQ/d\mu$ exist, we can define the $f$-divergence by
\begin{align}
    D_f(P, Q):=\int_{\mathcal{X}}f\left(\frac{p(x)}{q(x)}\right)q(x)\mu(dx),
    \label{eq:f-Div_dominatingMeasure}
\end{align}
with the agreement that $f(0):=\lim_{t\searrow 0} f(t)$ and $0f(0/0)=0$ and $0f(c/0)=\lim_{t\searrow 0} tf(c/t)=c\lim_{t\searrow 0}tf(1/t)=c\lim_{s\to\infty}\frac{1}{s}f(s)=:c f'(\infty)$ for $c>0$. These limits all exist in $(-\infty, +\infty]$ by the convexity of $f$. In most cases of practical importance the dominating measure $\mu$ is either the Lebesgue measure or the counting measure. In the former case the space $\mathcal{X}$ will usually be some subset of $\mathbb{R}^n$ and $\Sigma_{\mathcal{X}}$ its associated Borel-$\sigma$-algebra. Then, the Radon-Nikodym derivatives $p$ and $q$ are simply the probability densities of $P$ and $Q$, respectively. In the latter case, i.e., when $\mu$ is the counting measure, the Radon-Nikodym derivatives $p$ and $q$ are the probability mass functions of the distributions $P$ and $Q$.

The definition in \eqref{eq:f-Div_dominatingMeasure} including the boundary cases can be more compactly written in terms of the perspective transform. 
\begin{definition}
\label{Def:Perspective_Transform}
    Let $\varphi:(0, \infty)\rightarrow \mathbb{R}$ be a convex function. Extend $\varphi$ to zero via $\varphi(0):=\lim_{t\searrow 0} \varphi(t)$, where the limit exists in $(-\infty, +\infty]$. Then we define its perspective $\check{\varphi}:[0, \infty)\times[0, \infty)\rightarrow (-\infty, +\infty]$ via
\begin{align}
    \check{\varphi}(x, y):=\begin{cases}
        y \varphi(x/y), \quad  &x,y >0\\
        0,  &x=y=0\\
        y \lim_{t\searrow 0} \varphi(t), \quad &x=0, y>0\\
        x\lim_{t\searrow 0}t\varphi(1/t), \quad & x>0, y=0.
    \end{cases}
    \label{eq:perspective_Def}
\end{align}
\end{definition}
The limit $\lim_{t\searrow 0}t\varphi(1/t)=\lim_{s\to\infty}\frac{1}{s}\varphi(s):=\varphi'(\infty)$ exists in $(-\infty, +\infty]$.
Equation \eqref{eq:f-Div_dominatingMeasure} then becomes
\begin{align}
    D_f(P, Q) = \int\check{f}(p, q)d\mu.
\end{align}
The perspective transform has some nice properties: If $\varphi$ is convex, then $\check{\varphi}$ is jointly convex. Furthermore, the perspective transform is jointly measurable and positively homogeneous, that is, $\check{\varphi}(\alpha x, \alpha y)=\alpha \check{\varphi}(x, y)$ for $\alpha>0$. If $\alpha=0$ then by definition, the perspective is also 0. This homogeneity will be key in our novel proof of the data processing inequality later on. The representation of the $f$-divergence in terms of the perspective also reveals that it is invariant with respect to the chosen dominating measure $\mu$. To see this, let $\nu$ be another $\sigma$-finite measure with $\mu\ll\nu$. Then
\begin{align}
    D_f(P, Q) &= \int\check{f}\left(\frac{dP}{d\mu}, \frac{dQ}{d\mu}\right)d\mu\nonumber\\
    &=\int\check{f}\left(\frac{dP}{d\mu}, \frac{dQ}{d\mu}\right)\frac{d\mu}{d\nu}d\nu\nonumber\\
    &=\int\check{f}\left(\frac{dP}{d\mu}\frac{d\mu}{d\nu}, \frac{dQ}{d\mu}\frac{d\mu}{d\nu}\right)d\nu\nonumber\\
    &=\int\check{f}\left(\frac{dP}{d\nu}, \frac{dQ}{d\nu}\right)d\nu\nonumber.
\end{align}
We now make some preparations for the proof of the data processing inequality. First we need the following definition:
\begin{definition}[Markov kernel]
    Let $(\mathcal{X}, \Sigma_{\mathcal{X}})$ and $(\mathcal{Z}, \Sigma_{\mathcal{Z}})$ be measurable spaces. Then a map $K:\Sigma_{\mathcal{Z}}\times\mathcal{X}\rightarrow[0, 1]$ is called a Markov kernel if 
    \begin{itemize}
        \item [1.)] for every $A\in\Sigma_{\mathcal{Z}}$, the map $x\mapsto K(A, x)$ is $\Sigma_{\mathcal{X}}$-$\mathcal{B}$([0,1])-measurable
        \item [2.)] for every $x\in\mathcal{X}$, the map $A\mapsto K(A, x)$ is a probability measure.
    \end{itemize}
    We will also call this a Markov kernel from $(\mathcal{X}, \Sigma_{\mathcal{X}})$ to $(\mathcal{Z}, \Sigma_{\mathcal{Z}})$.
\end{definition}
For a Markov kernel $K$ from $(\mathcal{X}, \Sigma_{\mathcal{X}})$ to $(\mathcal{Z}, \Sigma_{\mathcal{Z}})$ and a measure $\mu$ on $(\mathcal{X}, \Sigma_{\mathcal{X}})$, we can define a new measure on $(\mathcal{Z}, \Sigma_{\mathcal{Z}})$ via 
\begin{align}
    \mu K(B):=\int_{\mathcal{X}}K(B, x)\mu(dx), \quad B\in\Sigma_{\mathcal{Z}}.
\end{align}
It is clear that if $\mu$ is a probability measure, then $\mu K$ is also a probability measure.

Since the classical Jensen inequality (also for multivariate random variables as in, e.g., \cite[Lemma 1, p.76]{fergusonMathematicalStatistics}) is only defined for random variables taking finite values and for integration against a probability measure, we need the following lemma.
\begin{lemma}[Jensen's inequality for the perspective transform]
\label{lemma:Jensen_inequality_for_perspective}
    Let $(\mathcal{X}, \Sigma_{\mathcal{X}}, \mu)$ be a measure space and $\varphi:(0, \infty)\to\mathbb{R}$ convex. Let $g_1, g_2:\mathcal{X}\to[0, \infty)$ be measurable functions with $\int g_1 d\mu<\infty$ and $\int g_2d\mu<\infty$. Then, $\check{\varphi}(g_1, g_2):\mathcal{X}\to (-\infty, +\infty]$ is measurable, $\int \check{\varphi}(g_1, g_2)d\mu$ is well defined with values in $(-\infty, +\infty]$ and it holds
    \begin{align}
        \check{\varphi}\left(\int g_1 d\mu, \int g_2 d\mu\right)\leq\int \check{\varphi}(g_1, g_2)d\mu.
    \end{align}
\end{lemma}
The proof can be found in appendix \ref{Proof:lemma:Jensen_inequality_for_perspective}.
Finally we need the following well known property of $f$-divergences see for instance \cite{gilardoni2009gel, Liese_Vajda_2006, InformationTheoryBook}.
\begin{proposition}
\label{prop:f-divergence-supremum-of-finite-space}
    Let $P, Q$ be probability measures on $(\mathcal{X}, \Sigma_{\mathcal{X}})$ and let $f:(0, \infty)\to\mathbb{R}$ be convex with the usual definition of the boundary cases for $f$-divergences. Let $E=\{E_1, ..., E_{n_E}\}$ be a $\Sigma_{\mathcal{X}}$-measurable partition, i.e., $E_i\cap E_j=\emptyset$ for $i\neq j$, $\mathcal{X}=\cup_{i=1}^{n_E} E_i$ and $E_i\in\Sigma_{\mathcal{X}}$ for every $i$. Furthermore, consider the random variable $\pi_E:\mathcal{X}\rightarrow E$ defined by $\pi_E(x)=E_i$ for $x\in E_i$, $i=1, ..., n_E$. Then its pushforward measure $P_{\pi_E}$ is a discrete probability measure on $(E, \mathfrak{P}(E))$\footnote{Let $A$ be a subset of $E$, that is $A=\{E_{i_1}, ..., E_{i_k}\}$, then, $P_{\pi_E}(A)=P(\{x\in\mathcal{X}:\pi_E(x)\in A\})=P(E_{i_1}\dot{\cup}...\dot{\cup}E_{i_k})=\sum_{E_i\in A} P(E_i)$ and thus, in particular, $p_{\pi_E}(\{E_i\})=P_{\pi_E}(\{E_i\})=P(\pi_E\in \{E_i\})=P(E_i)$} with probability mass function $p_{\pi_E}(\{E_i\})=P(E_i)$. Then, 
    \begin{align}
        D_f(P, Q)&=\sup_{E\in\mathcal{E}}\sum_{i=1}^{n_E} Q(E_i)f\left(\frac{P(E_i)}{Q(E_i)}\right)\nonumber\\
        &=\sup_{E\in\mathcal{E}}\sum_{i=1}^{n_E} q_{\pi_E}(\{E_i\})f\left(\frac{p_{\pi_E}(\{E_i\})}{q_{\pi_E}(\{E_i\})}\right)=\sup_{E\in\mathcal{E}}D_f(P_{\pi_E}, Q_{\pi_E}),
    \end{align}
    where the supremum is over the set $\mathcal{E}$ of all finite $\Sigma_{\mathcal{X}}$-measurable partitions.
\end{proposition}
The proof is provided in appendix \ref{proof:prop:f-divergence-supremum-of-finite-space}

\begin{theorem}[Data Processing Inequality]
\label{theorem:DPI_f_divergence}
    Let $(\mathcal{X}, \Sigma_{\mathcal{X}})$ and $(\mathcal{Z}, \Sigma_{\mathcal{Z}})$ be measurable spaces. Let $P, Q$ be probability measures on $(\mathcal{X}, \Sigma_{\mathcal{X}})$ and $\mu$ a $\sigma$-finite measure with $P, Q\ll\mu$. Furthermore, consider a Markov Kernel $K:\Sigma_{\mathcal{Z}}\times\mathcal{X}\rightarrow [0,1]$ and let $P K(B):=\int_{\mathcal{X}} K(B, x)P(dx)$ for all $B\in\Sigma_{\mathcal{Z}}$ and likewise we define $QK$. Then,
    \begin{align}
        D_f(PK, QK)\leq D_f(P, Q).
        \label{eq:DPI_inequality}
    \end{align}
\end{theorem}

\begin{proof}
    Let $\mu$ be a $\sigma$-finite measure with $P, Q\ll\mu$ and let $p, q$ be versions of $dP/d\mu$ and $dQ/d\mu$, respectively, taking values in $[0, \infty)$. Fix a finite measurable partition $\{B_1, ..., B_n\}$ of $\mathcal{Z}$. For each $i$, the functions $g_1:= p\, K(B_i, \cdot)$ and $g_2:= q\, K(B_i, \cdot)$ are measurable and non-negative. Furthermore, 
    $\int_{\mathcal{X}}g_1d\mu=\int_{\mathcal{X}}K(B_i, x)P(dx)=PK(B_i)\leq 1$ and likewise, $\int_{\mathcal{X}}g_2d\mu=\int_{\mathcal{X}}K(B_i, x)Q(dx)=QK(B_i)\leq 1$. Thus, invoking Jensen's inequality for the perspective, lemma \ref{lemma:Jensen_inequality_for_perspective}, with these so-defined $g_1$ and $g_2$ gives 
    \begin{align}
        \check{f}(PK(B_i), QK(B_i))&\leq \int_{\mathcal{X}}\check{f}(p(x)\, K(B_i, x), q(x)\, K(B_i, x))\mu(dx)\nonumber\\&=\int_{\mathcal{X}} K(B_i, x)\check{f}(p(x), q(x))\mu(dx)\nonumber,
    \end{align}
     where the equality is due to the positive homogeneity of the perspective for $K(B_i, x)>0$ and due to $\check{f}(0,0)=0$ for $K(B_i, x)=0$. Since $\check{f}$ takes values in $(-\infty, +\infty]$, so does the LHS of the above inequality. The RHS of the above inequality also takes values in $(-\infty, +\infty]$ since $\int\check{f}(p, q)d\mu\in (-\infty, +\infty]$ by lemma \ref{lemma:Jensen_inequality_for_perspective}. Consequently, no undefined expressions of the form $\infty-\infty$ can occur when we sum over the sets in the partition, and we get
     \begin{align}
         \sum_{i=1}^n\check{f}(PK(B_i), QK(B_i))&\leq \sum_{i=1}^n\int_{\mathcal{X}} K(B_i, x)\check{f}(p(x), q(x))\mu(dx)\nonumber\\
         &=\int_{\mathcal{X}}\underbrace{\sum_{i=1}^n K(B_i, x)}_{=K(\mathcal{Z}, x)=1}\check{f}(p(x), q(x))\mu(dx)\nonumber\\
         &=\int_{\mathcal{X}}\check{f}(p(x), q(x))\mu(dx)\nonumber.
     \end{align}
     The interchange of the finite sum and integral is allowed since we can split the integral into positive and negative parts, the latter of which is finite since  $\int\check{f}(p, q)d\mu\in (-\infty, +\infty]$. The partition $\{B_1, ..., B_n\}$ was arbitrary and taking the supremum over all finite measurable partitions of $\mathcal{Z}$ and applying proposition \ref{prop:f-divergence-supremum-of-finite-space} to $PK$ and $QK$ leads to
     \begin{align}
         D_f(PK, QK)&=\sup\sum_{i=1}^n\check{f}(PK(B_i), QK(B_i))\nonumber\\
         &\leq \int_{\mathcal{X}}\check{f}(p(x), q(x))\mu(dx)\nonumber\\
         &=D_f(P, Q).
     \end{align}
\end{proof}
The great importance of the DPI as a mathematical concept stems from the fact that it makes the intuition mathematically precise that the information content can at most stay constant after processing or transforming the data. For instance, if we have a dataset $X$ and want to test for hypotheses $P_{\theta_0}$ and $P_{\theta_1}$ and we summarize $X$ into a statistics $T(X)$ via the Markov kernel $K=\delta_T$ then the DPI gives $D_f(P_{\theta_0}, P_{\theta_1})\leq D_f(KP_{\theta_0}, KP_{\theta_1})$ and hence tells us that after processing the distributions will be more difficult to distinguish as before and hence any statistical test or inference will perform worse (or at best equally good) on the summarized dataset as on the original dataset. If $K$ is a sufficient kernel (and hence $T$ is a sufficient statistics) the DPI will hold with an equality and hence sufficient statistics summarize data without loss of information

\begin{example}[Data Corruption]
\label{ex:DataCorruption}
    In machine learning we encounter the data processing inequality often in terms of data corruption. Then, we usually assume an underlying probability space $(\Omega, \mathcal{A}, P)$, a feature space $(\mathcal{X}, \Sigma_{\mathcal{X}})$, a corrupted feature space $(\Tilde{\mathcal{X}}, \Sigma_{\Tilde{\mathcal{X}}})$ a feature random variable $X:\Omega\rightarrow \mathcal{X}$ and corrupted feature random variable $\Tilde{X}:\Omega\rightarrow\Tilde{\mathcal{X}}$. Furthermore, we have a regular conditional distribution $P_{\Tilde{X}|X}:\mathcal{X}\times\Tilde{\mathcal{F}}\rightarrow [0,1] $ connecting the true and corrupted feature space via $P_{\Tilde{X}}(\Tilde{A})=\int_{\mathcal{X}}P_{\Tilde{X}|X=x}(\Tilde{A})P_X(dx)$. Then, with another probability measure $Q$ on $(\Omega, \mathcal{A})$ and $Q_{\Tilde{X}}(\Tilde{A})=\int_{\mathcal{X}}P_{\Tilde{X}|X=x}(\Tilde{A})Q_X(dx)$ we get
$D_f(P_{\Tilde{X}}, Q_{\Tilde{X}})\leq D_f(P, Q)$.
\end{example}

\begin{remark}[Data processing inequality for non-$f$-Divergences]
\label{remark:DPI_f_Divergence}
Note, that even though the data processing theorem is tightly connected to $f$-divergences, it can also be satisfied by quantities that are no $f$-divergences. To see this, consider a monotonically increasing $\psi:\mathbb{R}\rightarrow \mathbb{R}$, that is, $x\leq y \implies \psi(x)\leq \psi(y)$.
Hence, we see that
\begin{align}
    D_f(P, Q)\geq D_f(PK, QK)\implies  \psi(D_f(P, Q)) \geq \psi(D_f(PK, QK)),
\end{align}
for all $P, Q$ and all Markov kernels $K$. Choosing $\psi$ such that $(P, Q)\mapsto\psi(D_f(P, Q))$ is not convex means that $\psi(D_f(P, Q))$ cannot be an $f$-divergence anymore. For instance, the Renyi divergence is for parameter $\alpha=2$ a monotone transformation of the $\chi^2$ divergence, however, it is only jointly convex for $\alpha\in [0,1]$ (the Renyi divergence is jointly quasi-convex though) \cite{RenyiDivergence}.
However, there are even divergences satisfying the data processing inequality that are not monotone transformations of $f$-divergences. For an example see \cite[section 5]{ArimotoChannelCodingConverse}. On a finite space $\mathcal{X}$ a divergence of the form $\sum_{i=1}^n \delta(p_i, q_i)$ with $\delta:[0,1]^2\rightarrow(-\infty, \infty]$ and finite on $(0, 1]^2$ satisfies the data processing inequality if and only if it is the $f$-divergence, see \cite[Theorem 1]{Pardo_Vajda_1997}. Confer also in \cite[Remark 7.5]{InformationTheoryBook}.
\end{remark}

\subsection{Bregman Divergence}
We now switch our focus to Bregman divergences which were first introduced by \cite{BregmanDivergence}. Even though they do not generally satisfy a data processing inequality they are still a very interesting object to study, since they keep appearing in many different contexts. For instance, in machine learning they are a widely used class of loss functions, subsuming for instance the squared error loss, the squared Mahalonobis distance or the KL divergence. They are also intimately connected to proper scoring rules since every scoring rule on a finite space can be shown to be related to what we will later define as a generalized Bregman divergence. Of great interest for us in this paper is that the gap of the data processing inequality of $f$-divergences can be described in terms of a Bregman divergence. Let us now first give a formal definition. 
\begin{definition}[Bregman Divergence]\label{Def:BregmanDivergence}
    Let $U\subseteq \mathbb{R}^n$ be an open convex set and let $\phi:U\rightarrow \mathbb{R}$ be a convex and differentiable function. We define the Bregman divergence $B_{\phi}:U\times U \rightarrow [0, \infty)$ as:
    \begin{align}
        B_{\phi}(x, x_0):=\phi(x)-\phi(x_0)-\langle x-x_0, \nabla\phi(x_0)\rangle
        \label{eq:DefBregmanDivergence}
    \end{align}
\end{definition}
Some authors use different assumptions on the convex function $\phi$ and its domain. For instance \cite{BregmanDivergence} or \cite{BanerjeeClustering} require the function $\phi$ to be strictly convex, which is preferred by them since it leads to uniqueness of minimizers as we shall see later. Bregman divergences are convex in their first argument, but not necessarily in the second. There is also a distinction to be made between the stronger notion of joint convexity, which means that $(x, x_0)\mapsto B_{\phi}(x, x_0)$ is convex and the weaker notion of separate convexity which demands that $x_0\mapsto B_{\phi}(x, x_0)$ is convex for any fixed $x\in U\subseteq\mathbb{R}^n$ (this is always implied by joint convexity). \cite{JointAndSeparateConvexity} have investigated the conditions for joint and separate convexity for Bregman divergences in detail. For instance, if $\phi$ is three times continuously differentiable and the Hessian $H:=\nabla^2\phi$ is positive definite on $U$, then $B_{\phi}$ is jointly convex if and only if $H^{-1}$ is concave. In the same paper they show that for $U\subseteq\mathbb{R}$, $B_{\phi}$ is jointly convex if and only if $\phi''>0$ and $1/\phi''$ is concave.

In one dimension, so when $n=1$, the convex and open subsets are precisely the open intervals $I\subseteq\mathbb{R}$. 
Therefore, the Bregman divergence in one dimension is the function $d_{\phi}:I\times I\rightarrow [0, \infty)$ given by
\begin{align}
     d_{\phi}(x, x_0):=\phi(x)-\phi(x_0)- (x-x_0) \phi'(x_0).
        \label{eq:DefBregmanDivergence1D}
\end{align}
This is required in order to define an import special case:
\begin{definition}[separable Bregman divergence]
    Let $I\subseteq \mathbb{R}$ be an open interval and $\psi:I\rightarrow \mathbb{R}$ convex and differentiable. We denote by $I_n := I \times I \times ... \times I=\Pi_{i=1}^n I_i\subseteq \mathbb{R}^n$. Then the separable Bregman divergence (or decomposable Bregman divergence) $B_{\psi}^s :I_n\times I_n\rightarrow [0, \infty) $ is defined by
    \begin{align}
        B_{\psi}^s(x, y):=\sum_{i=1}^n (\psi (x_i) - \psi(y_i)-(x_i-y_i)\psi'(y_i)) = \sum_{i=1}^n d_{\psi}(x_i, y_i),
        \label{eq:DefSeparableBregmanDiv}
    \end{align}
    where $d_\psi$ is the one dimensional Bregman divergence as defined in \eqref{eq:DefBregmanDivergence1D}.
\end{definition}
In words, a separable Bregman divergence between arguments $x$ and $y$ is a sum of one dimensional Bregman divergences between the components of $x$ and $y$. Any separable Bregman divergence is, in fact, a Bregman divergence as defined in Definition \ref{Def:BregmanDivergence}:
\begin{align}
    B_{\psi}^s(x, y)&=\sum_{i=1}^n (\psi (x_i) - \psi(y_i)-(x_i-y_i)\psi'(y_i))\nonumber\\
    &=\sum_{i=1}^n \psi(x_i) - \sum_{i=1}^n\psi(y_i) - \sum_{i=1}^n (x_i - y_i)\psi'(y_i)\\
    &=\phi(x) - \phi(y) - \langle (x-y), \nabla\phi(y)\rangle = B_{\phi}(x, y).
\end{align}
Here, we have used that $\phi(x):=\sum_{i=1}^n \psi(x_i)$ is convex and differentiable since sums of convex (resp. differentiable) functions are convex (resp. differentiable). Furthermore we can identify $\frac{\partial}{\partial x_i}\phi(x)=\psi'(x_i)$. The most important example of a separable Bregman divergence is the KL divergence with $\psi(p)=p\log p$.

Bregman divergences are defined as some type of "distance"\footnote{We write distance in quotation marks since Bregman divergences are not symmetric and hence cannot be a distance.} between vectors in $\mathbb{R}^n$.
Their usefulness for machine learning and statistics then stems from the fact that that we can identify probability mass functions (pmf's) with $n$-dimensional vectors from the probability simplex and thus we can use Bregman divergences as dissimilarity measures between (discrete) distributions. One caveat is that we thus essentially are not working on all of $\mathbb{R}^n$ but only on the simplex $\Delta^{n-1}$, which however, has empty interior. For that reason we consider only pmf's from the relative interior when working with Bregman divergences. For an extensive discussion see remark \ref{remark:Relative_Interior}. 

Since we are particularly interested in the data processing inequality, we will have a closer look at the Bregman divergence in the context of a data processing inequality.
\begin{remark}[Data processing inequality]
\label{remark:DPI_for_Bregman_Divergence}
    For Bregman divergences \cite{Pardo_Vajda_1997} have investigated the conditions under which the DPI holds for separable Bregman divergences as defined in equation \eqref{eq:DefSeparableBregmanDiv} for discrete distributions on a finite set. More precisely, they consider $\mathcal{X}=\{1, 2, ..,n\}$ and probability mass functions $p=(p_1, p_2, ..., p_n)\in\Delta^{n-1}\subseteq\mathbb{R}^n$. They have found that a separable Bregman divergence $\sum_{i=1}^n d_{\psi}(p_i, q_i)$ satisfies the DPI if and only if $d_{\psi}(p_i, q_i)=\psi(p_i)-\psi(q_i)-(p_i-q_i)\psi'(q_i)$ is jointly convex and is homogeneous in the sense of $d_{\psi}(t p_i, t q_i)=t d_{\psi}(p_i, q_i)$ for $t>0$ and $0<p_i, q_i\leq\min\{1, 1/t\}$. In that case the Bregman divergence is equal to an $f$-divergence defined by $f(t)=\psi(t)-\psi'(1)(t-1)-\psi(1)$ (Theorem 4). It has since been proven that the KL divergence and reverse KL divergence are the unique divergences that are both $f$-divergences and Bregman divergences \cite{InformationBottleneckRevisited}\cite{AlphaDivergence_fDivergence_BregmanDivergence}. Thus, the KL and reverse KL divergence are the only separable Bregman divergences satisfying the data processing inequality. 
    
    It was later noted by \cite{The_Curious_Case_of_the_Binary_Alphabet} that this holds only true for $n\geq 3$. In particular consider $f(t)=\frac{1}{2}|t-1]$ which is the generator of the variational divergence $D_{TV}(P, Q)=\sum_{i=1}^n |p_i-q_i|$. For a binary alphabet $n=2$, $D_{TV}(P, Q)=\frac{1}{2}(|p-q|+|(1-p)-(1-q)|)=|p-q|$, where $P=(p, (1-p))$ and $Q=(q, (1-q))$. Next consider the function $g(x)=x^2$ which is non-decreasing on the non-negative reals. Since $D_{TV}(P, Q)$ satisfies the DPI, so does $g(D_{TV}(P, Q))$ (see also remark \ref{remark:DPI_f_Divergence}). We compute (for the binary case) $g(D_{TV}(P, Q))=|p-q|^2$, which is a Bregman divergence. In fact it is the Bregman divergence associated with the proper loss known as Brier score (the squared error loss in the binary case). It follows that for $n=2$ there do exist examples of (separable) Bregman divergences that do satisfy the data processing inequality. This implies that multiclass classification is not simply an extension of binary classification to more than two classes but that binary classification behaves fundamentally different than multiclass classification with respect to certain properties such as the data processing inequality.

    In that same paper, \cite{The_Curious_Case_of_the_Binary_Alphabet} consider a property they call sufficiency which is implied by the DPI and generally weaker. They show that for $n\geq3$ any Bregman divergence (not necessarily separable) that satisfies this sufficiency property is equal to the KL divergence (up to a non-negative multiplicative factor). Thus, consider a Bregman divergence that satisfies the DPI which implies that it also satisfies the sufficiency condition and hence, by the aforementioned result, this Bregman divergence is (a non-negative multiple of) the KL divergence. It follows the the non-negative multiples of the KL divergence are the only Bregman divergences that satisfy the DPI (for $n\geq 3$). Note, that this means that for $n\geq 3$ and every possible choice of $\phi$ with $D_\phi\neq c \, D_{KL}$, there exists at least one triple $P, Q, K$, such that $B_{\phi}(PK, QK)> B_{\phi}(P, Q)$.
\end{remark}

We now aim for a more general definition of Bregman divergences that do not rely on differentiability of the convex function $\phi$. To this end we recall a well known characterization of convex differentiable functions: A differentiable function $\phi:U\rightarrow \mathbb{R}$ on an open convex subset $U\subseteq \mathbb{R}^n$ is convex if and only if 
\begin{align}
    \phi(x) \geq \phi(x_0) + \langle \nabla \phi(x_0), x-x_0 \rangle, \quad \forall x_0\in \textup{int}(U), \forall x \in U.
    \label{eq:DiffConvexFunctionCharacterization}
\end{align}
As a direct consequence, we obtain that the Bregman Divergence \eqref{eq:DefBregmanDivergence} obeys $B_{\phi}(x, x_0)\geq 0$. Moreover, it is clear from the definition, that $B_{\phi}(x, x_0)=0$ if $x=x_0$. If $\phi$ is even strictly convex then the inequality in \eqref{eq:DiffConvexFunctionCharacterization} is strict for all $x\neq x_0$ and hence $B_{\phi}(x, x_0)=0$ if and only if $x=x_0$. Thus in case of strictly convex $\phi$ the Bregman divergence is a divergence according to definition \ref{Def:Divergence}. Equation \eqref{eq:DiffConvexFunctionCharacterization} also allows to interpret the Bregman divergence geometrically: $t_{x_0}(x):=\phi(x_0) + \langle \nabla \phi(x_0), x-x_0 \rangle$ is the tangent of $\phi$ in $x_0$ and equation \eqref{eq:DiffConvexFunctionCharacterization} tells us that this tangent will always be below the graph of $\phi$. Moreover, from the definition of the Bregman divergence, we see that $B_{\phi}(x, x_0)$ is the difference between $\phi$ evaluated at $x$ and the tangent of $\phi$ in $x_0$ evaluated at $x$, that is, $t_{x_0}(x)$.

Characterization \ref{eq:DiffConvexFunctionCharacterization} suggests the following definition for non-differentiable convex functions:
\begin{definition}[Subgradient and Subdifferential]
    Let $\phi:U\rightarrow \mathbb{R}$ be a convex function on the convex set $U\subseteq \mathbb{R}^n$ (not necessarily open). A vector $v\in \mathbb{R}^n$ is called a subgradient of $\phi$ at $x_0 \in U$ if
    \begin{align}
        \phi(x) \geq \phi(x_0) + \langle v, x-x_0 \rangle \quad \forall x \in U.
    \end{align}
    The collection of all subgradients $\partial \phi(x_0)$ of $\phi$ at $x_0$ is called the subdifferential of $\phi$ at $x_0$.
\end{definition}
The definition says that for all fixed $x_0$ the affine sub-tangent $s(x):= \phi(x_0) + \langle v, x-x_0\rangle$ always lies below the graph of $\phi$. While differentiablility is a local property, subdifferentiability is a global one: For instance, it holds that a point $x\in\mathbb{R}^n$ is a global minimizer of a convex function $\phi:\mathbb{R}^n\rightarrow \mathbb{R}$ if and only if $0\in\partial \phi(x)$. Another visual interpretation of the subdifferential is that the hyperplane defined by the normal vector $(v, -1)$ supports the convex set $\text{epi}(\phi)$ at $(x_0, \phi(x_0))$. Moreover, differentiability is only defined for functions defined on an open set, while subgradients do not require the support of the function to be open. The definition of the subgradient leads to the following generalization of Bregman divergences:
\begin{definition}[Generalized Bregman Divergence]
     Let $U\subseteq \mathbb{R}^n$ be an open convex set and let $\phi:U\rightarrow \mathbb{R}$ be a convex function. We define the generalized Bregman divergence $B:U\times U \rightarrow [0, \infty)$ by:
    \begin{align}
        B_{\phi}(x, x_0):=\phi(x)-\phi(x_0)-\langle x-x_0, v\rangle,
        \label{eq:DefGeneralizedBregmanDivergence}
    \end{align}
    where $v$ is a subgradient of $\phi$ at $x_0\in U$.
\end{definition}
\begin{remark}
    In the definition of the Bregman divergence, we require $U$ to be open since we need the Bregman divergence to be differentiable in the second argument. Therefore, we could have also defined the Bregman divergence on the set $A\times\mathring{A}$, where $\mathring{A}$ is the interior of the not necessarily open set $A\subseteq\mathbb{R}^n$. For the definition of the generalized Bregman divergence we would not necessarily need an open set, however, this assumption guarantees the existence of a subgradient at any point $x\in U$ and furthermore this implies that the Bregman divergence is a special case of the generalized Bregman divergence for differentiable $\phi$.
\end{remark}
The following proposition is a well known result from convex analysis and states that any convex function is subdifferentiable on the interior of its domain. Hence, \eqref{eq:DefGeneralizedBregmanDivergence} is always well defined.
\begin{proposition}
    \label{prop:Subdifferential_is_nonempty}
    Let $U\subseteq \mathbb{R}^n$ be a nonempty convex set and $\phi:U\rightarrow \mathbb{R}$ a convex function. For any $x_0\in\textup{int}(U)$ the subdifferential $\partial \phi(x_0)$ is a nonempty compact convex set.
\end{proposition}
Furthermore, a convex function $\phi$ is differentiable in $x_0$ if and only if its gradient $\nabla \phi(x_0)$ is the unique subgradient at that point, i.e., if and only if $\partial \phi(x_0) = \{\nabla \phi(x_0)\}$. Hence, a generalized Bregman divergence is a Bregman divergence if and only if $\phi$ is differentiable.

We now cite an important result about Bregman divergences that we need in order to define Bregman information:
\begin{proposition}[\cite{BanerjeeClustering}]
\label{prop:MeanAsMinimizer}
    Let $(\Omega, \mathcal{A}, \mathbb{P})$ be a probability space, $U\subseteq \mathbb{R}^n$ be an open convex subset and $X:\Omega\rightarrow U$ a random variable and $\mathbb{E}[X]\in U$. Furthermore, let $B_{\phi}:U\times U\rightarrow [0, \infty)$ be a Bregman divergence. Then,
    \begin{align}
        \mathbb{E}[X] \in \arg \min_{c \in U}\mathbb{E}_{X\sim\mathbb{P}_X}[B_{\phi}(X, c)].
        \label{eq:MeanAsMinimizerObjective}
    \end{align}
    Moreover, if $\phi$ is strictly convex, $\mathbb{E}[X]$ is the unique minimizer.
\end{proposition}
A reverse result holds under some stronger conditions: Let $g:U\times U\rightarrow [0, \infty)$ be a differentiable function with continuous partial derivatives and $g(x, x)=0$ for all $x\in U$. If for all random variables $X:\Omega\rightarrow U$,  $\mathbb{E}[X] = \arg \min_{c \in U}\mathbb{E}_{X\sim\mathbb{P}_X}[g(X, c)]$ holds, then there exists a strictly convex and differentiable function $\phi:U\rightarrow \mathbb{R}$ such that $g=B_{\phi}$ is a Bregman divergence \cite[Theorem10]{BanerjeeClustering}. 
\\
Interestingly, the minimizer does not depend on $\phi$ and hence does not depend on the form of the Bregman divergence but only on the random variable, its co-domain and its distribution. 

From this property of Bregman divergences we derive another object:
\begin{definition}[Bregman Information]
\label{Def:Bregman_information}
    Let $(\Omega, \mathcal{A}, \mathbb{P})$ be a probability space, $U\subseteq \mathbb{R}^n$ be an open convex subset and $X:\Omega\rightarrow U$ a random variable with $\mathbb{E}[X]\in U$. Then we define the Bregman information by
    \begin{align}
        \mathbb{B}_{\phi}(X):=\mathbb{E}_{X\sim\mathbb{P}_X}[B_\phi(X, \mathbb{E}[X])].
    \end{align}
\end{definition}
That is, the Bregman information is the minimum value of the optimization problem in \eqref{eq:MeanAsMinimizerObjective}. In theorem \ref{theorem:CondMeanAsMinimizer} we show that the minimization property also is true for the generalized Bregman divergence and hence we may likewise define the generalized Bregman information as in definition \ref{Def:Bregman_information}.

The Bregman information appears in various different contexts, for instance, the variance $\text{Var}(X)=\mathbb{E}[(X-\mathbb{E}[X])^2]$ is a Bregman information with $B_{\phi}(u,v )=(u-v)^2$ the squared error loss. Perhaps most prominently, it describes the gap of Jensen's inequality: 
\begin{align}
    \mathbb{B}_{\phi}(X)&=\mathbb{E}[B_{\phi}(X, \mathbb{E}[X])]\nonumber\\
    &=\mathbb{E}[\phi(X)]-\phi(\mathbb{E}[X])-\mathbb{E}[\langle X-\mathbb{E}[X], \nabla\phi(\mathbb{E}[X])\rangle]\nonumber\\
    &=\mathbb{E}[\phi(X)]-\phi(\mathbb{E}[X])\geq 0.
    \label{Eq:Bregman_Info_non_negative}
\end{align}

Here we used that $\mathbb{E}[\langle X-\mathbb{E}[X], \nabla\phi(\mathbb{E}[X])\rangle]=\langle\mathbb{E}[ X-\mathbb{E}[X]], \nabla\phi(\mathbb{E}[X])\rangle=\langle\mathbb{E}[ X]-\mathbb{E}[X], \nabla\phi(\mathbb{E}[X])\rangle=0$. We can see that this computation does not rely on the properties of the gradient and thus we can swap the gradient for any vector $v\in\mathbb{R}^n$ and still obtain the same result. In particular we can swap the gradient for a subgradient (at the point $x=\mathbb{E}[X]$) and thereby swapping the Bregman information by the generalized Bregman information. \\
As a consequence of equation \ref{Eq:Bregman_Info_non_negative} we also obtain the non-negativity of the Bregman information and generalized Bregman information. \cite{BobInformationDivergenceRisk} have shown that in a binary classification setting, when choosing the convex function $\phi$ to be negative conditional Bayes risk of a proper loss and we consider the random variable $x\mapsto\mathbb{P}_{Y|X=x}$, then the Bregman information is equal to the $f$-divergence between the two class conditional probabilities and also equal to the difference between the Bayes risk of the prior and the Bayes risk of the posterior (and thus in that setting the Bregman information also satisfies the DPI).

\begin{remark}
This result motivates us to pick up the discussion on the data processing inequality again. In particular it seems to be surprising that the DPI holds for the Bregman information (under certain circumstances, explained above) while for the Bregman divergence it does not. An intuitive explanation is the following: The data processing inequality is a statement about optimal quantities. It is known that the Bayes risk, so the minimal risk satisfies the DPI, but for (non-minimal) risks the DPI will generally not hold. Likewise, mutual information can be written in terms of a difference between Bayes risks, two optimized quantities. As we have seen above, also the Bregman information can be written as a difference of Bayes risks in the event that we use random variables of the form $x\mapsto\mathbb{P}_{Y|X=x}$. 
A natural question that arises is then how the $f$-divergence fits into the picture here. The answer is that the $f$-divergence is equal to an optimal quantity, namely its variational representation, which is used, for instance in $f$-GANs (generative adversarial networks), given by $D_f(P, Q)=\sup\limits_{g:\mathcal{X}\rightarrow \textup{dom}(f^*_{\textup{ext}})}(\mathbb{E}_P[g(X)]-\mathbb{E}_Q[f^*_{\textup{ext}}(g(X))])$, where $f^*_{\textup{ext}}$ is the Fenchel-conjugate of an extension of $f$ \cite{InformationTheoryBook}. This variational form is based on the convexity of the $f$-divergence, so we should also be able to obtain such an optimized variational form of the Bregman divergence. Indeed we can obtain $D_{\phi}(p, q)=\sup_{t\in\mathbb{R}^n} (\langle t, p\rangle -\phi^*(t))-(\langle \nabla \phi (q), p\rangle-\phi^*(\nabla \phi (q)))$\footnote{this equation holds if $\phi$ is lower semicontinuous (and hence $\phi=\phi^{**}$). Otherwise, we get an additional term of the gap given by $\phi(p)-\phi^{**}(p)$ added to formula.}, thus we can see that even in the variational form we have a difference of two terms where only one of them is optimal.
\end{remark}

\section{Conditional expectation and the gap in the data processing inequality for $f$-divergences}
In this segment of the paper we have a closer look at the gap in the data processing inequality for $f$-divergences which is parameterized in terms of a one dimensional Bregman divergence. We will rephrase the expression for the DPI gap in terms of conditional expectation and thereby are able to draw a connection to the measure theoretic stance that information is modelled by sub-$\sigma$-algebras. 
\subsection{Conditional expectation as the minimum expected Bregman Divergence}

We begin by recalling the definition of conditional expectation:
\begin{definition}[Conditional Expectation]
    Let $(\Omega, \mathcal{A}, \mathbb{P})$ be a probability space, $\mathcal{C}\subseteq\mathcal{A}$ a sub-$\sigma$-algebra and let $X:\Omega\rightarrow \mathbb{R}$ be either non-negative and measurable or integrable. A random variable $\mathbb{E}[X|\mathcal{C}]:\Omega\rightarrow \mathbb{R}$ is called the conditional expectation of $X$ under the hypothesis $\mathcal{C}$ if
    \begin{itemize}
        \item[(i)] $\mathbb{E}[X|\mathcal{C}]$ is $\mathcal{C}$-measurable and
        \item[(ii)] 
            \begin{align}
                \int_{C}X(\omega)\,\mathbb{P}(d\omega) = \int_{C} \mathbb{E}[X|\mathcal{C}](\omega) \,\mathbb{P}(d\omega), \quad \textup{for all } C\in\mathcal{C}. 
            \end{align}
    \end{itemize}
\end{definition}
Given such a random variable $X$ defined as in the above definition, the conditional expectation $\mathbb{E}[X|\mathcal{C}]$ always exists and is unique up to almost sure equality, for a proof see for instance \cite{BauerProbabilityTheory}. Thus, strictly speaking, we should not talk about \textit{the} conditional expectation but of \textit{a version} of the conditional expectation. Since this is of no consequence here, we will continue calling $\mathbb{E}[X|\mathcal{C}]$ the conditional expectation.

To get an intuition, it is instructive to look at the two corner cases regarding the sub-$\sigma$-algebra $\mathcal{C}\subseteq\mathcal{A}$. If $\mathcal{C}=\{\emptyset, \Omega\}$ is the trivial $\sigma$-algebra, then $\mathbb{E}[X|\mathcal{C}]=\mathbb{E}[X| \{\emptyset, \Omega\}] = \mathbb{E}[X]$ almost surely, where $\mathbb{E}[X]$ here is to be interpreted as the constant random variable $\omega \mapsto\mathbb{E}[X]$. If $\mathcal{C}=\mathcal{A}$ is the entire $\sigma$-algebra, then $\mathbb{E}[X|\mathcal{C}]=\mathbb{E}[X|\mathcal{A}]=X$ almost surely.

\begin{lemma}
\label{lemma:cond_exp_takes_values_in_U}
    Let $(\Omega, \mathcal{A}, \mathbb{P})$ be a probability space,  $\mathcal{C}\subseteq\mathcal{A}$ a sub-$\sigma$-algebra, $U\subseteq \mathbb{R}^n$ be an open convex subset. Furthermore let $Y:(\Omega, \mathcal{A})\rightarrow (U, \mathcal{B}(\mathbb{R}^n)|_{U})$ be a random variable with $\mathbb{E}|Y|<\infty$. Then, there exists a version of $\mathbb{E}[Y|\mathcal{C}]$ with values in $U$. In particular, this version is $\mathcal{C}$-$\mathcal{B}(\mathbb{R}^n)|_U$-measurable.
\end{lemma}
\begin{proof}
    Let $g$ be an arbitrary version of $\mathbb{E}[Y|\mathcal{C}]$. Then, we check the hypothesis for \cite[Theorem 1]{Pfanzagl}: $\mathbb{E}|Y_i|\leq\mathbb{E}|Y|<\infty$. $U$ is convex and open and thus in $\mathcal{B}(\mathbb{R}^n)$ and $\mathbb{P}(Y\in U)=1$. Thus, said theorem implies that $g\in U$, $\mathbb{P}$-a.s.. Since $U$ is open, $\mathbb{R}^n\setminus U$ is closed and thus in $\mathcal{B}(\mathbb{R}^n)$. Hence, the exceptional nullset $N=\{g\notin U\}=g^{-1}[\mathbb{R}^n\setminus U]\in \mathcal{C}$, since $g$ is $\mathcal{C}$-$\mathcal{B}(\mathbb{R}^n)$-measurable. We no fix any $u\in U$ and set $h:=g\, \mathbbold{1}_{N^c}+u\,\mathbbold{1}_N$. Then, $h$ is $\mathcal{C}$-measurable, since $g$ is and $N\in\mathcal{C}$. Furthermore, $g=h$, $\mathbb{P}$-a.e. and hence $h$ is a version of $\mathbb{E}[Y|\mathcal{C}]$. Finally, $h(\omega)\in U$ for every $\omega\in \Omega$.
\end{proof}

We are now in a position to state the following result which is a generalization of proposition \ref{prop:MeanAsMinimizer}. The original result is due to \cite{BanerjeeCondExp} for differentiable convex functions $\phi$. We generalize this result to non-differentiable functions and make some steps a bit more rigorous.
\begin{theorem}
\label{theorem:CondMeanAsMinimizer}
    Let $(\Omega, \mathcal{A}, \mathbb{P})$ be a probability space,  $\mathcal{C}\subseteq\mathcal{A}$ a sub-$\sigma$-algebra, $U\subseteq \mathbb{R}^n$ be an open convex subset, $\phi:U\rightarrow\mathbb{R}$ convex and $B_{\phi}:U\times U\rightarrow [0, \infty)$ the corresponding (generalized) Bregman divergence. Furthermore, we denote by $\mathcal{B}(\mathbb{R}^n)|_{U}=\{B\cap U| B\in\mathcal{B}(\mathbb{R}^n)\}$ the trace $\sigma$-algebra. We moreover consider the random variable  $Y:(\Omega, \mathcal{A})\rightarrow (U, \mathcal{B}(\mathbb{R}^n)|_{U})$ with $\mathbb{E}|Y|<\infty$ and denote by $\mathcal{M}_{\mathcal{C}}:=\{Z:(\Omega, \mathcal{C})\rightarrow (U, \mathcal{B}(\mathbb{R}^n)|_{U}):Z \textup{ measurable}\}$ the set of all $\mathcal{C}$-$\mathcal{B}(\mathbb{R}^n)|_{U}$-measurable random variables. Then, 
    \begin{align}
        \mathbb{E}[Y|\mathcal{C}] \in \argmin_{Z\in \mathcal{M}_{\mathcal{C}}}\mathbb{E}[B_{\phi}(Y, Z)],
    \end{align}
    where $\mathbb{E}[Y|\mathcal{C}]$ is a version of the conditional expectation taking values in $U$.
    If $\phi$ is strictly convex, then $\mathbb{E}[Y|\mathcal{C}]$ is the unique minimizer (up to equivalence almost everywhere) if and only if $\mathbb{E}[B_{\phi}(Y, \mathbb{E}[Y|\mathcal{C}])]<\infty$\footnote{Note, that e.g. $\mathbb{E}[\phi(Y)]<\infty$ implies $\mathbb{E}[B_{\phi}(Y, \mathbb{E}[Y|\mathcal{C}])]<\infty$.}
\end{theorem}
\begin{proof}
By lemma \ref{lemma:Gradient_and_Subgradient_measurable}, if $\phi$ is differentiable, $\nabla \phi:U\rightarrow \mathbb{R}^n$ is $\mathcal{B}(\mathbb{R}^n)|_U$-$\mathcal{B}(\mathbb{R}^n)$-measurable. Furthermore, also by lemma \ref{lemma:Gradient_and_Subgradient_measurable}, if $\phi$ is not differentiable, there exists a $\mathcal{B}(\mathbb{R}^n)|_U$-$\mathcal{B}(\mathbb{R}^n)$-measurable function $h:U\rightarrow\mathbb{R}^n$ with $h(x)\in\partial\phi(x)$ for every $x\in U$. We will also denote this function by $\nabla \phi(x):=h(x)$ in what follows. Consequently, $\nabla\phi(Z)$ is $\mathcal{C}$-$\mathcal{B}(\mathbb{R}^n)$-measurable for $Z\in\mathcal{M}_{\mathcal{C}}$. Since $\phi$ is convex, it is continuous and hence measurable. It follows, that $B_{\phi}(Y, Z)$ is $\mathcal{A}$-$\mathcal{B}([0, \infty))$-measurable and $\mathbb{E}[B_{\phi}(Y, Z)]\in[0, \infty]$ is well defined. By lemma \ref{lemma:cond_exp_takes_values_in_U}, $\mathbb{E}[Y|\mathcal{C}]\in \mathcal{M}_{\mathcal{C}}$.

Let us now define a random variable $W:\Omega\to\mathbb{R}^n$ that is $\mathcal{C}$-$\mathcal{B}(\mathbb{R}^n)$-measurable. Then, for $k\in\mathbb{N}$, we define
\begin{align}
    A_k:=\{|W|\leq k\}=W^{-1}[\{x\in\mathbb{R}^n:|x|\leq k\}]\in\mathcal{C}.
\end{align}
On $A_k$, the random variable $W$ is bounded by $k$.
We work on these sets $A_k$ to avoid integrability assumptions on the cross-terms, such as $\mathbb{E}|Y_i (\nabla \phi( Z))_i|<\infty$, which would require to restrict the class we are minimizing over to $\bar{\mathcal{M}}_{\mathcal{C}}:=\{Z\in\mathcal{M}_{\mathcal{C}}:\mathbb{E}|Y_i (\nabla \phi( Z))_i|<\infty \textup{ for }i=1, ..., n\}$ and, in addition, that $\mathbb{E}[Y|\mathcal{C}]\in\bar{\mathcal{M}}_{\mathcal{C}}$. We continue by writing
\begin{align}
    \mathbb{E}[\langle Y, W \rangle \mathbbold{1}_{A_k}]=\mathbb{E}[\mathbb{E}[\langle Y, W \rangle \mathbbold{1}_{A_k}|\mathcal{C}]]=\mathbb{E}[\langle \mathbb{E}[Y|\mathcal{C}, W \rangle \mathbbold{1}_{A_k}]].
\end{align}
The first equation is simply the tower property. For the second equality, we have first used the linearity of expectation $\mathbb{E}[\langle Y, W \rangle \mathbbold{1}_{A_k}|\mathcal{C}]=\mathbb{E}[\sum_{i=1}^n Y_i W_i \mathbbold{1}_{A_k}|\mathcal{C}]=\sum_{i=1}^n\mathbb{E}[Y_i W_i \mathbbold{1}_{A_k}|\mathcal{C}]$. Then, since for every $i$, $W_i \mathbbold{1}_{A_k}$ is $\mathcal{C}$-$\mathcal{B}(\mathbb{R})$-measurable, we can pull this factor out (\cite[Theorem 8.14]{Klenke2007}) to obtain $\sum_{i=1}^n \mathbbold{1}_{A_k} W_i\mathbb{E}[Y_i |\mathcal{C}]=\mathbbold{1}_{A_k}\langle\mathbb{E}[Y|\mathcal{C}], W\rangle$. This pulling out requires, for every $i$, $\mathbb{E}|Y_i|<\infty$, which holds by assumption and $\mathbb{E}|Y_i W_i\mathbbold{1}_{A_k}|<\infty$ which holds due to our boundedness construction:$|W_i \mathbbold{1}_{A_k}|\leq k$ and thus $\mathbb{E}|Y_i W_i \mathbbold{1}_{A_k}|\leq \mathbb{E}[|Y_i||W_i \mathbbold{1}_{A_k}|]\leq k\mathbb{E}|Y_i|<\infty$.

Similarly, we obtain $\mathbb{E}|\mathbb{E}[Y_i|\mathcal{C}] W_i \mathbbold{1}_{A_k}| \leq \mathbb{E}[|\mathbb{E}[Y_i|\mathcal{C}]||W_i \mathbbold{1}_{A_k}|]\leq k\mathbb{E}|\mathbb{E}[Y_i|\mathcal{C}]|\leq k \mathbb{E}[\mathbb{E}[|Y_i| |\mathcal{C}]]=k\mathbb{E}|Y_i|<\infty$. Thus, by the triangle inequality, $\mathbb{E}|\langle \mathbb{E}[Y|\mathcal{C}], W\rangle \mathbbold{1}_{A_k}|\leq \sum_{i=1}^n \mathbb{E}|\mathbb{E}[Y_i|\mathcal{C}] W_i \mathbbold{1}_{A_k}|<\infty$ and likewise $\mathbb{E}|\langle Y, W\rangle\mathbbold{1}_{A_k}|\leq\sum_{i=1}^n\mathbb{E}|Y_i W_i \mathbbold{1}_{A_k}|<\infty$. Consequently, we can write the difference
\begin{align}
    \mathbb{E}[\langle Y-\mathbb{E}[Y|\mathcal{C}], W\rangle\mathbbold{1}_{A_k}]=0
    \label{eq:In_proof_CondMeanAsMinimizer_zeroTerm}
\end{align}
Let now $Z\in\mathcal{M}_{\mathcal{C}}$. We can write, adding and subtracting $B_{\phi}(Y, \mathbb{E}[Y|\mathcal{C}])$,
\begin{align}
    B_{\phi}(Y, Z)&=\phi(Y)-\phi(Z)-\langle Y-Z, \nabla\phi(Z)\rangle\nonumber\\
    &=\phi(Y)-\phi(Z)-\langle Y-Z, \nabla\phi(Z)\rangle+B_{\phi}(Y, \mathbb{E}[Y|\mathcal{C}])\nonumber\\
    &\phantom{=}\underbrace{-\phi(Y)+\phi(\mathbb{E}[Y|\mathcal{C}])+\langle Y-\mathbb{E}[Y|\mathcal{C}], \nabla\phi(\mathbb{E}[Y|\mathcal{C}])\rangle}_{=-B_{\phi}(Y, \mathbb{E}[Y|\mathcal{C}])}\nonumber\\
    &=\phi(Y)-\phi(Z)-\langle Y, \nabla\phi(Z)\rangle+\langle Z, \nabla\phi(Z)\rangle\nonumber\\
    &\phantom{=}+B_{\phi}(Y, \mathbb{E}[Y|\mathcal{C}])\nonumber\\
    &\phantom{=}-\phi(Y)+\phi(\mathbb{E}[Y|\mathcal{C}])+\langle Y, \nabla\phi(\mathbb{E}[Y|\mathcal{C}])\rangle-\langle \mathbb{E}[Y|\mathcal{C}], \nabla\phi(\mathbb{E}[Y|\mathcal{C}])\rangle\nonumber\\
    &\phantom{=}+\langle \mathbb{E}[Y|\mathcal{C}], \nabla \phi(Z)-\langle \mathbb{E}[Y|\mathcal{C}], \nabla \phi(Z)\rangle\nonumber\\
    &=\underbrace{\phi(\mathbb{E}[Y|\mathcal{C}])-\phi(Z)-\langle\mathbb{E}[Y|\mathcal{C}]-Z, \nabla\phi(Z)\rangle}_{=B_{\phi}(\mathbb{E}[Y|\mathcal{C}], Z)} + B_{\phi}(Y, \mathbb{E}[Y|\mathcal{C}])\nonumber\\
    &\phantom{=}+\langle Y-\mathbb{E}[Y|\mathcal{C}], \underbrace{\nabla\phi(\mathbb{E}[Y|\mathcal{C}])-\nabla \phi(Z)}_{=:W} \rangle\nonumber\\
    &=B_{\phi}(\mathbb{E}[Y|\mathcal{C}], Z)+ B_{\phi}(Y, \mathbb{E}[Y|\mathcal{C}])+\langle Y-\mathbb{E}[Y|\mathcal{C}], W\rangle,
\end{align}
where we have defined
\begin{align}
    W:=\nabla\phi(\mathbb{E}[Y|\mathcal{C}])-\nabla \phi(Z),
\end{align}
which is $\mathcal{C}$-$\mathcal{B}(\mathbb{R}^n)$-measurable. We take expectations only in the next step, which avoids unnecessary integrabiliy assumptions.

Multiplying with $\mathbbold{1}_{A_k}$, we find $B_{\phi}(\mathbb{E}[Y|\mathcal{C}], Z)\mathbbold{1}_{A_k}\geq 0$, $B_{\phi}(Y, \mathbb{E}[Y|\mathcal{C}])\mathbbold{1}_{A_k}\geq 0$ and $\langle Y-\mathbb{E}[Y|\mathcal{C}], W\rangle \mathbbold{1}_{A_k}$ is integrable with expectation $\mathbb{E}[\langle Y-\mathbb{E}[Y|\mathcal{C}], W\rangle \mathbbold{1}_{A_k}]=0$ by \eqref{eq:In_proof_CondMeanAsMinimizer_zeroTerm}. Thus, we can take expectations, and, using the linearity of expectation, we obtain
\begin{align}
    \mathbb{E}[B_{\phi}(Y, Z)\mathbbold{1}_{A_k}] = \mathbb{E}[B_{\phi}(\mathbb{E}[Y|\mathcal{C}], Z)\mathbbold{1}_{A_k}]+ \mathbb{E}[B_{\phi}(Y, \mathbb{E}[Y|\mathcal{C}])\mathbbold{1}_{A_k}].
\end{align}
We now show that $\bigcup_k A_k=\Omega$. First, note that $\bigcup_k A_k\subseteq\Omega$, since every $A_k:=\{\omega\in\Omega:|W(\omega)|\leq k\}\subseteq\Omega$. For the opposite inclusion, take $\omega\in\Omega$. Since $W$ is a function taking values in $\mathbb{R}^n$, $|W(\omega)|\in\mathbb{R}$. Thus, by the Archimedean property, there exists $k\in\mathbb{N}$, such that $|W(\omega)|\leq k$ and thus $\omega\in A_k$ and consequently $\omega\in \bigcup_k A_k$. It follows that $\Omega\subseteq\bigcup_k A_k$ and together $\Omega=\bigcup_k A_k$. In addition, $A_k\subseteq A_{k+1}$ and hence $(A_k)_k\nearrow \Omega$. Let now $X$ be any of the three following non-negative random variables, $B_{\phi}(\mathbb{E}[Y|\mathcal{C}], Z), B_{\phi}(Y, \mathbb{E}[Y|\mathcal{C}]),[B_{\phi}(Y, Z)]$. Then, set $X_k:=X\,\mathbbold{1}_{A_k}$, which is non-negative and furthermore since $A_k\subseteq A_{k+1}$, also $\mathbbold{1}_{A_k}\leq \mathbbold{1}_{A_{k+1}}$ and consequently $X_k(\omega)\leq X_{k+1}(\omega)$ point-wise. Moreover, for $\omega \in A_{k_0}$, $X_{k_0}(\omega)=X(\omega)\mathbbold{1}_{A_{k_0}}(\omega)= X(\omega)\cdot 1=X(\omega)$, point-wise, and this in particular holds also for all $k\geq k_0$. Hence, $\lim_{k\to\infty}X_k(\omega)=X(\omega)$. Thus we can apply the monotone convergence theorem to obtain $\lim_{k\rightarrow\infty}\mathbb{E}[X\mathbbold{1}_{A_k}]=\mathbb{E}[\lim_{k\rightarrow\infty}X\mathbbold{1}_{A_k}]=\mathbb{E}[X]$ and hence
\begin{align}
    \mathbb{E}[B_{\phi}(Y, Z)] &= \mathbb{E}[B_{\phi}(\mathbb{E}[Y|\mathcal{C}], Z)]+ \mathbb{E}[B_{\phi}(Y, \mathbb{E}[Y|\mathcal{C}])]\label{eq:proof_condMeanAsMinimizer_final_equation}\\
    &\geq \mathbb{E}[B_{\phi}(Y, \mathbb{E}[Y|\mathcal{C}])]\nonumber.
\end{align}
Since this holds for all $Z\in\mathcal{M}_{\mathcal{C}}$, $Z=\mathbb{E}[Y|\mathcal{C}]$ is a minimizer.

For the uniqueness, we assume $\mathbb{E}[B_{\phi}(Y, \mathbb{E}[Y|\mathcal{C}])]<\infty$ and $\phi$ strictly convex. Now, we assume that $Z\in\mathcal{M}_{\mathcal{C}}$ is another minimizer, so $\mathbb{E}[B_{\phi}(Y, Z)]=\mathbb{E}[B_{\phi}(Y, \mathbb{E}[Y|\mathcal{C}])]<\infty$. Then, subtracting this term on both sides of \eqref{eq:proof_condMeanAsMinimizer_final_equation}, we obtain $\mathbb{E}[B_{\phi}(\mathbb{E}[Y|\mathcal{C}], Z)]=0$, hence $B_{\phi}(\mathbb{E}[Y|\mathcal{C}], Z)=0$ a.s.. Since $B_{\phi}(x, y)=0$ if and only if $x=y$ this shows the claim.
Conversely, assume that $\mathbb{E}[Y|\mathcal{C}]$ is the unique minimizer (up to almost sure equivalence). Then, further assume that $\mathbb{E}[B_{\phi}(Y, \mathbb{E}[Y|\mathcal{C}])]=\infty$. Consequently \eqref{eq:proof_condMeanAsMinimizer_final_equation} shows that $\mathbb{E}[B_{\phi}(Y, Z)]=\infty$ for every $Z\in\mathcal{M}_{\mathcal{C}}$, so every $Z$ is a minimizer. Since in the standard topology, any open non-empty set contains infinitely many points, we take $u_1, u_2\in U$ with $u_1\neq u_2$ and the corresponding constant random variables are in $\mathcal{M}_{\mathcal{C}}$. Those differ at every point so at least one of them is almost surely not equal to $\mathbb{E}[Y|\mathcal{C}]$, which contradicts uniqueness. Hence, $\mathbb{E}[B_{\phi}(Y, \mathbb{E}[Y|\mathcal{C}])]<\infty$
\end{proof}

We observe that the above theorem is the generalization of the well known result in machine learning that the conditional expectation minimizes the mean squared error, which in measure theoretic probability is known as the projection property of conditional expectation for squared-integrable random variables:
\begin{theorem}[\cite{Klenke2007} Corollary 8.16]
\label{theorem:Projection_Cond_Exp}
    Let $(\Omega, \mathcal{A}, \mathbb{P})$ be a probability space and $\mathcal{C}\subseteq\mathcal{A}$ a sub-$\sigma$-algebra. Let $Y$ be a random variable with $\mathbb{E}|Y^2|<\infty$. Then for any $\mathcal{C}$-measurable random variable $Z$ with $\mathbb{E}|Z^2|<\infty$:
    \begin{align}
        \mathbb{E}[(Y-Z)^2]\geq\mathbb{E}[(Y-\mathbb{E}[Y|\mathcal{C}])^2]
    \end{align}
    with equality if and only if $Z=\mathbb{E}[Y|\mathcal{C}]$.
\end{theorem}
This of course does not come by surprise since the squared error loss is a Bregman divergence.

As we have mentioned above, the definition of conditional expectation implies in case that $\mathcal{C}=\mathcal{A}$ is the entire $\sigma$-algebra, that $\mathbb{E}[Y|\mathcal{A}]=Y$, $\mathbb{P}$-a.s. Thus theorem \ref{theorem:CondMeanAsMinimizer} implies that for $\mathcal{C}=\mathcal{A}$, the choice $Z=Y$ minimizes the expected Bregman divergence $\mathbb{E}[B_{\phi}(Y, Z)]$, which is precisely what we would expect given that the Bregman divergence by definition is non-negative and satisfies $B_{\phi}(y, y)=0$ for all $y$.

Moreover, if $\mathcal{C}=\{\emptyset, \Omega\}$ is the trivial $\sigma$-algebra, then the definition of conditional expectation implies $\mathbb{E}[Y|\mathcal{C}]=\mathbb{E}[Y]$ and furthermore the only $\mathcal{C}$-measurable functions are the constant functions. Thus, theorem \ref{theorem:CondMeanAsMinimizer} provides the minimizer $\mathbb{E}[Y|\mathcal{C}]=\mathbb{E}[Y]$. We see that in this scenario we recover proposition \ref{prop:MeanAsMinimizer}.

These results are in line with the general intuition of $\sigma$-fields reflecting measure theoretic information, see \cite[Chapter 1, Section 4]{Billingsley} for a discussion. That is, consider we are conducting an experiment that is described by a random variable $Y$ and our task is to describe or guess its outcomes. Furthermore assume that our performance in forecasting the outcome $Y=y$ would be measured in terms of a Bregman divergence (e.g. the squared error loss). Now, if we were completely ignorant in the sense that we have no information about the outcomes of $Y$, the best way to model this scenario of "no information" in a measure theoretic way would be by the trivial $\sigma$-field $\mathcal{C}=\{\emptyset, \Omega\}$. Incidentally, the previous theorem \ref{theorem:CondMeanAsMinimizer} tells us that the average Bregman loss in that case is minimized by $\mathbb{E}[Y|\{\emptyset, \Omega\}]=\mathbb{E}[Y]$, which is in line with the intuition that if we knew nothing about the outcomes of $Y$, our best bet would be to predict $\mathbb{E}[Y]$ every single time. On the other hand, in the event that everytime we knew precisely which event $Y=y$ was to occur, our best prediction would be $Y$ itself. In measure theoretic term we would model this "full information" by $\mathcal{C}=\mathcal{A}$. It is clear from the definition of conditional expectation that $\mathbb{E}[Y|\mathcal{A}]=Y$ ($\mathbb{P}$-a.s.). If we again invoke theorem \ref{theorem:CondMeanAsMinimizer}, this indeed provides the minimizer $\mathbb{E}[Y|\mathcal{A}]=Y$ for the average Bregman loss. In every case in between these two extremes, the proposition tells us that if we model our information by the sub-$\sigma$-field $\mathcal{C}$, the best we could do in terms of Bregman loss is $\mathbb{E}[Y|\mathcal{C}]$.
\\
Thus it has become evident that the trivial $\sigma$-algebra reflects "no information" in a measure theoretic sense and the full $\sigma$-algebra reflects "full information". More precisely, it is always the $\sigma$-algebra with respect to which $Y$ is measurable that reflects full information. To see this, assume that $Y$ is not just $\mathcal{A}$-measurable but even $\mathcal{C}$-measurable. In that case, $Y=\mathbb{E}[Y|\mathcal{C}]$ a.s. as well and hence in that situation already $\mathcal{C}$ provides full information about $Y$.

From these examples we can see that the sub-$\sigma$-algebra $\mathcal{C}$ can be interpreted to represent the information about the experiment at hand even though "It is to be stressed
that here \textit{information} [...] is an informal, extramathematical term (in particular, it is not information in the technical sense of entropy)" as \cite[p.57]{Billingsley} has noted. The conditional expectation $\mathbb{E}[Y|\mathcal{C}]$ then represents the best estimate of $Y$ taking into account that information $\mathcal{C}$. Therefore, $\mathcal{C}$ is sometimes also called the information set.

\subsection{The Gap in the Data-Processing Inequality for $f$-Divergences}
Recall the setting of the DPI where we have measurable spaces $(\mathcal{X}, \Sigma_{\mathcal{X}})$ and $(\mathcal{Z}, \Sigma_{\mathcal{Z}})$ and a Markov kernel $K:\Sigma_{\mathcal{Z}}\times\mathcal{X}\rightarrow [0, 1]$.
 In the paper \cite{DPIGap} the author has given an exact expression for the gap in the data processing inequality for $f$-divergences. We generalize that paper's theorem IV.1 to allow the corrupted space to be different from the original one, to allow non-differentiable functions $f$ and to allow densities that may take the value $0$.

 \begin{theorem}
 \label{theorem:DPIgap}
     Let $(\mathcal{X}, \Sigma_{\mathcal{X}})$ and $(\mathcal{Z}, \Sigma_{\mathcal{Z}})$ be measurable spaces and let $K:\Sigma_{\mathcal{Z}}\times\mathcal{X}\rightarrow [0, 1]$ be a Markov kernel. Moreover, let $P\ll Q$ be probability measures on $(\mathcal{X}, \Sigma_{\mathcal{X}})$. Furthermore, denote $PK:=\int_{\mathcal{X}}K(\cdot, x)P(dx)$ (and likewise $QK$). It follows that $PK\ll QK$. Let $f:(0, \infty)\to\mathbb{R}$ be convex and set $f(0):=\lim_{t \searrow 0}f(t)\in (-\infty, +\infty]$ and let $f'\circ \frac{dPK}{dQK}$ be $PK$-integrable\footnote{Here, $f'$ denotes the derivative if $f$ is differentiable and otherwise $f'$ denotes a subgradient, i.e., a fixed choice $f'(v)\in\partial f(v)$ for every $v>0$, which always exists. The same choice $f'$ is then used in the definition of the Bregman divergence $b_f$. By lemma \ref{lemma:Gradient_and_Subgradient_measurable} we can always find a measurable subgradient.}. Moreover, assume $D_f(PK, QK)<\infty$ and define $\mathcal{Z}_0:=\{\frac{dPK}{dQK}>0\}$. Then,
     \begin{align}
         D_f(P, Q)-D_f(PK, QK) = \int_{\mathcal{X}}\int_{\mathcal{Z}} \mathbbold{1}_{\mathcal{Z}_0}(z)b_{f}\biggl(\frac{dP}{dQ}(x), \frac{dPK}{dQK}(z)\biggr)K(dz,x)Q(dx).
         \label{eq:DPI_Gap}
     \end{align}
     Here $b_f:[0, \infty)\times (0, \infty)\rightarrow [0, +\infty]$ is the one dimensional Bregman divergence in case that $f$ is differentiable and the one dimensional generalized Bregman divergence in case $f$ is not differentiable.  
 \end{theorem}
\begin{remark}
\label{remark:DPI_gap}
\phantom{}
    \begin{itemize}
        \item[a)] It is important to note that in that theorem, the domain of the Bregman divergence is different to our previous treatments: Here it is $b_f:[0, \infty)\times (0, \infty)\to [0, \infty]$, i.e., it does not live on a product of open sets. 
        \item[b)] 
        The composed function $(x, z)\mapsto b_f(dP/dQ(x), dPK/dQK(z))$ is undefined for $z\notin\mathcal{Z}_0$ (since there $dPK/dQK(z)=0$) because $b_f$ is a function defined on $[0, \infty)\times (0, \infty)$ here. This doesn't matter since the indicator forces the entire integrand to be zero there, but we have to give this composed function some value on $\mathcal{Z}\setminus\mathcal{Z}_0$ such that it is defined there. Thus we simply extend this composed function by zero on $\mathcal{X}\times(\mathcal{Z}\setminus\mathcal{Z}_0)$, $b_f$ itself stays unchanged.
        \item[c)] The indicator function stems from the fact that on $\mathcal{Z}\setminus\mathcal{Z}_0$ both $f$-divergences take the same value which therefore vanishes since we are taking the difference. In particular, the proof shows that
 \begin{align}
     D_f(P, Q)&= \int_{\mathcal{X}}f\left(\frac{dP}{dQ}(x)\right)K(\mathcal{Z}_0, x)Q(dx)+\int_{\mathcal{X}}f\left(0\right)K(\mathcal{Z}\setminus\mathcal{Z}_0, x)Q(dx)\nonumber\\
      D_f(PK, QK)&=\int_{\mathcal{Z}_0}f\left(\frac{dPK}{dQK}(z)\right)dQK+\int_{\mathcal{X}}f\left(0\right)K(\mathcal{Z}\setminus\mathcal{Z}_0, x)Q(dx)\nonumber,
 \end{align}
that is, on $\mathcal{Z}\setminus\mathcal{Z}_0$ both $f$-divergences are equal to $\int_{\mathcal{X}}f\left(0\right)K(\mathcal{Z}\setminus\mathcal{Z}_0, x)Q(dx)$. This shows that the part on $\mathcal{Z}\setminus\mathcal{Z}_0$ contributes zero to the gap formula.
        \item[d)] Due to the above considerations, we could also just write the gap without the indicator function $\mathbbold{1}_{\mathcal{Z}_0}$:
        \begin{align}
         D_f(P, Q)-D_f(PK, QK) = \int_{\mathcal{X}}\int_{\mathcal{Z}} b_{f}\biggl(\frac{dP}{dQ}(x), \frac{dPK}{dQK}(z)\biggr)K(dz,x)Q(dx).
     \end{align}
     To see why this works as well we have to go through the different cases for $b_f(u,v)$: If $u=v=0$ and $f(0)<\infty$, then $b_f(0, 0)=f(0)-f(0)-f'(0)\cdot (0-0)=0$. This holds as long as $f'(0)$ is defined at all since $f'$ is only defined on $(0, \infty)$. The natural choice is $f'(0):=\lim_{v\searrow 0} f'(v)$ which exists in $ [-\infty, +\infty)$. E.g. for $f(t)=t\log(t)$ we then get $f'(0)=-\infty$ but then we still have $b_f(0, 0)=f(0)-f(0)-(-\infty)\cdot (0-0)=0$ by the usual measure theoretic convention $(\pm\infty)\cdot 0=0$. If $u=v=0$ but $f(0)=+\infty$: Then, our assumption $D_f(PK, QK)<\infty$ forces $QK(\mathcal{Z}\setminus\mathcal{Z}_0)=0$, that is, the set $\mathcal{X}\times (\mathcal{Z}\setminus\mathcal{Z}_0)$ is a $Q\otimes K$-nullset. On that nullset, $b_f$ may be undefined, however, since we may have $\infty-\infty$. Since it is a nullset it doesn't affect the integral so we may set $b_f$ to an arbitrary value there. Lastly, if $u>0, v=0$, by lemma \ref{lemma:DPI_gap_2} (iii) the set $N:=\{(x, z):dP/dQ(x)>0, dPK/dQK(z)=0\}$ is a $Q\otimes K$-nullset so the value of $b_f$ here again does not contribute to the integral.
    \end{itemize}
\end{remark}

 \begin{proof}
 In this proof we will often deal with integrals of non-negative function that are not necessarily integrable. Therefore, to check that these integrals and subtractions of such integrals are all well defined we will invoke lemma \ref{lemma:DPI_gap_lemma} on several occasions.
 The function $f$ is convex hence continuous and thus measurable. In the section on $f$-divergences we have shown that without loss of generality we can assume that $f$ is non-negative. Then also $f(0)\geq 0$.

 The set $\mathcal{Z}\setminus \mathcal{Z}_0$ contributes the same for both $D_f(P, Q)$ and $D_f(PK, QK)$ and thus it cancels out in the difference between the two quantities. To see this, note that $K(\mathcal{Z}_0, x)+K(\mathcal{Z}\setminus\mathcal{Z}_0, x)=1$ since the sets are disjoint. Thus, 
 \begin{align}
     D_f(P, Q)&=\int_{\mathcal{X}}f\left(\frac{dP}{dQ}(x)\right)\int_{\mathcal{Z}_0}K(dz, x)Q(dx)+\int_{\mathcal{X}}f\left(\frac{dP}{dQ}(x)\right)\int_{\mathcal{Z}\setminus\mathcal{Z}_0}K(dz, x)Q(dx)\nonumber\\
     &=\int_{\mathcal{X}}f\left(\frac{dP}{dQ}(x)\right)K(\mathcal{Z}_0, x)Q(dx)+\int_{\mathcal{X}}f\left(\frac{dP}{dQ}(x)\right)K(\mathcal{Z}\setminus\mathcal{Z}_0, x)Q(dx)\nonumber.
 \end{align}
 By lemma \ref{lemma:DPI_gap_2} (iii), $f(dP/dQ (x))K(\mathcal{Z}\setminus\mathcal{Z}_0, x)=f(0)K(\mathcal{Z}\setminus\mathcal{Z}_0, x)$ for $Q$-a.e. $x$. On the other hand, 
 \begin{align}
     D_f(PK, QK)=\int_{\mathcal{Z}_0}f\left(\frac{dPK}{dQK}(x)\right)dQK +\int_{\mathcal{Z}\setminus\mathcal{Z}_0}f\left(\frac{dPK}{dQK}\right)dQK.
 \end{align}
 We inspect the right term of the above sum more closely.
 By definition of $\mathcal{Z}_0$, on $\mathcal{Z}\setminus\mathcal{Z}_0$, we have $f(dPK/dQK)=f(0)\in [0, +\infty]$, that is $\mathbbold{1}_{\mathcal{Z}\setminus\mathcal{Z}_0} f(dPK/dQK)=\mathbbold{1}_{\mathcal{Z}\setminus\mathcal{Z}_0} f(0)$. Then, 
 \begin{align}
     \int_{\mathcal{Z}}\mathbbold{1}_{\mathcal{Z}\setminus \mathcal{Z}_0}\,f\left(\frac{dPK}{dQK}\right)dQK&=\int_{\mathcal{Z}}\mathbbold{1}_{\mathcal{Z}\setminus \mathcal{Z}_0}\, f(0) dQK\nonumber\\
     &=\int_{\mathcal{X}}\int_{\mathcal{Z}}\mathbbold{1}_{\mathcal{Z}\setminus \mathcal{Z}_0}\, f(0) K(dz, x)Q(dx)\nonumber\\
     &=\int_{\mathcal{X}}f\left(0\right)K(\mathcal{Z}\setminus\mathcal{Z}_0, x)Q(dx)\nonumber\\
     &=\int_{\mathcal{X}}f\left(\frac{dP}{dQ}(x)\right)K(\mathcal{Z}\setminus\mathcal{Z}_0, x)Q(dx),\nonumber
 \end{align}
 where the second equality is due to lemma \ref{lemma:DPI_gap_lemma} (iii) and the last equality is again lemma \ref{lemma:DPI_gap_2} (iii). Hence, we see that this term appears in both $f$-divergences. Since
  $f\geq 0$ and $D_f(PK, QK)<\infty$, this number is finite and hence it cancels in the difference and thus the non-negative integrand of the RHS of \eqref{eq:DPI_Gap} must be zero (almost everywhere) outside $\mathcal{Z}_0$. This is what the indicator function $\mathbbold{1}_{\mathcal{Z}_0}$ there expresses:
  \begin{align}
      D_f(P, Q)-D_f(PK, QK)&= \int_{\mathcal{X}}f\left(\frac{dP}{dQ}(x)\right)K(\mathcal{Z}_0, x)Q(dx)+\int_{\mathcal{X}}f\left(0\right)K(\mathcal{Z}\setminus\mathcal{Z}_0, x)Q(dx)\nonumber\\
      &\phantom{=}-\int_{\mathcal{Z}_0}f\left(\frac{dPK}{dQK}(x)\right)dQK-\int_{\mathcal{X}}f\left(0\right)K(\mathcal{Z}\setminus\mathcal{Z}_0, x)Q(dx)\nonumber\\
      &=\int_{\mathcal{X}}f\left(\frac{dP}{dQ}(x)\right)K(\mathcal{Z}_0, x)Q(dx)-\int_{\mathcal{Z}_0}f\left(\frac{dPK}{dQK}(x)\right)dQK
  \end{align}
  We note a small technical detail: For $z\notin\mathcal{Z}_0=\{\frac{dPK}{dQK}>0\}$, $\frac{dPK}{dQK}(z)=0$. This can possibly lead to two different types of undefined expressions outside $\mathcal{Z}_0$: First, $f'$ is only defined only on $(0, \infty)$ and at zero a subgradient need not exist (e.g. for $f(t)=t \log (t)$). Hence, the expression $f'(dPK/dQK(z))=f'(0)$ is generally not defined. Second $f(dPK/dQK(z))=f(0)$ may be $+\infty$ (e.g. for $f(t)=-\log(t)$). This can lead to possibly undefined expressions of the form $\infty-\infty$ when computing e.g. $f(dP/dQ(x))-f(dPK/dQK(z))$. Such expressions $E(x, z)$ that are only defined on $\mathcal{X}\times\mathcal{Z}_0$, however, always only appear in terms where they are multiplied by an indicator $\mathbbold{1}_{\mathcal{Z}_0}$, that is, in terms like $E(x, z) \mathbbold{1}_{\mathcal{Z}_0}(z)$, or in integrals with respect to $PK$ for which $\mathcal{Z}\setminus\mathcal{Z}_0$ is a nullset. Any term $E(x, z) \mathbbold{1}_{\mathcal{Z}_0}(z)$ is 0 on $\mathcal{X}\times (\mathcal{Z}\setminus\mathcal{Z}_0)$ irrespective of what value in $[-\infty, +\infty]$ the expression $E(x, z)$ takes there, as long as the latter is defined on that set. We therefore extend the terms $E(x, z)$ by zero on $\mathcal{X}\times(\mathcal{Z}\setminus\mathcal{Z}_0)$ (but any other value would do as well).
  
 Having dealt with the set $\mathcal{Z}\setminus\mathcal{Z}_0$, we can now focus on what happens on $\mathcal{Z}_0$. We start with
 \begin{align}
        D_f(P, Q)-D_f(PK, QK)&=\int_{\mathcal{X}}f\left(\frac{dP}{dQ}(x)\right)K(\mathcal{Z}_0, x)Q(dx)-\int_{\mathcal{Z}_0}f\left(\frac{dPK}{dQK}(x)\right)dQK \nonumber\\
        &=\int_{\mathcal{X}}\int_{\mathcal{Z}}\mathbbold{1}_{\mathcal{Z}_0}(z)K(dz, x)f\biggl(\frac{dP}{dQ}(x)\biggr)Q(dx)\nonumber\\
        &\phantom{=}-\int_{\mathcal{X}}\int_{\mathcal{Z}}\mathbbold{1}_{\mathcal{Z}_0}(z)f\biggl(\frac{dPK}{dQK}(z)\biggr)K(dz, x)Q(dx)\nonumber\\
        &=\int_{\mathcal{X}}\int_{\mathcal{Z}}\mathbbold{1}_{\mathcal{Z}_0}(z)\biggl(f\biggl(\frac{dP}{dQ}(x)\biggr)-f\biggl(\frac{dPK}{dQK}(z)\biggr)\biggr)K(dz, x)Q(dx)\nonumber
    \end{align}
     In the second equality in the second term we have used that $QK(A)=\int_{\mathcal{X}}K(A, x)Q(dx)$ and applied lemma \ref{lemma:DPI_gap_lemma}(iii) to $k(z)=\mathbbold{1}_{\mathcal{Z}_0}(z)f\circ\frac{dPK}{dQK}(z)\geq 0$. In the third equality we have made sure to not obtain any undefined expression by using lemma \ref{lemma:DPI_gap_lemma}(ii) with $g(x, z)=-\mathbbold{1}_{\mathcal{Z}_0}(z)f(\frac{dPK}{dQK}(z))\leq0$ and $h(x, z)=\mathbbold{1}_{\mathcal{Z}_0}(z)f(\frac{dP}{dQ}(x))\geq 0$ (which may take the value $+\infty$ if $f(0)=+\infty$). We were able to invoke this since by lemma \ref{lemma:DPI_gap_lemma}(iii), $\int_{\mathcal{X}}\int_{\mathcal{Z}}\mathbbold{1}_{\mathcal{Z}_0}(z)f(\frac{dPK}{dQK}(z))K(dz, x)Q(dx)=\int_{\mathcal{Z}_0}f(\frac{dPK}{dQK})dQK\leq D_f(PK, QK)<\infty$. 

     For the next step we will use the shorthand notation $g(z)=\frac{dPK}{dQK}(z)$. Furthermore, for the remainder of this proof we will also make the agreement that if $f$ is differentiable, $f'$ denotes its derivative and if $f$ is non-differentiable, $f'$ denotes its subgradient. By lemma \ref{lemma:Gradient_and_Subgradient_measurable}, $f'$ is measurable. In the following series of equalities we will several times make use of the fact that $\int h \, \frac{d\rho}{d\lambda} d\lambda = \int h d\rho$ for which we either need that $h$ is non-negative and measurable or that $h$ is $\rho$-integrable. Since we will deal with functions $h$ which can also assume negative values, measurability of $h$ does not suffice but instead we need to show integrability for several different functions $h$ in order to use the previously mentioned fact: By assumption, $f'\circ g$ is $PK$-integrable, that is, $\int_{\mathcal{Z}}|f'(g(z))|PK(dz)<\infty$. Since $PK(\mathcal{Z}\setminus\mathcal{Z}_0)=0$ by lemma \ref{lemma:DPI_gap_2} (ii), this is the same as $\int_{\mathcal{Z}}\mathbbold{1}_{\mathcal{Z}_0}(z)|f'(g(z))|PK(dz)<\infty$. Next, we observe that $\infty>\int_{\mathcal{Z}}\mathbbold{1}_{\mathcal{Z}_0}(z)|f'(g(z))|PK(dz)=\int_{\mathcal{X}}\int_{\mathcal{Z}}\mathbbold{1}_{\mathcal{Z}_0}(z)|f'(g(z))|K(dz, x)P(dx)$ by lemma \ref{lemma:DPI_gap_lemma}(iii). It follows that for $P$-a.e. $x$, $\int_{\mathcal{Z}}\mathbbold{1}_{\mathcal{Z}_0}(z)|f'(g(z))|K(dz, x)<\infty$ and hence for $P$-a.e. $x$, $\mathbbold{1}_{\mathcal{Z}_0}\,f'(g)$ is $K(\cdot, x)$ integrable. Hence for $P$-a.e. $x$, $|\int_{\mathcal{Z}}\mathbbold{1}_{\mathcal{Z}_0}(z)f'(g(z))K(dz, x)|\leq \int_{\mathcal{Z}}\mathbbold{1}_{\mathcal{Z}_0}(z)|f'(g(z))|K(dz, x)$. Now we have $\infty>\int_{\mathcal{Z}}\mathbbold{1}_{\mathcal{Z}_0}(z)|f'(g(z))|PK(dz)=\int_{\mathcal{X}}\int_{\mathcal{Z}}\mathbbold{1}_{\mathcal{Z}_0}(z)|f'(g(z))|K(dz, x)P(dx)\geq\int_{\mathcal{X}}|\int_{\mathcal{Z}}\mathbbold{1}_{\mathcal{Z}_0}(z)f'(g(z))K(dz, x)|P(dx)$. Therefore we can conclude that $\int_{\mathcal{Z}}\mathbbold{1}_{\mathcal{Z}_0}(z)f'(g(z))K(dz, x)$ is $P$-integrable. Moreover, we obtain
     \begin{align}
         \int_{\mathcal{X}}\int_{\mathcal{Z}}|\mathbbold{1}_{\mathcal{Z}_0}(z)f'(g(z))\frac{dP}{dQ}(x)|K(dz, x)Q(dx)&=\int_{\mathcal{X}}\int_{\mathcal{Z}}\mathbbold{1}_{\mathcal{Z}_0}(z)|f'(g(z))|K(dz, x)P(dx)\nonumber\\
         &=\int_{\mathcal{Z}}\mathbbold{1}_{\mathcal{Z}_0}(z)|f'(g(z))|PK(dz)<\infty.
         \label{eq:proof:DPI_gap_integrability_1}
     \end{align}
     In the first step, we have pulled out $\frac{dP}{dQ}(x)\geq 0$ from the absolute value and the inner integral and then have applied \cite[Theorem 17.3]{Bauer_Measure_and_Integration_Theory}. In the second equality we have invoked lemma \ref{lemma:DPI_gap_lemma} (iii). Similarly, 
     \begin{align}
         \int_{\mathcal{X}}\int_{\mathcal{Z}}|\mathbbold{1}_{\mathcal{Z}_0}(z)f'(g(z))\frac{dPK}{dQK}(z)|K(dz, x)Q(dx)&=\int_{\mathcal{Z}}\mathbbold{1}_{\mathcal{Z}_0}(z)|f'(g(z))\frac{dPK}{dQK}(z)|QK(dz)\nonumber\\
         &=\int_{\mathcal{Z}}\mathbbold{1}_{\mathcal{Z}_0}(z)|f'(g(z))|PK(dz)<\infty.
         \label{eq:proof:DPI_gap_integrability_2}
     \end{align}
     Here, the first equality is due to lemma \ref{lemma:DPI_gap_lemma} (iii) and the second equality is due to \cite[Theorem 17.3]{Bauer_Measure_and_Integration_Theory}.
     With these technical details off the table, we will now show that the following term is zero.
     \begin{align}
        \int_{\mathcal{X}}&\int_{\mathcal{Z}}\mathbbold{1}_{\mathcal{Z}_0}(z)f'(g(z))\biggl(\frac{dP}{dQ}(x)-\frac{dPK}{dQK}(z)\biggr)K(dz, x)Q(dx)\nonumber\\
         &=\int_{\mathcal{X}}\int_{\mathcal{Z}}\mathbbold{1}_{\mathcal{Z}_0}(z)f'(g(z))K(dz, x)\frac{dP}{dQ}(x)Q(dx)-\int_{\mathcal{Z}}\mathbbold{1}_{\mathcal{Z}_0}(z)f'(g(z))\frac{dPK}{dQK}(z)QK(dz)\nonumber\\
         &=\int_{\mathcal{X}}\int_{\mathcal{Z}}\mathbbold{1}_{\mathcal{Z}_0}(z)f'(g(z))K(dz, x)P(dx)-\int_{\mathcal{Z}}\mathbbold{1}_{\mathcal{Z}_0}(z)f'(g(z))PK(dz)\nonumber\\
         &=\int_{\mathcal{Z}}\mathbbold{1}_{\mathcal{Z}_0}(z)f'(g(z))PK(dz)-\int_{\mathcal{Z}}\mathbbold{1}_{\mathcal{Z}_0}(z)f'(g(z))PK(dz)=0.\nonumber
     \end{align}
     In the first equality we used lemma \ref{lemma:DPI_gap_lemma} (ii) (for $Q$) with $\mathbbold{1}_{\mathcal{Z}_0}(z)\,f'(g(z))\frac{dP}{dQ}(x)$ and $-\mathbbold{1}_{\mathcal{Z}_0}(z)\,f'(g(z))\frac{dPK}{dQK}(z)$ which satisfy the conditions of the lemma due to \eqref{eq:proof:DPI_gap_integrability_1} and \eqref{eq:proof:DPI_gap_integrability_2}. Moreover, still in the first equality, we have used lemma \eqref{lemma:DPI_gap_lemma} (iii) for the $QK$-integrable function $\mathbbold{1}_{\mathcal{Z}_0}(z)\,f'(g)g$ for the second term. In the third equality we have again used lemma \eqref{lemma:DPI_gap_lemma} (iii). Now, before coming to the last step of the proof, we note that for $r(x):= \frac{dP}{dQ}(x)\geq 0$ and  $z\in\mathcal{Z}_0$ we have $|f'(g(z))(r(x)-g(z))|\leq |f'(g(z))|r(x) +|f'(g(z))|g(z)$. All of these are non-negative so the monotonicity of integrals in combination with \eqref{eq:proof:DPI_gap_integrability_1} and \eqref{eq:proof:DPI_gap_integrability_2} shows that $\int_{\mathcal{X}}\int_{\mathcal{Z}}|\mathbbold{1}_{\mathcal{Z}_0}(z)f'(g(z))(r(x)-g(z))|K(dz, x)Q(dx)<\infty$. This allows us to use lemma \eqref{lemma:DPI_gap_lemma} (ii) in the third equation of the following computation:
     Using this result we can write:
     \begin{align}
         D_f(P, Q)-D_f(PK, QK)&=\int_{\mathcal{X}}\int_{\mathcal{Z}}\mathbbold{1}_{\mathcal{Z}_0}(z)\biggl(f\biggl(\frac{dP}{dQ}(x)\biggr)-f\biggl(\frac{dPK}{dQK}(z)\biggr)\biggr)K(dz, x)Q(dx)\nonumber\\
         &=\int_{\mathcal{X}}\int_{\mathcal{Z}}\mathbbold{1}_{\mathcal{Z}_0}(z)\biggl(f\biggl(\frac{dP}{dQ}(x)\biggr)-f\biggl(\frac{dPK}{dQK}(z)\biggr)\biggr)K(dz, x)Q(dx)\nonumber\\
         &\phantom{-}-\int_{\mathcal{X}}\int_{\mathcal{Z}}\mathbbold{1}_{\mathcal{Z}_0}(z)f'\biggl(\frac{dPK}{dQK}(z)\biggr)\biggl(\frac{dP}{dQ}(x)-\frac{dPK}{dQK}(z)\biggr)K(dz, x)Q(dx)\nonumber\\
         &=\int_{\mathcal{X}}\int_{\mathcal{Z}}\mathbbold{1}_{\mathcal{Z}_0}(z)\,b_{f}\biggl(\frac{dP}{dQ}(x), \frac{dPK}{dQK}(z)\biggr)K(dz,x)Q(dx).\nonumber
     \end{align}
 \end{proof}
 Note, that this proof as shown in particular, that $D_f(P, Q)\geq D_f(PK, QK)$ without making use of the actual DPI.
 
 We further remark, that in the proof we could have actually subtracted any term of the form 
 \begin{align}
     \int_{\mathcal{X}}\int_{\mathcal{Z}}h\biggl(\frac{dPK}{dQK}(z)\biggr)\biggl(\frac{dP}{dQ}(x)-\frac{dPK}{dQK}(z)\biggr)K(dz, x)Q(dx),\nonumber
 \end{align}
 where $h:(0, \infty)\rightarrow\mathbb{R}$ is any measurable function such that $h\circ \frac{dPK}{dQK}$ is $PK$-integrabe. Thus the representation in \eqref{eq:DPI_Gap} is not unique in the sense that any function of the form
 \begin{align}
 \label{eq:DPI_gap_general_form_of_divergence}
     d_f(x, y):=f(x)-f(y)-(x-y)h(y)
 \end{align}
 also describes the DPI gap. We have already seen in the proof of theorem \ref{theorem:CondMeanAsMinimizer} that a broader class than just the (generalized) Bregman divergences have satisfied that theorem. In case of the DPI gap we can see that the (generalized) Bregman divergence is the unique function of the form \eqref{eq:DPI_gap_general_form_of_divergence} that is non-negative.
\begin{proposition}
    Let $f:(0, \infty)\rightarrow \mathbb{R}$, be a convex function and let $h:(0, \infty) \rightarrow \mathbb{R}$. Then $f(x)-f(y)-(x-y)h(y)\geq 0 $ for all $x, y\in(0, \infty)$ if and only if $h(y)$ is a selection of the subdifferential for every $y\in (0, \infty)$.
\end{proposition}
\begin{proof}
    The claim follows immediately from the fact that $v\in\mathbb{R}$ is a subgradient of $f$ at $y\in(0, \infty)$ if and only if for all $x\in (0, \infty)$, $f(x)\geq f(y)+(x-y)v$
\end{proof}
Moreover, such a selection $h$ always exists for convex $f:(0, \infty)\rightarrow\mathbb{R}$, since then for every $y\in(0, \infty)$, $\partial f(y)=[f'_{-}(y), f'_{+}(y)]\neq\emptyset$.

\subsection{Analyzing the DPI gap}
We now want to analyze the expression that describes the gap of the data processing inequality of $f$-divergences. To this end we consider again the typical setting in which this data processing inequality appears in machine learning, namely in the context of data corruption as we have already discussed in example \ref{ex:DataCorruption}:
 Let us assume an underlying measurable space $(\Omega, \mathcal{A})$ with two probability measure $P, Q$ defined on it, a feature space $(\mathcal{X}, \Sigma_{\mathcal{X}})$, a corrupted feature space $(\Tilde{\mathcal{X}}, \Sigma_{\Tilde{\mathcal{X}}})$ a feature random variable $X:\Omega\rightarrow \mathcal{X}$ and corrupted feature random variable $\Tilde{X}:\Omega\rightarrow\Tilde{\mathcal{X}}$. Furthermore, we have a regular conditional distribution $Q_{\Tilde{X}|X}:\Sigma_{\Tilde{\mathcal{X}}}\times\mathcal{X}\rightarrow [0,1] $ connecting the true and corrupted feature space via $P_{\Tilde{X}}(\Tilde{A})=\int_{\mathcal{X}}Q_{\Tilde{X}|X=x}(\Tilde{A})P_X(dx)$ and $Q_{\Tilde{X}}(\Tilde{A})=\int_{\mathcal{X}}Q_{\Tilde{X}|X=x}(\Tilde{A})Q_X(dx)$ and $Q_{X, \Tilde{X}}(A\times \Tilde{A})=\int_A Q_{\Tilde{X}|X=x}(\Tilde{A})Q_X(dx)$. Thus, we get
$D_f(P_{\Tilde{X}}, Q_{\Tilde{X}})\leq D_f(P_X, Q_X)$.
\begin{remark}
    We note that this setting is equivalent to the usual kernel setting of the DPI. To see this, consider said kernel setting: Let $\nu, \mu$ be probability measures on $(\mathcal{X}, \Sigma_{\mathcal{X}})$ and $K$ be a Markov kernel from $(\mathcal{X}, \Sigma_{\mathcal{X}})$ to $(\Tilde{\mathcal{X}}, \Sigma_{\Tilde{\mathcal{X}}})$. Then, there exists an underlying measurable space $(\Omega, \mathcal{A})$ with probability measures $P, Q$ on it and random variables $X:(\Omega, \mathcal{A})\to (\mathcal{X}, \Sigma_{\mathcal{X}})$ and $\Tilde{X}:(\Omega, \mathcal{A})\to(\Tilde{\mathcal{X}}, \Sigma_{\Tilde{\mathcal{X}}})$ such that $Q_X=\nu$, $P_X=\mu$, $Q_{\Tilde{X}}=\nu K$, $P_{\Tilde{X}}=\mu K$ and $Q_{X, \Tilde{X}}(A\times \Tilde{A})=\int_A K(\Tilde{A}, x) Q_X(dx)$ for all $A\in\Sigma_{\mathcal{X}}$ and $\Tilde{A}\in\Sigma_{\Tilde{\mathcal{X}}}$, that is, $K$ is a regular conditional distribution of $\Tilde{X}$ given $X$ (under $Q$). To see this, just put $\Omega:=\mathcal{X}\times\mathcal{\Tilde{X}}$ and $\mathcal{A}=\Sigma_{\mathcal{X}}\otimes \Sigma_{\Tilde{\mathcal{X}}}$. Then by \cite[Theorem 14.23]{Klenke2007} there exist unique probability measures $Q:=\nu\otimes K$ and $P:=\mu\otimes K$ with $Q(A\times \Tilde{A})=\int_A K(\Tilde{A}, x) \nu(dx)$ and $P:=\mu\otimes K$ with $P(A\times \Tilde{A})=\int_A K(\Tilde{A}, x) \mu(dx)$. We thus define the random variables as the coordinate projections $X(x, \Tilde{x})=x$ and $\Tilde{X}(x, \Tilde{x})=\Tilde{x}$ and thus $\{X\in A, \Tilde{X}\in\Tilde{A}\}=A\times \Tilde{A}$. Hence, $Q_{X, \Tilde{X}}(A\times \Tilde{A})=Q(X\in A, \Tilde{X}\in\Tilde{A})=Q(A\times \Tilde{A})=\int_A K(\Tilde{A}, x)\nu(dx)$. Vice versa, the corruption setting directly implies the kernel setting via $Q_{\Tilde{X}|X=x}=K(\cdot, x)$ and $\nu = Q_X, \mu= P_X, Q_{\Tilde{X}}=\nu K, P_{\Tilde{X}}=\mu K$.
\end{remark}

For our further analysis let us assume $P\ll Q$ which implies $P_X\ll Q_X$ and $P_{\Tilde{X}}\ll Q_{\Tilde{X}}$ and furthermore we assume $D_f(P_{\Tilde{X}}, Q_{\Tilde{X}})<\infty$. We can then write the DPI gap according to theorem \ref{theorem:DPIgap} and remark \ref{remark:DPI_gap}(d) as 
\begin{align}
    D_f(P_X, Q_X)-D_f(P_{\Tilde{X}}, Q_{\Tilde{X}})&=\int_{\mathcal{X}}\int_{\Tilde{\mathcal{{X}}}}b_f\left(\frac{dP_X}{dQ_X},\frac{dP_{\Tilde{X}}}{dQ_{\Tilde{X}}}\right)Q_{\Tilde{X}|X=x}(d\Tilde{x})Q_X(dx)\nonumber\\
    &=\int_{\mathcal{X}\times\Tilde{\mathcal{X}}}b_f\left(\frac{dP_X}{dQ_X},\frac{dP_{\Tilde{X}}}{dQ_{\Tilde{X}}}\right)Q_{X, \Tilde{X}}(d(x, \Tilde{x}))\nonumber\\
    &=\int_{\Omega}b_f\left(\frac{dP_X}{dQ_X},\frac{dP_{\Tilde{X}}}{dQ_{\Tilde{X}}}\right)\circ(X, \Tilde{X}) Q(d\omega)\nonumber\\
    &=\int_{\Omega}b_f\left(\frac{dP_X}{dQ_X}\circ X,\frac{dP_{\Tilde{X}}}{dQ_{\Tilde{X}}}\circ\Tilde{X}\right)Q(d\omega)\nonumber\\
    &=\int_{\Omega}b_f\left(\mathbb{E}\biggl[\frac{dP}{dQ}\bigg|\sigma(X)\biggr],\mathbb{E}\biggl[\frac{dP}{dQ}\bigg|\sigma(\Tilde{X})\biggr]\right)
    Q(d\omega)\label{eq:DPIgapCondExp}.
    \end{align}
In the last equality we have used the fact that $\frac{dP_X}{dQ_X}\circ X$ is a version of $\mathbb{E}[\frac{dP}{dQ}|\sigma(X)]$ see lemma \ref{lemma:RadonNikodymDerivative_composed_with_X_is_the_condExpectation}.
We now give conditions when this gap is zero.
\begin{proposition}
\label{prop:DPI_gap_zero}
    Let $(\Omega, \mathcal{A})$ be a measurable space with probability measures $P\ll Q$ and random variables $X:(\Omega, \mathcal{A})\to (\mathcal{X}, \Sigma_{\mathcal{X}})$ and $\Tilde{X}:(\Omega, \mathcal{A})\to (\Tilde{\mathcal{X}}, \Sigma_{\Tilde{X}})$. Let $Q_{\Tilde{X}|X}:\Sigma_{\Tilde{\mathcal{X}}}\times \mathcal{X}\to[0, 1]$ be a regular conditional distribution that satisfies $P_{\Tilde{X}}(\Tilde{A})=\int_{\mathcal{X}}Q_{\Tilde{X}|X=x}(\Tilde{A})P_X(dx)$ for every $\Tilde{A}\in\Sigma_{\Tilde{\mathcal{X}}}$ and moreover let the "reverse" kernel $Q_{X|\Tilde{X}}:\Sigma_{\mathcal{X}}\times \mathcal{\Tilde{X}}\to [0, 1]$ exist. Let $f:(0, \infty)\to\mathbb{R}$ be strictly convex with $f(1)=0$ and $f(0):=\lim_{t\searrow 0}f(t)\in (-\infty, +\infty]$ and assume $f'\circ \frac{dP_{\Tilde{X}}}{dQ_{\Tilde{X}}}$ be $P_{\Tilde{X}}$-integrable and $D_f(P_{\Tilde{X}}, Q_{\Tilde{X}})<\infty$. Then, the following statements are equivalent:
    \begin{itemize}
        \item[(i)] $D_f(P_X, Q_X)=D_f(P_{\Tilde{X}}, Q_{\Tilde{X}})$ 
        \item[(ii)] $\frac{dP_X}{dQ_X}\circ X=\frac{dP_{\Tilde{X}}}{dQ_{\Tilde{X}}}\circ \Tilde{X}, Q$-a.e.
        \item[(iii)] There is a $\sigma(\Tilde{X})$-measurable random variable $Z:\Omega\to [0, \infty)$ such that  $Z=\mathbb{E}[\frac{dP}{dQ}|\sigma(X)]$, $Q$-a.e. 
        \item[(iv)]  $P_X(A)=\int_{\Tilde{\mathcal{X}}}Q_{X|\Tilde{X}=\Tilde{x}}(A)P_{\Tilde{X}}(d\Tilde{x})$ for all $A\in\Sigma_{\mathcal{X}}$.
    \end{itemize}
\end{proposition}
The proof is in appendix \ref{proof:prop:DPI_gap_zero}.

Let us denote by (iii b) the "reverse" statement of (iii): There is a $\sigma(X)$-measurable random variable $Z':\Omega\to [0, \infty)$ such that $Z'=\mathbb{E}[\frac{dP}{dQ}|\sigma(\Tilde{X})]$, $Q$-a.e.. This is necessary but not sufficient for the DPI gap to be zero, that is, whenever the DPI gap is zero (i.e., the statements of the proposition hold) then (iii b) holds as well, but if (iii b) holds this does not imply the gap is zero. If the corruption is deterministic, that is, there is measurable $\varphi:\mathcal{X}\to\Tilde{\mathcal{X}}$ with $\Tilde{X}=\varphi(X)$, then $\sigma(\Tilde{X})\subseteq\sigma(X)$. Conversely, if $\sigma(\Tilde{X})\subseteq\sigma(X)$ and $\Tilde{\mathcal{X}}$ is standard Borel, then the Doob Dynkin lemma provides such a measurable $\varphi$ with $\Tilde{X}=\varphi(X)$. For such a deterministic corruption, the kernel is $Q_{\Tilde{X}|X=x}=\delta_{\varphi(x)}$. Moreover, $\sigma(\Tilde{X})\subseteq\sigma(X)$ implies (iii b) but, as argued above, this does not force the gap to be zero. On the other hand, if $\mathcal{X}$ is standard Borel, then by the same argument as above, $\sigma(X)\subseteq\sigma(\Tilde{X})$ if and only if there exists a measurable $\psi:\Tilde{\mathcal{X}}\to\mathcal{X}$ that undoes the corruption via $X=\psi(\Tilde{X})$. In this case, we get a vanishing DPI gap, since $\sigma(X)\subseteq\sigma(\Tilde{X})$ implies (iii) which by the proposition is equivalent to the gap being zero. We can also see that this is a special case of (iv) since $Q_{X|\Tilde{X}=\Tilde{x}}=\delta_{\psi(\Tilde{x})}$.

We also note that a regular conditional distribution, $Q_{X|\Tilde{X}}$, if it exists, by definition satisfies $Q_{X}(A)=\int_{\Tilde{X}}Q_{X|\Tilde{X}=\Tilde{x}}(A)Q_{\Tilde{X}}(d\Tilde{x})$ for all $A\in\Sigma_{\mathcal{X}}$ which is not enough to force the gap to be zero. For that we need that the kernel satisfies in addition $P_{X}(A)=\int_{\Tilde{X}}Q_{X|\Tilde{X}=\Tilde{x}}(A)P_{\Tilde{X}}(d\Tilde{x})$ which is precisely the statement of (iv).

Regarding (iii), we note that $Z$ need not be $\sigma(X)$-measurable. If it was, it would even be a version of $\mathbb{E}[\frac{dP}{dQ}|\sigma(X)]$ and would then be measurable even w.r.t. $\sigma(X)\cap\sigma(\Tilde{X})$.

For our further analysis of the DPI gap we require the following lemma:
\begin{lemma}
\label{lemma:cond_exp_property_similar_to_tower}
    Let $(\Omega, \mathcal{A})$ be a measurable space with probability distributions $P\ll Q$ and let $X:(\Omega, \mathcal{A})\to (\mathcal{X}, \Sigma_{\mathcal{X}})$ and $\Tilde{X}:(\Omega, \mathcal{A})\to (\Tilde{\mathcal{X}}, \Sigma_{\Tilde{\mathcal{X}}})$ be random variables. Write $Q(\Tilde{X}\in\Tilde{A}|\sigma(X)):=\mathbb{E}[\mathbbold{1}_{\Tilde{X}}(\Tilde{A})|\sigma(X)]$ to denote a (not necessarily regular) conditional probability. Then, the following two statement are equivalent:
    \begin{itemize}
        \item[(i)] \begin{align}
            P_{\Tilde{X}}(\Tilde{A})=\int_{\mathcal{X}}Q(\Tilde{X}\in\Tilde{A}|X=x)P_X(dx), \quad \textup{ for all }\Tilde{A}\in\Sigma_{\Tilde{\mathcal{X}}}
        \end{align}
        \item[(ii)] \begin{align}
        \mathbb{E}\biggl[\frac{dP}{dQ}\bigg|\sigma(\Tilde{X})\biggr] = \mathbb{E}\Biggl[\mathbb{E}\biggl[\frac{dP}{dQ}\bigg|\sigma(X) \biggr]\Bigg|\sigma(\Tilde{X})\Biggr], \quad Q\text{-a.e..}
    \end{align}
    \end{itemize}
\end{lemma}
The proof is in Appendix \ref{proof:lemma:cond_exp_property_similar_to_tower}. Furthermore, (due to lemma \ref{lemma:RadonNikodymDerivative_composed_with_X_is_the_condExpectation}), this is equivalent to:
    \begin{align}
        \frac{dP_{\Tilde{X}}}{dQ_{\Tilde{X}}}\circ\Tilde{X}=\mathbb{E}\biggl[\frac{dP_X}{dQ_X}\circ X\bigg|\sigma(\Tilde{X})\biggr], \quad Q\text{-a.e.}.
    \end{align}
Moreover, if a regular version of $Q(\Tilde{X}\in\Tilde{A}|\sigma(X))$ exists, we get $P_{\Tilde{X}}(\Tilde{A})=\int_{\mathcal{X}}Q_{\Tilde{X}|X=x}(\Tilde{A})P_X(dx)$.

To get a different expression of the DPI gap, we use lemma \ref{lemma:cond_exp_property_similar_to_tower} to write the DPI gap as:
\begin{align}
    D_f(P_X, Q_X)-D_f(P_{\Tilde{X}}, Q_{\Tilde{X}}) &=\int_{\Omega}b_f\left(\mathbb{E}\biggl[\frac{dP}{dQ}\bigg|\sigma(X)\biggr],\mathbb{E}\biggl[\frac{dP}{dQ}\bigg|\sigma(\Tilde{X})\biggr]\right)\nonumber\\
     &=\int_{\Omega}b_f\left(\mathbb{E}\biggl[\frac{dP}{dQ}\bigg|\sigma(X)\biggr],\mathbb{E}\Biggl[\mathbb{E}\biggl[\frac{dP}{dQ}\bigg|\sigma(X) \biggr]\Bigg|\sigma(\Tilde{X})\Biggr]\right)
    Q(d\omega).
\end{align}
Now, in addition to $P\ll Q$ we will also assume $Q\ll P$ \footnote{It holds that $P\ll Q$ and $Q\ll P$ $\iff$ $P
\ll Q$ and $Q(dP/dQ=0)=0$. In particular, one can then choose a version of the density that maps to $(0, \infty)$.} and thus we can choose versions $dP/dQ>0$, $dP_{X}/dQ_X>0$ and $dP_{\Tilde{X}}/dQ_{\Tilde{X}}>0$ and consequently $\mathcal{Z}_0=\{dP_{\Tilde{X}}/dQ_{\Tilde{X}}>0\}=\Tilde{\mathcal{X}}$. It follows that also $\mathbb{E}[\frac{dP}{dQ}|\sigma(X)]=\frac{dP_X}{dQ_X}\circ X>0$ and $\mathbb{E}[\frac{dP}{dQ}|\sigma(\Tilde{X})]=\frac{dP_{\Tilde{X}}}{dQ_{\Tilde{X}}}\circ \Tilde{X}>0$
Hence, we can apply theorem \ref{theorem:CondMeanAsMinimizer} (which required open sets as a domain of the Bregman divergence). Using the notation $\mathcal{M}_{\sigma(\Tilde{X})}=\{Z:\Omega\rightarrow (0, \infty):Z\textup{ is }\sigma(\Tilde{X}) \textup{-measurable}\}$, provides 
\begin{align}
    \mathbb{E}\Biggl[\mathbb{E}\biggl[\frac{dP}{dQ}\bigg|\sigma(X) \biggr]\Bigg|\sigma(\Tilde{X})\Biggr]\in \argmin_{Z\in\mathcal{M}_{\sigma(\Tilde{X})}}\int_{\Omega}b_f\biggl(\mathbb{E}\biggl[\frac{dP}{dQ}\bigg|\sigma(X)\biggr], Z\biggr)Q(d\omega).
\end{align}
Consequently, 
\begin{align}
    D_f(P_X, Q_X)-D_f(P_{\Tilde{X}}, Q_{\Tilde{X}}) &=\int_{\Omega}b_f\left(\mathbb{E}\biggl[\frac{dP}{dQ}\bigg|\sigma(X)\biggr],\mathbb{E}\biggl[\frac{dP}{dQ}\bigg|\sigma(\Tilde{X})\biggr]\right)dQ\nonumber\\
    &=\min_{Z\in\mathcal{M}_{\sigma(\Tilde{X})}}\int_{\Omega}b_f\biggl(\mathbb{E}\biggl[\frac{dP}{dQ}\bigg|\sigma(X)\biggr], Z\biggr)dQ\\
    &=\min_{\varphi:\Tilde{\mathcal{X}}\to (0, \infty) \text{ measurable}}\int_{\Omega}b_f\biggl(\mathbb{E}\biggl[\frac{dP}{dQ}\bigg|\sigma(X)\biggr], \varphi(\Tilde{X})\biggr)dQ.
\end{align}
The last equality is the Doob-Dynkin lemma which says that $Z:\Omega\to (0, \infty)$ is $\sigma(\Tilde{X})$-measurable if and only there is $\varphi:\Tilde{\mathcal{X}}\rightarrow (0, \infty)$ measurable with $Z=\varphi\circ \Tilde{X}$. Hence, the above statement says that the information lost by corruption is equal to the minimal expected Bregman loss that a measurable function $\varphi$, that can only see the corruption $\Tilde{X}$, can achieve when predicting the likelihood ratio of $P$ and $Q$ on $\sigma(X)$\footnote{$\frac{dP}{dQ}$ is the likelihood ration on $\mathcal{A}$. When we only have access to the information in $\sigma(X)\subseteq\mathcal{A}$, then the likelihood ratio is given by the conditional expectation $\mathbb{E}[\frac{dP}{dQ}|\sigma(X)]=\frac{dP|_{\sigma(X)}}{dQ|_{\sigma(X)}}, Q$-a.s.}.
In particular, it says that the corrupted likelihood ratio $\mathbb{E}[\frac{dP}{dQ}|\sigma(\Tilde{X})]$ is an optimal predictor of the clean likelihood ratio $\mathbb{E}[\frac{dP}{dQ}|\sigma(X)]$, measured in terms of Bregman loss, when we only have access to the information from $\Tilde{X}$ and furthermore the DPI gap represents the irreducible prediction error. 

Let us briefly look at the important special case of $f(t)=(t-1)^2$ since this gives rise to the squared error loss, $b_f(x, y)=(x-y)^2$, which is defined on $\mathbb{R}\times\mathbb{R}$. For this special case, we drop the assumption $Q\ll P$ and only require $P\ll Q$ for what comes next. The corresponding $f$-divergence is the $\chi^2$-divergence, $D_f(P, Q)=D_{\chi^2}(P, Q)=\int \left(\frac{dP}{dQ}-1\right)^2 dQ$. Assuming $D_{\chi^2}(P_X, Q_X)<\infty$ gives all the required assumptions that $f'\circ\frac{dP_{\Tilde{X}}}{dQ_{\Tilde{X}}}$ be integrable, that $D_{\chi^2}(P_{\Tilde{X}}, Q_{\Tilde{X}})<\infty$ and that $\mathbb{E}[\frac{dP}{dQ}|\sigma(X)]\in L^2(Q)$. Thus, our result reads as\footnote{Let $B:=\{dP_{\Tilde{X}}/dQ_{\Tilde{X}}=0\}=\mathcal{\Tilde{X}}\setminus \mathcal{Z}_0$. Then, $\int_{\mathcal{X}}\int_{\Tilde{\mathcal{X}}}\mathbbold{1}_B(\Tilde{x})(\frac{dP_X}{dQ_X}(x)-\frac{dP_{\Tilde{X}}}{dQ_{\Tilde{X}}}(\Tilde{x}))^2 Q_{\Tilde{X}|X=x}(d\Tilde{x})Q_X(dx)=\int_{\mathcal{X}}(\frac{dP_X}{dQ_X}(x))^2 Q_{\Tilde{X}|X=x}(B)Q_X(dx)=0$, due to lemma \ref{lemma:DPI_gap_2} (iii).  Thus we can drop the indicator $\mathbbold{1}_{\mathcal{Z}_0}$ in the DPI gap formula. }
\begin{align}
     D_{\chi^2}(P_X, Q_X)-D_{\chi^2}(P_{\Tilde{X}}, Q_{\Tilde{X}})&=\int_{\Omega}\left(\mathbb{E}\biggl[\frac{dP}{dQ}\bigg|\sigma(X)\biggr]-\mathbb{E}\biggl[\frac{dP}{dQ}\bigg|\sigma(\Tilde{X})\biggr]\right)^2dQ\nonumber\\
    &=\min_{Z\in L^2(\Omega, \sigma(\Tilde{X}), Q)}\mathbb{E}\biggl[\biggl(\mathbb{E}\biggl[\frac{dP}{dQ}\bigg|\sigma(X)\biggr]- Z\biggr)^2\biggr].
    \label{eq:DPI_gap_projection_theorem}
\end{align}
Hence, we can write the minimum from the projection theorem for conditional expectation, theorem \ref{theorem:Projection_Cond_Exp}, as the DPI gap between $\chi^2$-divergences for the random variable $\mathbb{E}[dP/dQ|\sigma(X)]$. We extend this statement to general sub-$\sigma$-algebras $\mathcal{G}\subseteq\mathcal{A}$ and random variables  $Y\in L^2(Q)$ with $Y\geq 0$ and $\mathbb{E}_Q[Y]=1$ by putting $P(A):=\int_A Y dQ$ which implies $dP/dQ=Y$. Then, we simply choose $(\mathcal{X}, \Sigma_{\mathcal{X}})=(\Omega, \mathcal{A})$ and $X=\text{id}_{\Omega}$ and thus $\sigma(X)=\mathcal{A}$ and $\mathbb{E}_Q[dP/dQ|\sigma(X)]=dP/dQ=Y$. As the corrupted space we choose $(\Tilde{\mathcal{X}}, \Sigma_{\Tilde{\mathcal{X}}})=(\Omega, \mathcal{G})$ and $\Tilde{X}=\text{id}_{\Omega}$ and thus $\sigma(\Tilde{X})=\mathcal{G}$. Then, as the kernel, we put $Q_{\Tilde{X}|X=x}(\Tilde{A})=\delta_{x}(\Tilde{A})$, with the Dirac kernel $\delta$ from $(\Omega, \mathcal{A})$ to $(\Omega, \mathcal{G})$. Thus, our assumptions hold: $\int_{\mathcal{X}}Q_{\Tilde{X}|X=x}(\Tilde{A})Q_X(dx)=\int_{\Omega}\delta_{\omega}(\Tilde{A})Q(d\omega)=Q(\Tilde{A})=Q_{\Tilde{X}}(\Tilde{A})$. Likewise, we obtain $\int_{\mathcal{X}}Q_{\Tilde{X}|X=x}(\Tilde{A})P_X(dx)=P_{\Tilde{X}}(\Tilde{A})$ and $\int_A Q_{\Tilde{X}|X=x}(\Tilde{A})Q_X(dx)=Q(A\cap\Tilde{A})=Q_{X, \Tilde{X}}(A\times\Tilde{A})$. Hence, 
\begin{align}
     D_{\chi^2}(P, Q)-D_{\chi^2}(P|_{\mathcal{G}}, Q|_{\mathcal{G}})
    &=\min_{Z\in L^2(\Omega, \mathcal{G}, Q)}\mathbb{E}[(Y-Z)^2],
\end{align}
with $\mathbb{E}[Y|\mathcal{A}]=Y$, $Q$-a.e. and the minimum is attained at $\mathbb{E}[Y|\mathcal{G}]=\frac{dP|_{\mathcal{G}}}{dQ|_{\mathcal{G}}}$, $Q$-a.e.. We can extend this: Let $Y\in L^2(Q)$, and suppose there are $a>0$ and $b\in\mathbb{R}$, such that $Y'=aY+b\geq0$ with $E[Y']=1$. Since $\mathbb{E}[aY+b|\mathcal{G}]=a\mathbb{E}[Y|\mathcal{G}]+b$ and $\mathbb{E}[(aY+b-(aZ+b))^2]=a^2\mathbb{E}[(Y-Z)^2]$ and furthermore $Z\mapsto aZ+b$ is a bijection of the $\mathcal{G}$-measurable maps, for $Y'$ it holds
\begin{align}
    \frac{1}{a^2}(D_{\chi^2}(P', Q)-D_{\chi^2}(P'|_{\mathcal{G}}, Q|_{\mathcal{G}}))
    &=\min_{Z\in L^2(\Omega, \mathcal{G}, Q)}\mathbb{E}[(Y-Z)^2],
\end{align}
with minimizer $E[Y|\mathcal{G}]=\frac{1}{a}(\frac{dP'|_{\mathcal{G}}}{dQ|_{\mathcal{G}}}-b)$, $Q$-a.e., where $P'(A):=\int_A Y' \,dQ$. Finally if $Y$ is bounded from below, that is $\text{ess inf}_Q Y>-\infty$, put $a=1/(\mathbb{E}[Y]+1-\text{ess inf } Y)>0$ and $b=a(1-\text{ess inf } Y)$ and $Y'=aY+b$ then again the above equality applies. Hence, for any random variable in $L^2(Q)$ that is essentially bounded from below and any sub-$\sigma$-algebra $\mathcal{G}\subseteq\mathcal{A}$, the minimum squared error distance from the projection theorem is given by a DPI gap of $\chi^2$-divergences (times the constant $a^{-2}$).

\subsection{Data-Processing Inequality for sub-$\sigma$-algebras}
We will now show that the DPI can also be stated only in terms of sub-$\sigma$-algebras and conditional expectations. To this end, we require a condition that substitutes the assumption that $PK$ and $QK$ are obtained from $P$ and $Q$ via a Markov kernel $K$. Likewise, in the notation and setting of the previous subsection, we require an analogue for the regular conditional distribution $Q_{\Tilde{X}|X}$ that corrupts $P_X$ and $Q_X$ to $P_{\Tilde{X}}$ and $Q_{\Tilde{X}}$, respectively. Lemma \ref{lemma:cond_exp_property_similar_to_tower} provides the answer: The appropriate analogue is, given a measurable space $(\Omega, \mathcal{A})$ and probability measures $P\ll Q$ and sub-$\sigma$-algebras $\mathcal{G}, \mathcal{H}\subseteq\mathcal{A}$:
\begin{align}
        \mathbb{E}\left[\mathbb{E}\left[\frac{dP}{dQ}\middle|\mathcal{H}\right]\middle|\mathcal{G}\right]=\mathbb{E}\left[\frac{dP}{dQ}\middle|\mathcal{G}\right], \quad Q\textup{-a.s.}
        \label{eq:Markov_kernel_analogue_for_CondExp}
\end{align}
If $\mathcal{G}\subseteq\mathcal{H}$, this is merely the tower property. \\
In general, applying lemma \ref{lemma:cond_exp_property_similar_to_tower} to $X:=\textup{id}:(\Omega, \mathcal{A})\to(\Omega, \mathcal{H})$ and $\Tilde{X}:=\textup{id}:(\Omega, \mathcal{A})\to (\Omega, \mathcal{G})$ shows that the above condition is equivalent to $P(G)=\int_{\Omega} Q(G|\mathcal{H})dP$, for all $G\in\mathcal{G}$, where $Q(\cdot|\mathcal{H})$ is merely a conditional probability, so not necessarily a Markov kernel. 
However, in the corruption setting of the previous subsection, the existence of a regular conditional distribution $Q_{\Tilde{X}|X}$ is part of the model and it is assumed to satisfy $P_{\Tilde{X}}(\Tilde{A})=\int_{\mathcal{X}}Q_{\Tilde{X}|X=x}(\Tilde{A})P_X(dx)$, which is then precisely equivalent to our assumption \eqref{eq:Markov_kernel_analogue_for_CondExp}, which shows that it is the correct analogue condition to the existence of a kernel in the usual DPI setting.
We can now state the DPI:
\begin{theorem}[DPI for sub-$\sigma$-algebras]
    Let $(\Omega, \mathcal{A})$ be a measurable space and $P, Q$ probability measures satisfying $P\ll Q$. Let $\mathcal{G}, \mathcal{H}\subseteq \mathcal{A}$ be sub-$\sigma$-algebras. Furthermore, let $f:(0, \infty)\to\mathbb{R}$ be convex with $f(1)=0$ and continuous extension $f(0)=\lim_{t\searrow 0}f(t)\in (-\infty, \infty]$. By $P|_{\mathcal{C}}, Q|_{\mathcal{C}}$ we denote the restriction of $P, Q$ to $\mathcal{C}\in\{\mathcal{G}, \mathcal{H}\}$. Moreover, assume 
    \begin{align}
        \mathbb{E}\left[\mathbb{E}\left[\frac{dP}{dQ}\middle|\mathcal{H}\right]\middle|\mathcal{G}\right]=\mathbb{E}\left[\frac{dP}{dQ}\middle|\mathcal{G}\right], \quad Q\textup{-a.s.}
    \end{align}
    Then, 
    \begin{align}
        D_f(P|_{\mathcal{G}}, Q|_{\mathcal{G}})\leq D_f(P|_{\mathcal{H}}, Q|_{\mathcal{H}}).
    \end{align}
\end{theorem}
\begin{proof}
    By the considerations in remark \ref{remark:f_div_non_negative}, we can assume that $f\geq 0$.
    Moreover, for $\mathcal{C}\in\{\mathcal{G}, \mathcal{H}\}$, since $\frac{dP}{dQ}:\Omega\to[0, \infty)$, also $\mathbb{E}[\frac{dP}{dQ}|\mathcal{C}]\geq 0$ $Q$-a.s. (\cite[Theorem 8.14 (ii)]{Klenke2007}). Furthermore, from the defintion of conditional expectation, $\int_{\Omega}\mathbb{E}[\frac{dP}{dQ}|\mathcal{C}]dQ=\int_{\Omega}\frac{dP}{dQ}dQ=1<\infty$, thus $\mathbb{E}[\frac{dP}{dQ}|\mathcal{C}]<\infty$, $Q$-a.s.. The set $\{\mathbb{E}[\frac{dP}{dQ}|\mathcal{C}]<0\}\cup \{\mathbb{E}[\frac{dP}{dQ}|\mathcal{C}]=\infty\}$ is in $\mathcal{C}$ and $Q$-null. Thus from now on we assume that $\mathbb{E}[\frac{dP}{dQ}|\mathcal{C}]:\Omega\to[0, \infty)$ everywhere.
    
    By proposition \ref{prop:restricted_density_equal_to_cond_exp} the claim of the theorem is equivalent to 
    \begin{align}
        \int_{\Omega}f\left(\mathbb{E}\left[\frac{dP}{dQ}\middle|\mathcal{G}\right]\right)dQ\leq \int_{\Omega}f\left(\mathbb{E}\left[\frac{dP}{dQ}\middle|\mathcal{H}\right]\right)dQ.
    \end{align}
    This is an inequality between integrals of non-negative functions in $[0, \infty]$.
    Let $Y:= \mathbb{E}[\frac{dP}{dQ}|\mathcal{H}]:\Omega\rightarrow [0, \infty)$ be a fixed version. If $\int f(Y)dQ=\infty$, then the DPI holds trivially. If $\int f(Y)dQ<\infty$, then $f(Y)<\infty$ $Q$-a.s. and since $f$ is non-negative, it follows that $f(Y)$ is $Q$-integrable. To apply Jensen's inequality we have to make a case distinction due to the extension of $f$ from $(0, \infty)$ to $[0, \infty)$ where it could possibly take the value $\infty$ at 0. (i) Let $f(0)<\infty$. Then $f:[0, \infty)\to [0, \infty)$ thus we can invoke conditional Jensen's inequality as stated in \cite[Theorem 8.19]{Klenke2007}. (ii) Let $f(0)=\infty$. Then, since $f(Y)<\infty$, $Q$-a.s., $M:=\{f(Y)=\infty\}=\{Y=0\}\in\mathcal{H}$ is a $Q$-nullset, we may put $Y=1$ on $M$. Hence, $Y$ now takes values in the open interval $(0, \infty)$ and the conditional Jensen's inequality as stated in \cite[Theorem 15.3]{BauerProbabilityTheory} applies. In either of the two cases we obtain $f(\mathbb{E}[Y|\mathcal{G}])\leq\mathbb{E}[f(Y)|\mathcal{G}]$, $Q$-a.s., that is, 
    \begin{align}
        f\left(\mathbb{E}\left[\mathbb{E}\left[\frac{dP}{dQ}\middle|\mathcal{H} \right]\middle|\mathcal{G}\right]\right)\leq \mathbb{E}\left[f\left(\mathbb{E}\left[\frac{dP}{dQ}\middle|\mathcal{H} \right]\right)\middle|\mathcal{G}\right], \quad Q\textup{-a.s..}
    \end{align}
    Hence, with our assumption this gives 
    \begin{align}
        f\left(\mathbb{E}\left[\frac{dP}{dQ}\middle|\mathcal{G}\right]\right)\leq \mathbb{E}\left[f\left(\mathbb{E}\left[\frac{dP}{dQ}\middle|\mathcal{H} \right]\right)\middle|\mathcal{G}\right], \quad Q\textup{-a.s..}
    \end{align}
    The left-hand side is a non-negative measurable function. For the function on the right-hand side we use the definition of conditional expectation, giving us $\int_{\Omega} \mathbb{E}[f(Y)|\mathcal{G}]dQ=\int_{\Omega} f(Y) dQ$ and since $\int_{\Omega} f(Y) dQ<\infty$ by assumption, the function on the right hand side is furthermore integrable. Thus, monotonicity of integrals gives
    \begin{align}
        D_f(P|_{\mathcal{G}}, Q|_{\mathcal{G}})&= \int_{\Omega}f\left(\mathbb{E}\left[\frac{dP}{dQ}\middle|\mathcal{G}\right]\right)dQ\nonumber\\
        &\leq \int_{\Omega }f\left(\mathbb{E}\left[\frac{dP}{dQ}\middle|\mathcal{H}\right]\right)dQ=D_f(P|_{\mathcal{H}}, Q|_{\mathcal{H}}).
    \end{align}
\end{proof}
For $\mathcal{H}=\mathcal{A}$, this theorem is the well known special case $D_f(P|_{\mathcal{G}}, Q|_{\mathcal{G}})\leq D_f(P, Q)$ \cite[Corollary 2]{Liese_Vajda_2006}. Under the assumptions that $D_f(P|_{\mathcal{G}}, Q|_{\mathcal{G}})<\infty$ and that $f'\circ \mathbb{E}[dP/dQ|\mathcal{G}]$ is $P|_{\mathcal{G}}$-integrable, and using the convention in remark \ref{remark:DPI_gap} (d), the DPI gap can be shown to be 
\begin{align}
    D_f(P|_{\mathcal{H}}, Q|_{\mathcal{H}})-D_f(P|_{\mathcal{G}}, Q|_{\mathcal{G}})=\int_{\Omega}b_f\left(\mathbb{E}\left[\frac{dP}{dQ}\middle|\mathcal{H}\right], \mathbb{E}\left[\frac{dP}{dQ}\middle|\mathcal{G}\right]\right)dQ.
\end{align}
\begin{remark}
    We note that this setting with general sub-$\sigma$-algebras is equivalent to the corruption setting from the previous subsection (up to the existence of a regular conditional distribution). To see this consider the corruption setting: Let $(\Omega, \mathcal{A})$ be a measurable space with probability measures $P, Q$ and consider random variables $X:(\Omega, \mathcal{A})\to (\mathcal{X}, \Sigma_{\mathcal{X}})$ and $\Tilde{X}:(\Omega, \mathcal{A})\to (\Tilde{\mathcal{X}}, \Sigma_{\Tilde{\mathcal{X}}})$ and let $Q_{\Tilde{X}|X}$ be a regular conditional distribution of $\Tilde{X}$ given $X$, such that $P_{\Tilde{X}}(\Tilde{A})=\int_{\mathcal{X}}Q_{\Tilde{X}|X=x}(\Tilde{A})P_X(dx)$. Then, lemma \ref{lemma:cond_exp_property_similar_to_tower} gives $
        \mathbb{E}\left[\mathbb{E}\left[\frac{dP}{dQ}\middle|\mathcal{H}\right]\middle|\mathcal{G}\right]=\mathbb{E}\left[\frac{dP}{dQ}\middle|\mathcal{G}\right], Q\textup{-a.s.}$ with $\mathcal{H}=\sigma(X)$ and $\mathcal{G}=\sigma(\Tilde{X})$. Moreover, by lemma \ref{lemma:RadonNikodymDerivative_composed_with_X_is_the_condExpectation} we have $D_f(P_X, Q_X)=D_f(P|_{\mathcal{H}}, Q|_{\mathcal{H}})$ and $D_f(P_{\Tilde{X}}, Q_{\Tilde{X}})=D_f(P|_{\mathcal{G}}, Q|_{\mathcal{G}})$. Vice versa, if we start with $\mathcal{G}, \mathcal{H}\subseteq \mathcal{A}$ and the assumption $
        \mathbb{E}\left[\mathbb{E}\left[\frac{dP}{dQ}\middle|\mathcal{H}\right]\middle|\mathcal{G}\right]=\mathbb{E}\left[\frac{dP}{dQ}\middle|\mathcal{G}\right], Q\textup{-a.s.}$, then we can always find random variables such that $\mathcal{G}, \mathcal{H}$ are the $\sigma$-algebras generated by these random variables. Just put $X:=\textup{id}:(\Omega, \mathcal{A})\to (\Omega, \mathcal{H})$ and $\Tilde{X}:=\textup{id}:(\Omega, \mathcal{A})\to (\Omega, \mathcal{G})$. Then, $\sigma(X)=\mathcal{H}$ and $\sigma(\Tilde{X})=\mathcal{G}$ and $P_X=P|_{\mathcal{H}}, Q_X=Q|_{\mathcal{H}}, P_{\Tilde{X}}=P|_{\mathcal{G}}, Q_{\Tilde{X}}=Q|_{\mathcal{G}}$. If a regular conditional distribution $Q_{\Tilde{X}|X}$ exists, then, by definition $Q_{X, \Tilde{X}}(H\times G)=\int_H Q_{\Tilde{X}|X=x}(G)Q_X(dx)$ and by lemma \ref{lemma:cond_exp_property_similar_to_tower} $P_{\Tilde{X}}(G)=\int_{\mathcal{X}}Q_{\Tilde{X}|X=x}(G)P_X(dx)$.
\end{remark}

\section{Conclusion and Summary}
In this paper we have introduced a novel proof for the data processing inequality for $f$-divergences based on the convex perspective transform. Exploiting the measurable partition property of $f$-divergences allows to show the statement in full generality. We have furthermore examined another class of divergences, namely the Bregman divergences for which the DPI in general does not hold. We furthermore have generalized several results related to Bregman divergences, such as the property that the conditional expectation minimizes the expected Bregman divergence and the representation of the DPI gap as an integral over a one-dimensional Bregman divergence. We have then investigated the DPI gap, in particular, conditions when it is zero and have furthermore rephrased it as an optimization problem over expected Bregman divergences. In this context, we then have examined the important special case of the squared error loss, showing that the minimum in the projection theorem for conditional expectation for square integrable random variables can be written as a DPI gap between $\chi^2$-divergences. Finally, we prove the DPI for sub-$\sigma$-algebras and conditional expectations which turns out to be a generalization of the classical setting with Markov kernels.

\section*{Acknowledgments}
The authors thank the International Max Planck Research School for Intelligent Systems (IMPRS-IS)
for supporting RS.

\newpage

\appendix
\section{Appendix: Lemmata and Proofs}
\begin{lemma}
\label{lemma:perspective_transform_bounded_by_afine_function}
    Let $I=(0, \infty)$ and $\varphi:I\to \mathbb{R}$ convex. For all $x\in I$ and all $(u,v)\in [0, \infty)\times [0, \infty)$. Then, 
    \begin{align}
        \check{\varphi}(u, v)\geq\varphi(x) v +\varphi'_+(x)(u-xv).
    \end{align}
\end{lemma}
\begin{proof}
    By \cite[Theorem 3.8]{BauerProbabilityTheory}, $\varphi$ is continuous on $I$ its right-hand derivative $\varphi_+'$ exists on $I$ and 
    \begin{align}
        \varphi(y)\geq\varphi(x)+\varphi_+'(x)(y-x), \quad \textup{for all }x, y\in I. \label{eq:Bauer_theorem3.8}
    \end{align}
    Now fix $x\in I$. (i) $u,v>0$: Multiply \eqref{eq:Bauer_theorem3.8} with $y=u/v$ by $v$. (ii) $u=0,v>0$: Take the limit $\lim_{y\searrow 0}$ in \eqref{eq:Bauer_theorem3.8} which gives $\varphi(0)\geq \varphi(x)-x\varphi_+'(x)$. Then multiply by $v$. (iii) $u>0, v=0$: Divide \eqref{eq:Bauer_theorem3.8} by $y$ and take the limit $\lim_{y\to\infty}$. This gives $\varphi'(\infty)\geq\varphi_+'(x)$. Then multiply by $u$. (iv) $u=v=0$: Then both sides are 0.
\end{proof}

\begin{proof}[Proof of lemma \ref{lemma:Jensen_inequality_for_perspective}]
\label{Proof:lemma:Jensen_inequality_for_perspective}
    $\check{\varphi}(g_1, g_2)$ is measurable as the composition of measurable maps $z\mapsto (g_1(z), g_2(z))$ and $\check{\varphi}$. We show that $\int\check{\varphi}(g_1, g_2)d\mu$ is well defined in $(-\infty, +\infty]$: Applying lemma \ref{lemma:perspective_transform_bounded_by_afine_function} with $x=1$ leads to $\check{\varphi}(g_1, g_2)\geq \varphi(1)g_2+\varphi_+'(1)(g_1-g_2)=:h$ and thus $-\check{\varphi}(g_1, g_2)\leq -h$. It follows that $\check{\varphi}(g_1, g_2)^-=\max(-\check{\varphi}(g_1, g_2), 0)\leq\max(-h, 0)=h^-\leq |h|$. Moreover, $g_1, g_2\geq 0$, $\check{\varphi}(g_1, g_2)^-\leq |h|=|(\varphi(1)-\varphi_+'(1))g_2+\varphi_+'(1)g_1|\leq |\varphi(1)-\varphi_+'(1)|g_2+|\varphi_+'(1)|g_1$. Integrating both sides w.r.t. $\mu$, $\int\check{\varphi}(g_1, g_2)^-d\mu\leq |\varphi(1)-\varphi_+'(1)|\int g_2 d\mu+|\varphi_+'(1)|\int g_1d\mu<\infty$, since $\int g_2 d\mu<\infty$ and $\int g_1 d\mu<\infty$ and hence $\int\check{\varphi}(g_1, g_2)d\mu$ is well defined in $(-\infty, \infty]$. We now have to go through the four cases of the perspective with the definitions $m_1:=\int g_1 d\mu$ and $m_2:=\int g_2 d\mu$.
    \begin{itemize}
        \item[(i)] $m_1>0$ and $m_2>0$: Let $x=m_1 / m_2\in (0, \infty)$. Then, lemma \ref{lemma:perspective_transform_bounded_by_afine_function} with $(u, v)=(g_1(z), g_2(z))$ implies $\check{\varphi}(g_1(z), g_2(z))\geq\varphi(x) g_2(z) +\varphi'_+(x)(g_1(z)-xg_2(z))$ for $z\in\mathcal{X}$. Integrating both sides gives
        \begin{align}
            \int \check{\varphi}(g_1, g_2)d\mu\geq \varphi(x) m_2 +\varphi'_+(x)\left(m_1-\frac{m_1}{m_2}m_2\right)=\varphi\left(\frac{m_1}{m_2}\right)m_2=\check{\varphi}
            (m_1, m_2).  \nonumber      
        \end{align}
        \item[(ii)] $m_1=0$ and $m_2>0$: Since $g_1\geq 0$ and $m_1=0$, $g_1=0, \mu$-a.e.. For those $z\in\mathcal{X}$, such that $g_1(z)=0$, the definition of the perspective gives $\check{\varphi}(0, g_2(z))=g_2(z)\varphi(0)$ if $g_2(z)>0$ and thus, $\check{\varphi}(g_1, g_2)=g_2\varphi(0), \mu$-a.e. (if $g_2(z)=0$, then $\check{\varphi}(0,0)=0=0\varphi(0)=g_2(z)\varphi(0)$ with the convention $0\cdot\infty=0$. Thus, the previous equation as well holds for $g_2(z)=0$). Now, if $\varphi(0)<\infty$, $\int\check{\varphi}(g_1, g_2)d\mu=\varphi(0)\int g_2 d\mu=\varphi(0)m_2=\check{\varphi}(0, m_2)$. Contrariwise, if $\varphi(0)=+\infty$, then $g_2 \varphi(0)=+\infty$ on the set $\{g_2>0\}$ which has positive measure, i.e. $\mu(\{g_2>0\})>0$, since $m_2>0$. Thus, $g_2 \varphi(0)=\infty \mathbbold{1}_{\{g_2>0\}}\geq n \mathbbold{1}_{\{g_2>0\}}$ for every $n\in\mathbb{N}$ and it follows that $\int\check{\varphi}(g_1, g_2)d\mu\geq\int n\mathbbold{1}_{\{g_2>0\}}d\mu = n \mu(\{g_2>0\})$ for every $n$ and it follows that $\int \check{\varphi}(g_1, g_2)d\mu=\infty$. Consequently, $\int\check{\varphi}(g_1, g_2)d\mu=\infty=\infty m_2=\varphi(0) m_2=\check{\varphi}(0, m_2)$.
        \item[(iii)] $m_1>0$ and $m_2=0$: Here, $g_2=0, \mu$-a.e. and $\check{\varphi}(g_1, g_2)=g_1\varphi'(\infty), \mu$-a.e., where $\varphi'(\infty):=\lim_{t\searrow0} t\varphi(1/t)$. Then with the same reasoning as in (ii) with $\varphi(0)$ substituted by $\varphi'(\infty)$ and $\{g_2>0\}$ replaced by $\{g_1>0\}$, we obtain $\int \check{\varphi}(g_1, g_2)d\mu=m_1\varphi'(\infty)=\check{\varphi}(m_1, 0)$.
        \item[(iv)] $m_1=m_2=0$: Then, both $g_1$ and $g_2$ are zero $\mu$-a.e., so $\check{\varphi}(g_1, g_2)=0, \mu$-a.e. and then both sides are zero.
    \end{itemize}
    
\end{proof}

\begin{proof}[Proof of proposition \ref{prop:f-divergence-supremum-of-finite-space}]
\label{proof:prop:f-divergence-supremum-of-finite-space}
    Let $\mu$ be a $\sigma$-finite measure with $P, Q\ll\mu$ and let $p, q$ be versions of $dP/d\mu$ and $dQ/d\mu$, respectively, each taking values in $[0,\infty)$. Then, $D_f(P, Q)=\int_{\mathcal{X}}\check{f}(p, q)d\mu$ and by lemma \ref{lemma:Jensen_inequality_for_perspective} the integral is well-defined taking values in $(-\infty, +\infty]$.\\
    "$\geq$": Fix a finite measurable partition $\{E_1, ..., E_n\}$ of $\mathcal{X}$. For each $i$, the functions $g_1:=p\, \mathbbold{1}_{E_i}$ and $g_2:=q\,\mathbbold{1}_{E_i}$ are measurable and non-negative with $\int_{\mathcal{X}} g_1 d\mu = P(E_i)\leq 1$ and $\int_{\mathcal{X}}g_2d\mu=Q(E_i)\leq 1$. Then, applying lemma \ref{lemma:Jensen_inequality_for_perspective} with these $g_1$ and $g_2$ we obtain $\check{f}(P(E_i), Q(E_i))\leq \int_{\mathcal{X}}\check{f}(p \mathbbold{1}_{E_i}, q \mathbbold{1}_{E_i})d\mu$. Due to the homogeneity of the perspective (and $\check{f}(0, 0)=0$), we get for each $x\in\mathcal{X}$, $\check{f}(p(x)\mathbbold{1}_{E_i}(x), q(x)\mathbbold{1}_{E_i}(x))=\mathbbold{1}_{E_i}(x)\check{f}(p(x), q(x))$. Thus,  $\check{f}(P(E_i), Q(E_i))\leq \int_{\mathcal{X}}\check{f}(p \mathbbold{1}_{E_i}, q \mathbbold{1}_{E_i})d\mu=\int_{\mathcal{X}}\mathbbold{1}_{E_i}\check{f}(p, q)d\mu=\int_{E_i}\check{f}(p, q)d\mu$. We now sum both sides over all $n$, which is allowed since both sides take values in $(-\infty, +\infty]$ (the LHS because $\check{f}$ takes these values and the RHS we have shown at the begin of the proof) and thus we avoid $\infty-\infty$ expressions and can write $\sum_{i=1}^n\check{f}(P(E_i), Q(E_i))\leq \sum_{i=1}^n\int_{E_i}\check{f}(p, q)d\mu=\int_{\mathcal{X}}\check{f}(p, q)d\mu=D_f(P, Q)$, where the first equality is again justified by the integral taking values in $(-\infty, +\infty]$. It follows that the supremum over all finite measurable partitions is at most $D_f(P, Q)$.\\
    "$\leq$": This is proven in the second part of the proof in \cite[Theorem 7.6]{InformationTheoryBook} which does not rely on the DPI. The claim was first proven by \cite{gilardoni2009gel}.
\end{proof}

For the proof of theorem \ref{theorem:CondMeanAsMinimizer}
we need to ensure the measurability of the subgradient mapping which is done in the following lemma. For its proof we need some definitions, for which we follow \cite{InfiniteDimensionalAnalysis} chapter 17 and 18. A set-valued map (also called correspondence or multifunction) $\varphi$ is a map that assigns to each $x\in \mathcal{X}$ a subset $\varphi(x)$ of $\mathcal{Y}$. We adopt the convention of viewing $\varphi$ as a multivalued function from $\mathcal{X}$ to $\mathcal{Y}$ rather than a function from $\mathcal{X}$ to the power set $\mathfrak{P}(\mathcal{Y})$. For set-valued maps there exist two notions of inverse image, which both coincide in case that $\varphi$ is singleton-valued (i.e., a usual function). The upper (strong) inverse image of a set-valued map $\varphi$ is defined by $\varphi^u[A]:=\{x\in\mathcal{X}:\varphi(x)\subseteq A\}$ for $A\subseteq\mathcal{Y}$ and its lower (weak) inverse image is defined by $\varphi^l[A]:=\{x\in\mathcal{X}:\varphi(x)\cap A\neq\emptyset\}$. The set-valued map $\varphi$ is called upper semicontinuous (\cite{InfiniteDimensionalAnalysis} call this upper hemicontinuous) at $x\in \mathcal{X}$ if for every neighborhood $U$ with $\varphi(x)\subseteq U$ there is a neighborhood $V$ of $x$ such that for every $z\in V$, $\varphi(z)\subseteq U$, or, in other words, that $\varphi^u[U]$ is a neighborhood of $x$. The map is called upper semicontinuous if it is upper semicontinuous for every $x\in \mathcal{X}$. Let us now equip $\mathcal{X}$ with a $\sigma$-algebra $\Sigma_{\mathcal{X}}$ and let $\mathcal{Y}$ be a topological space equipped with its Borel-$\sigma$-algebra $\mathcal{B}(\mathcal{Y})$. Then, a set-valued map $\varphi$ is called weakly measurable if $\varphi^l[U]\in\Sigma_{\mathcal{X}}$ for every open set $U\subseteq\mathcal{Y}$. Moreover, $\varphi$ is called measurable if $\varphi^l[K]\in\Sigma_{\mathcal{X}}$ for every closed set $K\subseteq\mathcal{Y}$.
\begin{lemma}
\label{lemma:Gradient_and_Subgradient_measurable}
    Let $\phi:U\rightarrow\mathbb{R}$ be a convex function, $U\subseteq\mathbb{R}^n$ open and convex.  Then the subdifferential admits a measurable selection, that is, there exists a $\mathcal{B}(\mathbb{R}^n)|_U$-$\mathcal{B}(\mathbb{R}^n)$-measurable function $h:U\rightarrow\mathbb{R}^n$ such that $ h(x)\in \partial\phi(x)$ for every $x\in U$. In particular, if $\phi$ is differentiable then $\nabla \phi:U\rightarrow \mathbb{R}^n$ is $\mathcal{B}(\mathbb{R}^n)|_U$-$\mathcal{B}(\mathbb{R}^n)$-measurable.
\end{lemma}
\begin{proof}
 Since $\phi$ is convex and defined on an open domain, it has a non-empty subdifferential $\partial \phi(x)$ at every point $x\in U$ due to proposition \ref{prop:Subdifferential_is_nonempty}. We show that the subdifferential admits a measurable selection, that is, there exists a $\mathcal{B}(\mathbb{R}^n)|_U$-$\mathcal{B}(\mathbb{R}^n)$ measurable function $h:U\rightarrow\mathbb{R}^n$ such that $ h(x)\in \partial\phi(x)$ for every $x\in U$. To see this, we first note that for every $x\in U$, $\partial\phi(x)$ is non-empty and closed (in fact compact) \cite[Proposition 2.47]{AnEasyPath}. Furthermore,  \cite[Proposition 6.1.1]{borwein2010convex} implies that the set-valued map $x\mapsto\partial \phi(x)$ is upper semicontinuous.  \cite[Lemma 17.4]{InfiniteDimensionalAnalysis} says that a set-valued map is upper semicontinuous if and only if the lower inverse image of every closed subset of its co-domain is closed. For the subdifferential mapping $x\mapsto \partial \phi(x)$, $x\in U$, this means that $(\partial \phi)^l [K]$ is closed in $U$ for every closed set $K\subseteq\mathbb{R}^n$. That is, $(\partial \phi)^l [K]=U\cap C$ for some closed set $C\subseteq \mathbb{R}^n$ by the definition of a relatively closed set. Since $C\in\mathcal{B}(\mathbb{R}^n)$, it follows that $(\partial \phi)^l [K]\in \mathcal{B}(\mathbb{R}^n)|_U$ for every closed subset $K\subseteq\mathbb{R}^n$. This, however, is precisely the definition of a measurable set-valued map and thus $x\mapsto\partial \phi(x)$ is measurable.  [Lemma 18.2]\cite{InfiniteDimensionalAnalysis} then implies that the subdifferential mapping is also weakly measurable. Thus, we have now shown that $x\mapsto\partial \phi(x)$ is weakly measurable with $\partial \phi(x)$ being non-empty and closed for every $x\in U$ and hence we can invoke the Kuratowski–Ryll-Nardzewski selection theorem \cite[Theorem 18.13]{InfiniteDimensionalAnalysis}, which provides a measurable selector as demanded. If $\phi$ is differentiable at $x\in U$, then the subdifferential is a singleton set only containing the gradient, $\partial \phi(x)=\{\nabla \phi(x)\}$ \cite[Theorem 25.1]{ConvexAnalysisRockafellar}, thus $h(x)=\nabla \phi(x)$. In particular, if $\phi$ is differentiable on $U$, then $\nabla \phi=h$ is $\mathcal{B}(\mathbb{R}^n)|_U$-$\mathcal{B}(\mathbb{R}^n)$-measurable.
\end{proof}

\begin{lemma}[\cite{AGraduateCourseOnStatisticalInference}]
\label{lemma:RadonNikodymDerivative_composed_with_X_is_the_condExpectation}
    Let $(\Omega, \mathcal{A})$ and $(\mathcal{X}, \Sigma_{\mathcal{X}})$ be measurable spaces. Let $X:\Omega\rightarrow X$ be an $\mathcal{A}$-$\Sigma_{\mathcal{X}}$-measurable function and $P, Q$ probability measures on $(\Omega, \mathcal{A})$ with $P\ll Q$. Then $P_{X}\ll Q_{X}$ and
    \begin{align}
        \frac{dP_{X}}{dQ_{X}}&=\mathbb{E}_Q\biggl[\frac{dP}{dQ}\bigg|X=\cdot\biggr], \quad Q_X\textup{-a.s.}\\
        \frac{dP_{X}}{dQ_{X}}\circ X&=\mathbb{E}_Q\biggl[\frac{dP}{dQ}\bigg|\sigma(X)\biggr]=:\mathbb{E}_Q\biggl[\frac{dP}{dQ}\bigg|X\biggr], \quad Q\textup{-a.s.},
    \end{align}
    where $\sigma(X)=\{X^{-1}[F]\in\mathcal{A}:F\in\Sigma_{\mathcal{X}}\}\subseteq\mathcal{A}$ is the $\sigma$-algebra generated by $X$ and $dP/dQ:\Omega\rightarrow \mathbb{R}_{\geq 0}$ and $dP_X/dQ_{X}:X\rightarrow \mathbb{R}_{\geq 0}$ are Radon-Nikodym derivatives. 
\end{lemma}
\begin{proof}
    Since $P_{X}\ll Q_{X}$ and $dP_{X}/dQ_{X}:X\rightarrow\mathbb{R}_{\geq 0}$ is non-negative and ($\Sigma_{\mathcal{X}}$-)measurable, we get for all $F\in\Sigma_{\mathcal{X}}$ (see e.g. \cite{Royden}, exercise 54):
    \begin{align}
        \int\limits_F dP_X = \int\limits_F\frac{dP_X}{dQ_{X}}dQ_{X}.
    \end{align}
    Using the change of variable theorem for pushforward measures we obtain for $X^{-1}[F]:=\{\omega\in\Omega:X(\omega)\in F\}$
    \begin{align}
        \int\limits_F dP_{X}=\int\limits_{X^{-1}[F]}dP
    \end{align}
    and
    \begin{align}
        \int\limits_F \frac{dP_{X}}{dQ_{X}}dQ_{X}=\int\limits_{X^{-1}[F]}\frac{dP_{X}}{dQ_{X}}\circ X \, dQ.
    \end{align}
    Thus, in total we get
    \begin{align}
        \int\limits_{X^{-1}[F]}dP=\int\limits_F dP_{X}=\int\limits_F\frac{dP_X}{dQ_{X}}dQ_{X}=\int\limits_{X^{-1}[F]}\frac{dP_{X}}{dQ_{X}}\circ X \, dQ.
        \label{eq:Proof:PushforwardDensityEqualCondExp}
    \end{align}
     Since $P\ll Q$ by assumption and hence $dP/dQ:\Omega\rightarrow\mathbb{R}_{\geq 0}$ is non-negative and ($\mathcal{A}$-)measurable, we have for all $A\in\mathcal{A}$
    \begin{align}
        \int\limits_{A} dP=\int\limits_A \frac{dP}{dQ}dQ.
    \end{align}
    We now recall that the $\sigma$-algebra generated by the random variable $X$ consists of all sets of the form $X^{-1}[F]$, $F\in\Sigma_{\mathcal{X}}$. More precisely, $\sigma(X)=\{X^{-1}[F]\in\mathcal{A}:F\in\Sigma_{\mathcal{X}}\}\subseteq\mathcal{A}$. Hence it holds for all $X^{-1}[F]\in\sigma(X)$ that
    \begin{align}
        \int\limits_{X^{-1}[F]}dP = \int\limits_{X^{-1}[F]}\frac{dP}{dQ}dQ.
    \end{align}
    Inserting \eqref{eq:Proof:PushforwardDensityEqualCondExp} and renaming $C:=X^{-1}[F]\in\sigma(X)$ we get
    \begin{align}
        \int\limits_C\frac{dP}{dQ}dQ = \int\limits_C\frac{dP_{X}}{dQ_{X}}\circ X \, dQ, \quad C\in\sigma(X).
    \end{align}
    This is nothing but the definition of the conditional expectation of the random variable $dP/dQ$ given the sub-$\sigma$-algebra $\sigma(X)\subseteq \mathcal{A}$. Thus
    \begin{align}
        \frac{dP_{X}}{dQ_{X}}\circ X = \mathbb{E}_Q\biggl[\frac{dP}{dQ}\bigg|\sigma(X)\biggr],\quad Q \textup{-a.s.}
    \end{align}
    This equality holds up to a $Q$-nullset $N\in\sigma(X)$. Since $\mathbb{E}_Q[\frac{dP}{dQ}|\sigma(X)]=\mathbb{E}_Q[\frac{dP}{dQ}|X=\cdot]\circ X$, $Q$-a.s. we also obtain
    \begin{align}
        \frac{dP_{X}}{dQ_{X}}=\mathbb{E}_Q\biggl[\frac{dP}{dQ}\bigg|X=\cdot\biggr], \quad Q_X \textup{-a.s.}
    \end{align}
\end{proof}

\begin{proof}[Proof of lemma \ref{lemma:cond_exp_property_similar_to_tower}]
\label{proof:lemma:cond_exp_property_similar_to_tower}
    We denote by $\mathbb{E}\biggl[\frac{dP}{dQ}\bigg|\sigma(X)\biggr]$ a fixed version of that conditional expectation, taking values in $[0, \infty)$. Moreover, for every $\Tilde{A}$, we call $k_{\Tilde{A}}$ a $[0, 1]$-valued version of $Q(\Tilde{X}\in\Tilde{A}|\sigma(X))$ (such a version always exists, since $Q(\Tilde{X}\in\Tilde{A}|\sigma(X))$ takes values in $[0, 1]$-a.s.). Then, applying \cite[Lemma 15.4]{BauerProbabilityTheory} twice, we obtain
    \begin{align}
        \int_{\Omega}\mathbb{E}\biggl[\frac{dP}{dQ}\bigg|\sigma(X)\biggr] \mathbbold{1}_{\Tilde{A}}(\Tilde{X})\,dQ&=\int_{\Omega }\mathbb{E}\biggl[\frac{dP}{dQ}\bigg|\sigma(X)\biggr]k_{\Tilde{A}}\,dQ=\int_{\Omega}\frac{dP}{dQ}k_{\Tilde{A}}dQ\nonumber\\
        &=\int_{\Omega}k_{\Tilde{A}}dP=\int_{\mathcal{X}}Q(\Tilde{X}\in\Tilde{A}|X=x)dP_X,
        \label{eq:proof:lemma:cond_exp_property_similar_to_tower_1}
    \end{align}
    where had applied the lemma in the first equality with $V=\mathbbold{1}_{\Tilde{A}}(\Tilde{X}), V_0=k_{\Tilde{A}}, U=\mathbb{E}\biggl[\frac{dP}{dQ}\bigg|\sigma(X)\biggr]$ and in the second equality with $V=dP/dQ, V_0=\mathbb{E}\biggl[\frac{dP}{dQ}\bigg|\sigma(X)\biggr], U=k_{\Tilde{A}}$.
    On the other hand we also have 
    \begin{align}
    P_{\Tilde{X}}(\Tilde{A})
        &=\int_{\Tilde{A}}\frac{dP_{\Tilde{X}}}{dQ_{\Tilde{X}}}dQ_{\Tilde{X}}=\int_{\Omega}\frac{dP_{\Tilde{X}}}{dQ_{\Tilde{X}}}(\Tilde{X})\mathbbold{1}_{\Tilde{A}}(\Tilde{X})dQ\nonumber\\
        &=\int_{\Omega}\mathbb{E}\biggl[\frac{dP}{dQ}\bigg|\sigma(\Tilde{X})\biggr]\mathbbold{1}_{\Tilde{A}}(\Tilde{X})dQ.
        \label{eq:proof:lemma:cond_exp_property_similar_to_tower_2}
    \end{align}
    (i)$\implies$ (ii):\\
    By (i), the RHS of \eqref{eq:proof:lemma:cond_exp_property_similar_to_tower_1} and the LHS of \eqref{eq:proof:lemma:cond_exp_property_similar_to_tower_2} are equal for every $\Tilde{A}\in\Sigma_{\Tilde{\mathcal{X}}}$. Thus, also $\int_{\Omega}\mathbb{E}\biggl[\frac{dP}{dQ}\bigg|\sigma(X)\biggr] \mathbbold{1}_{\Tilde{A}}(\Tilde{X})\,dQ=\int_{\Omega}\mathbb{E}\biggl[\frac{dP}{dQ}\bigg|\sigma(\Tilde{X})\biggr]\mathbbold{1}_{\Tilde{A}}(\Tilde{X})dQ$.
    Since $\sigma(\Tilde{X})=\{\Tilde{X}^{-1}[\Tilde{A}]:\Tilde{A}\in\Sigma_{\Tilde{\mathcal{X}}}\}$, this is precisely the definition of conditional expectation and thus we have shown that that $\mathbb{E}\biggl[\frac{dP}{dQ}\bigg|\sigma(\Tilde{X})\biggr]$ is a version of the conditional expectation of $\mathbb{E}\biggl[\frac{dP}{dQ}\bigg|\sigma(X)\biggr]$, that is $\mathbb{E}\biggl[\frac{dP}{dQ}\bigg|\sigma(\Tilde{X})\biggr]=\mathbb{E}\Biggl[\mathbb{E}\biggl[\frac{dP}{dQ}\bigg|\sigma(X) \biggr]\Bigg|\sigma(\Tilde{X})\Biggr]$, $Q$-a.e..\\
    (ii)$\implies$(i):\\
    With (ii) and observing again that $\sigma(\Tilde{X})=\{\Tilde{X}^{-1}[\Tilde{A}]:\Tilde{A}\in\Sigma_{\Tilde{\mathcal{X}}}\}$ by the definition of conditional expectation we get that the LHS of \eqref{eq:proof:lemma:cond_exp_property_similar_to_tower_1} and the RHS of \eqref{eq:proof:lemma:cond_exp_property_similar_to_tower_2} coincide and thus also $P_{\Tilde{X}}(\Tilde{A})=\int_{\mathcal{X}}\int_{\mathcal{X}}Q(\Tilde{X}\in\Tilde{A}|X=x)dP_X$ for all $\Tilde{A}$.
\end{proof}

 \begin{lemma}
 \label{lemma:DPI_gap_lemma}
     Let $(\mathcal{X}, \Sigma_{\mathcal{X}})$ and $(\mathcal{Z}, \Sigma_{\mathcal{Z}})$ be measurable spaces and let $K:\Sigma_{\mathcal{Z}}\times\mathcal{X}\rightarrow [0, 1]$ be a Markov kernel. Furthermore, let $P$ be a probability measure on $(\mathcal{X}, \Sigma_{\mathcal{X}})$ and we define $PK:=\int_{\mathcal{X}} K(\cdot, x)P(dx)$. By $P\otimes K$ we denote the probability measure on $(\mathcal{X}\times\mathcal{Z}, \Sigma_{\mathcal{X}}\otimes\Sigma_{\mathcal{Z}})$ defined by $(P\otimes K)(A\times B)=\int_A K(B, x)P(dx)$ \cite[Corollary 14.23]{Klenke2007}. For a $\Sigma_{\mathcal{X}}\otimes\Sigma_{\mathcal{Z}}$-measurable function $g:\mathcal{X}\times\mathcal{Z}\to (-\infty, +\infty]$ we define:
     \begin{align}
         I_P(g):=\int_{\mathcal{X}}\int_{\mathcal{Z}}g(x, z)K(dz, x)P(dx).
     \end{align}
     Then, 
     \begin{itemize}
         \item[(i)] If $g\geq 0$, then $I_P(g)\in [0, \infty]$ is well defined. If $I_P(g^-)<\infty$, then for $P$-a.e. $x$, the inner integral $\int_{\mathcal{Z}}g(x, z)K(dz, x)$ is well defined and takes values in $(-\infty, +\infty]$ and $I_P(g)$ is well defined in $(-\infty, +\infty]$. In both cases, we have $I_P(g)=\int_{\mathcal{X}\times\mathcal{Z}}g\,  d(P\otimes K)$. 
         \item[(ii)] If $g:\mathcal{X}\times\mathcal{Z}\to\mathbb{R}$ and $h:\mathcal{X}\times\mathcal{Z}\to (-\infty, +\infty]$ are measurable and $I_P(|g|)<\infty$ and $I_P(h^-)<\infty$, then $I_P(g+h)=I_P(g)+I_P(h)\in(-\infty, +\infty]$ 
         \item[(iii)] Let $k:\mathcal{Z}\to\mathbb{R}$ or $k:\mathcal{Z}\to [0, \infty]
         $ be measurable. Then $\int_{\mathcal{Z}} |k|dPK=\int_{\mathcal{X}}\int_{\mathcal{Z}}|k(z)|K(dz, x)P(dx)$. If $k\geq 0$ or $k$ is $PK$-integrable, then $\int_{\mathcal{Z}} k\,dPK=\int_{\mathcal{X}}\int_{\mathcal{Z}} k(z) K(dz, x)P(dx)$.
     \end{itemize}
     \end{lemma}
     \begin{proof}
         (i): Let first $g\geq 0$. Then, the map $x\mapsto\int_{\mathcal{Z}}g(x, z)K(dz, x)$ is measurable by \cite[Lemma 14.20]{Klenke2007}. Thus $I_P(g)$ is well defined, with values in $[0, \infty]$ and \cite[Theorem 14.29]{Klenke2007} gives $I_P(g)=\int_{\mathcal{X}\times\mathcal{Z}}g\,  d(P\otimes K)$. We now consider $g$, not necessarily non-negative, with $I_P(g^-)<\infty$ and define $\psi_1(x):=\int_{\mathcal{Z}}g^{+}(x, z)K(dz, x)\in [0, \infty]$ and $\psi_2(x):=\int_{\mathcal{Z}}g^{-}(x, z)K(dz, x)\in [0, \infty]$ which are measurable by the first part and $\int_{\mathcal{X}}\psi_1 dP=\int g^+ d(P\otimes K) \in[0, \infty]$ and $\int_{\mathcal{X}}\psi_2 dP =\int g^- d(P\otimes K)=I_P(g^-)<\infty$ (Here, $g^+$ may take the value $+\infty$, while $g^-$ is real-valued since $g$ does not take the value $-\infty$). Thus, $\psi_2<\infty$ $P$-a.e.. Call the $P$-nullset $N:=\{\psi_2=\infty\}$. For every $x\in N^c$, \cite[Definition 4.7]{Klenke2007} applied to $K(\cdot, x)$ and the $(-\infty, +\infty]$-valued function $z\mapsto g(x, z)$, shows that the inter integral of $g$ is well defined and equals $\int_{\mathcal{Z}}g(x, z) K(dz, x)=\psi_1(x)-\psi_2(x)\in(-\infty, +\infty]$ .
         Thus, $\psi_1(x)-\psi_2(x)$ is defined $P$-a.e., it is a difference of non-negative measurable functions, which take the value infinity simultaneously at most on the null set $N$, since $\{\psi_1=\infty\}\cap\{\psi_2=\infty\}\subseteq\{\psi_2=\infty\}=N$ and $\psi_2$ has finite integral. Thus \cite[Chapter VI.4 (4.2)]{Doob_Measure_theory} gives $\int_{\mathcal{X}}(\psi_1-\psi_2)dP=\int_{\mathcal{X}}\psi_1 dP-\int_{\mathcal{X}}\psi_2 dP$. In total, 
         \begin{align}
             I_P(g)&=\int_{\mathcal{X}}(\psi_1-\psi_2)dP=\int_{\mathcal{X}}\psi_1 dP-\int_{\mathcal{X}}\psi_2 dP\nonumber\\
             &=\int g^+ d(P\otimes K)-\int g^- d(P\otimes K)=\int g\, d(P\otimes K)\nonumber.
         \end{align}
        The third equality is due to the first part of the proof and the last equality is \cite[Definition 4.7]{Klenke2007}, which applies since $\int g^- d(P\otimes K)<\infty$.

        (ii) Since $|g|\geq 0$ and $I_P(|g|)<\infty$, (i) gives $\infty>I_P(|g|)=\int |g|\,d(P\otimes K)$ and hence $g$ is $(P\otimes K)$ integrable. In particular $I_P(g^-)\leq I_P(|g|)<\infty$ so (i) gives $I_P(g)=\int g \, d(P\otimes K)\in \mathbb{R}$. Also, by assumption, $I_P(h^-)<\infty$ and thus by (i) $I_P(h)=\int h\, d(P\otimes K)\in (-\infty, +\infty]$. Since $g$ is real-valued and $h$ does not take the value $-\infty$, the sum $g+h$ is well-defined with values in $(-\infty, +\infty]$. Moreover, $(g+h)^-\leq |g|+h^-$ and since $(g+h)^-$ is non-negative, (i) applies and provides $I_P((g+h)^-)=\int (g+h)^- d(P\otimes K)\leq \int |g| d(P\otimes K) + \int h^- d(P\otimes K) <\infty$ and thus (i) also gives $I_P(g+h)=\int (g+h) d(P\otimes K)\in(-\infty, +\infty]$. We have the following chain of equations:
        \begin{align}
            I_P(g+h)=\int (g+h) d(P\otimes K)=\int g d(P\otimes K)+\int h d(P\otimes K)=I_P(g)+I_P(h),
        \end{align}
        where second equality is due to \cite[135F (b)]{Fremlin_1}, which applies since $g, h$ and $g+h$ are measurable and hence virtually measurable and the last equality stems from the above considerations.

        (iii) Let $\pi(x, z)=z$ be the coordinate projection. Since $(P\otimes K)(\pi^{-1}[B])=(P\otimes K)(\mathcal{X}\times B)= \int_{\mathcal{X}}K(B, x)P(dx)=PK(B)$ for all $B\in\Sigma_{\mathcal{Z}}$, the probability measure $PK$ is the pushforward measure of $P\otimes K$ under $\pi$. By the theorem of pushforward measures \cite[Theorem 19.1, Corollary 19.2]{Bauer_Measure_and_Integration_Theory}, $\int_{\mathcal{Z}}k \,dPK=\int_{\mathcal{X}\times\mathcal{Z}} k\circ \pi \, d(P\otimes K)$ if $k\geq 0$ or $k$ is $PK$-integrable. In the latter case also $k\circ \pi$ is $P\otimes K$-integrable. Now applying (i) to $k\circ \pi$, we obtain $\int_{\mathcal{Z}}k \,dPK=\int_{\mathcal{X}\times\mathcal{Z}} k\circ \pi \, d(P\otimes K)=\int_{\mathcal{X}}\int_{\mathcal{Z}}k(z) \, K(dz, x)P(dx)$. Applying the just proven fact to the non-negative measurable function $|k|$ likewise gives $\int_{\mathcal{Z}}|k| \,dPK=\int_{\mathcal{X}}\int_{\mathcal{Z}}|k(z)| \, K(dz, x)P(dx)$.
     \end{proof}

\begin{proposition}
\label{prop:restricted_density_equal_to_cond_exp}
    Let $(\Omega, \mathcal{A})$ and $(X, \mathcal{F})$ be measurable spaces and $\mathcal{C}\subseteq\mathcal{A}$ a sub-$\sigma$-algebra. Let $\mathsf{X}:\Omega\rightarrow X$ be an $\mathcal{A}$-$\mathcal{F}$-measurable function and $P, Q$ probability measures on $(\Omega, \mathcal{A})$ with $P\ll Q$. Then, $P\rvert_{\mathcal{C}}\ll Q\vert_{\mathcal{C}}$, $dP\rvert_{\mathcal{C}}/dQ\rvert_{\mathcal{C}}$ is $\mathcal{C}$-measurable and
    \begin{align}
        \mathbb{E}_Q\biggl[\frac{dP}{dQ}\bigg|\mathcal{C}\biggr]=\frac{dP\rvert_{\mathcal{C}}}{dQ\rvert_{\mathcal{C}}},\quad Q\textup{-a.s.},
    \end{align}
    where $P\rvert_{\mathcal{C}}$ is the restriction of $P$ to $\mathcal{C}$ defined by $P\rvert_{\mathcal{C}}(C)=P(C)$ for all $C\in\mathcal{C}$ (and likewise for $Q$).
\end{proposition}
\begin{proof}
    First, note that $Q\rvert_{\mathcal{C}}(\Omega)=Q(\Omega)=1$, hence $Q\rvert_\mathcal{C}$ is a probability measure and therefore in particular finite. For all $C\in\mathcal{C}$ we have
    \begin{align}
        P\rvert_\mathcal{C}(C)=P(C)=\int\limits_C\frac{dP}{dQ}dQ.
    \end{align}
    Therefore, $P\vert_{\mathcal{C}}\ll Q$ on $(\Omega, \mathcal{C})$. This implies that for any $C\in\mathcal{C}$ s.t. $Q\vert_{\mathcal{C}}(C)=Q(C)=0$, it holds that $P\rvert_\mathcal{C}=0$ and consequently, $P\rvert_{\mathcal{C}}\ll Q\rvert_{\mathcal{C}}$. Therefore, the Radon-Nikodym derivative $dP\rvert_\mathcal{C} / dQ\rvert_{\mathcal{C}}$ exists, is non-negative and $\mathcal{C}$-measurable. By definition of the Radon-Nikodym derivative, we have for all $C\in\mathcal{C}$
    \begin{align}
        P\rvert_{\mathcal{C}}(C)=\int\limits_C \frac{dP\rvert_{\mathcal{C}}}{dQ\rvert_{\mathcal{C}}}dQ\rvert_{\mathcal{C}} = \int\limits_C \frac{dP\rvert_{\mathcal{C}}}{dQ\rvert_{\mathcal{C}}}dQ.
    \end{align}
    On the other hand, 
    \begin{align}
        P\rvert_{\mathcal{C}}(C)=P(C)=\int\limits_C\frac{dP}{dQ}dQ,
    \end{align}
    thus, in total we obtain
    \begin{align}
        \int\limits_C \frac{dP\rvert_\mathcal{C}}{dQ\rvert_{\mathcal{C}}}dQ=\int\limits_C \frac{dP}{dQ} dQ\quad\textup{ for all }C\in\mathcal{C}.
    \end{align}
    We conclude that $dP\rvert_{\mathcal{C}}/dQ\rvert_{\mathcal{C}}$ is a version of the conditional expectation $\mathbb{E}_Q[dP/dQ|\mathcal{C}]$, that is, 
    \begin{align}
        \mathbb{E}_Q\biggl[\frac{dP}{dQ}\bigg|\mathcal{C}\biggr] = \frac{dP\rvert_{\mathcal{C}}}{dQ\rvert_{\mathcal{C}}}, \quad Q \textup{-a.s.}
    \end{align}
\end{proof}

\begin{lemma}
\label{lemma:DPI_gap_2}
Let $(\mathcal{X}, \Sigma_{\mathcal{X}})$ and $(\mathcal{Z}, \Sigma_{\mathcal{Z}})$ be measurable spaces and consider a Markov kernel $K:\Sigma_{\mathcal{Z}}\times\mathcal{X}\rightarrow [0, 1]$ and probability measures $P\ll Q$ on $(\mathcal{X}, \Sigma_{\mathcal{X}})$ and we define $PK:=\int_{\mathcal{X}}K(\cdot, x)P(dx)$ and likewise for $QK$. Let $\mathcal{Z}_0:=\{\frac{dPK}{dQK}>0\}$.
    \begin{itemize}
        \item[(i)] $PK\ll QK$
        \item[(ii)] $PK(\mathcal{Z}\setminus\mathcal{Z}_0)=0$
        \item[(iii)] $\frac{dP}{dQ}(x)K(\mathcal{Z}\setminus \mathcal{Z}_0, x) =0$ for $Q$-a.e. $x$. Thus, for $Q$-a.e. $x$, if $K(\mathcal{Z}\setminus\mathcal{Z}_0, x)>0$, then $\frac{dP}{dQ}(x)=0$.
    \end{itemize}
\end{lemma}
\begin{proof}
    (i) Let $B\in\Sigma_{\mathcal{Z}}$ be such that $QK(B)=0$. Then, $QK(B)=\int_{\mathcal{X}}K(B, x)Q(dx)=0$ and thus $K(B, x)=0$ for $Q$-a.e. $x$. Since $P\ll Q$, $K(B, x)=0$ holds also for $P$-a.e. $x$ and thus $PK(B)=\int_{\mathcal{X}}K(B, x)P(dx)=0$.\\
    (ii) $PK(\mathcal{Z}\setminus\mathcal{Z}_0)=PK(\{dPK/dQK=0\})=\int_{\{dPK/dQK=0\}}\frac{dPK}{dQK}dQK=0$.\\
    (iii) $\int_{\mathcal{X}}K(\mathcal{Z}\setminus\mathcal{Z}_0, x)\frac{dP}{dQ}(x)Q(dx)=\int_{\mathcal{X}}K(\mathcal{Z}\setminus\mathcal{Z}_0, x)P(dx)=PK(\mathcal{Z}\setminus\mathcal{Z}_0)=0$, where the last equality is due to part (ii). Thus, $K(\mathcal{Z}\setminus\mathcal{Z}_0, x)\frac{dP}{dQ}(x)=0$ for $Q$-a.e. $x$.
\end{proof}

\begin{proof}[Proof of proposition \ref{prop:DPI_gap_zero}]
\label{proof:prop:DPI_gap_zero}
    (iv)$\implies$ (i):\\
    The reverse kernel $Q_{X|\Tilde{X}=\Tilde{x}}$ maps $Q_{\Tilde{X}}$ to $Q_{X}$ via its definition and $P_{\Tilde{X}}$ to $Q_X$ by condition (v). Thus, the DPI for this kernel gives $D_f(P_X, Q_X)\leq D_f(P_{\Tilde{X}}, Q_{\Tilde{X}})$. The forward kernel $Q_{\Tilde{X}|X=x}$ gives the DPI $D_f(P_X, Q_X)\geq D_f(P_{\Tilde{X}}, Q_{\Tilde{X}})$ and thus we obtain equality.\\
    \\
    (i) $\implies$ (ii): Let $\mathcal{Z}_0:=\{dP_{\Tilde{X}}/dQ_{\Tilde{X}}>0\}$. Then by theorem \ref{theorem:DPIgap} and part (i), \\
    $\int_{\mathcal{X}}\int_{\Tilde{\mathcal{X}}}\mathbbold{1}_{\mathcal{Z}_0}(\Tilde{x})b_f(\frac{dP_X}{dQ_X}(x), \frac{dP_{\Tilde{X}}}{dQ_{\Tilde{X}}}(\Tilde{x}))Q_{\Tilde{X}|X=x}(d\Tilde{x}, x)Q_X(dx)=0$. \\
    On $\mathcal{X}\times \mathcal{Z}_0$, $b_f$ is defined by its usual formula, $b_f(u, v)=f(u)-f(v)-f'(v)(u-v)\geq0$ and thus from the dpi gap formula we obtain $b_f(\frac{dP_X}{dQ_X}(x), \frac{dP_{\Tilde{X}}}{dQ_{\Tilde{X}}}(\Tilde{x}))=0$, $Q_{X, \Tilde{X}}$-a.e. on this set. Since $f$ is strictly convex, $b_f(u, v)=0$ for $u\geq 0$ and $v>0$ if and only if $u=v$. Thus, $\frac{dP_X}{dQ_X}=\frac{dP_{\Tilde{X}}}{dQ_{\Tilde{X}}}$, for $Q_{X, \Tilde{X}}$-a.e. $(x, \Tilde{x})$. \\
    On $\mathcal{X}\times (\Tilde{\mathcal{X}}\setminus\mathcal{Z}_0)$, $\frac{dP_{\Tilde{X}}}{dQ_{\Tilde{X}}}=0$ the integrand of the DPI gap formula is zero because of the indicator function and thus the DPI gap formula doesn't give us any information. Denote $A=\{dP_X/dQ_X>0\}$ and $B=\Tilde{\mathcal{X}}\setminus \mathcal{Z}_0=\{dP_{\Tilde{X}}/dQ_{\Tilde{X}}=0\}$. On, $A\times B$, $Q_{X, \Tilde{X}}(A\times B)=\int_{\mathcal{X}}\mathbbold{1}_{A}(x)Q_{\Tilde{X}|X=x}(B)Q_X(dx)=0$. The last equality follows, since lemma \ref{lemma:DPI_gap_2} (iii) gives $dP_X/dQ_X(x) \, Q_{\Tilde{X}|X=x}(B)=0$ for $Q_X$-a.e. $x$, which implies together with $dP_X/dQ_X>0$ that $Q_{\Tilde{X}|X=x}=0$ for $Q_X$-a.e. $x\in A$. Thus, $Q_{X, \Tilde{X}}(A\times B)=0$. So together: $\frac{dP_X}{dQ_X}(x)=0=\frac{dP_{\Tilde{X}}}{dQ_{\Tilde{X}}}(\Tilde{x})$ for $Q_{X, \Tilde{X}}$-a.e. $(x, \Tilde{x})\in\mathcal{X}\times B=\mathcal{X}\times (\Tilde{\mathcal{X}}\setminus \mathcal{Z}_0)$.\\
    Combining both parts we have that for $N:=\{(x, \Tilde{x}):\frac{dP_X}{dQ_X}(x)\neq\frac{dP_{\Tilde{X}}}{dQ_{\Tilde{X}}}(\Tilde{x})\}$, $Q_{X, \Tilde{X}}(N)=0$ and hence $Q(\{\frac{dP_X}{dQ_X}(X)\neq\frac{dP_{\Tilde{X}}}{dQ_{\Tilde{X}}}(\Tilde{X})\})=Q_{X, \Tilde{X}}(N)=0$.\\
    \\
    (ii)$\implies$(iii): By lemma \ref{lemma:RadonNikodymDerivative_composed_with_X_is_the_condExpectation}, $\mathbb{E}[\frac{dP}{dQ}|\sigma(X)]=\frac{dP_X}{dQ_X}\circ X$, $Q$-a.s.. By (ii), then, $\mathbb{E}[\frac{dP}{dQ}|\sigma(X)]=\frac{dP_{\Tilde{X}}}{dQ_{\Tilde{X}}}\circ \Tilde{X}$, $Q$-a.s., which is $\sigma(\Tilde{X})$-measurable.\\
    \\
    (iii) $\implies$ (ii): Let $Z$ be a $[0, \infty)$-valued $\sigma(\Tilde{X})$-measurable version of $\mathbb{E}[\frac{dP}{dQ}|\sigma(X)]$. By the Doob-Dynkin lemma, there exists a measurable $h:\Tilde{\mathcal{X}}\to [0, \infty)$ such that $Z=h\circ \Tilde{X}$. By lemma \ref{lemma:RadonNikodymDerivative_composed_with_X_is_the_condExpectation}, we thus have $\frac{dP_X}{dQ_X}\circ X=\mathbb{E}[\frac{dP}{dQ}|\sigma(X)]=h(\Tilde{X})$, $Q$-a.e.. Then, using $\int_{\Omega}\frac{dP_X}{dQ_X}(X)\,\mathbbold{1}_{\Tilde{A}}(\Tilde{X})dQ=\int_{\mathcal{X}\times\Tilde{\mathcal{X}}}\frac{dP_X}{dQ_X}(x)\mathbbold{1}_{\Tilde{A}}(\Tilde{x})Q_{X, \Tilde{X}}(d(x, \Tilde{x}))=\int_{\mathcal{X}}\int_{\Tilde{\mathcal{X}}}\frac{dP_X}{dQ_X}(x)\mathbbold{1}_{\Tilde{A}}(\Tilde{x})Q_{\Tilde{X}|X=x}(dx)Q_{X}(x)=\int_{\mathcal{X}}Q_{\Tilde{X}|X=x}(\Tilde{A})P_X(dx)=P_{\Tilde{X}}(\Tilde{A})$, it follows that $\int_{\Tilde{A}}h(\Tilde{x})Q_{\Tilde{X}}(d\Tilde{x})=\int_{\Omega}\mathbbold{1}_{\Tilde{A}}(\Tilde{X}) h(\Tilde{X})dQ=\int_{\Omega}\frac{dP_X}{dQ_X}(X)\,\mathbbold{1}_{\Tilde{A}}(\Tilde{X})dQ=P_{\Tilde{X}}(\Tilde{A})$. Consequently, $h$ is a density of $P_{\Tilde{X}}$ w.r.t. $Q_{\Tilde{X}}$. It follows that $\frac{dP_X}{dQ_X}\circ X=\mathbb{E}[\frac{dP}{dQ}|\sigma(X)]=h(\Tilde{X})=\frac{dP_{\Tilde{X}}}{dQ_{\Tilde{X}}}\circ \Tilde{X}$, $Q$-a.s..\\
    \\
    (ii)$\implies$ (iv): $\int_{\Tilde{\mathcal{X}}}Q_{X|\Tilde{X}=\Tilde{x}}(A)P_{\Tilde{X}}(d\Tilde{x})=\int_{\Tilde{\mathcal{X}}}Q_{X|\Tilde{X}=\Tilde{x}}(A)\frac{dP_{\Tilde{X}}}{dQ_{\Tilde{X}}}(\Tilde{x})Q_{\Tilde{X}}(d\Tilde{x})=\int_{\Tilde{\mathcal{X}}}\int_{\mathcal{X}}\mathbbold{1}_{A}(x)\frac{dP_{\Tilde{X}}}{dQ_{\Tilde{X}}}(\Tilde{x})Q_{X|\Tilde{X}=\Tilde{x}}(dx)Q_{\Tilde{X}}(d\Tilde{x})=\int_{\mathcal{X}\times\Tilde{\mathcal{X}}}\frac{dP_{\Tilde{X}}}{dQ_{\Tilde{X}}}(\Tilde{x}) \mathbbold{1}_{A}(x)Q_{X, \Tilde{X}}(d(x, \Tilde{x}))=\int_{\Omega}\frac{dP_{\Tilde{X}}}{dQ_{\Tilde{X}}}(\Tilde{X}) \mathbbold{1}_{A}(X)dQ=\int_{\Omega}\frac{dP_{X}}{dQ_{X}}(X) \mathbbold{1}_{A}(X)dQ=P_X(A)$, where the second to last equality is due to (ii).
\end{proof}

\section{Appendix: Further remarks}
\section{Relative Interior}
\begin{remark}
\label{remark:Relative_Interior}
To see how pmf's are identified with vectors from $\mathbb{R}^n$, let $\mathcal{Y}=\{y_1, y_2, ..., y_n\}$ be a finite space and denote by $\Delta(\mathcal{Y})$ the set of all probability mass functions on $\mathcal{Y}$, that is, 
\begin{align}
    \Delta(\mathcal{Y})=\bigg\{p:\mathcal{Y}\rightarrow[0,1]\bigg|0\leq p(y_i)\leq 1, i=1, ...., n, \sum_{i=1}^n p(y_i)=1\bigg\}.
\end{align}
It is clear that the set $\Delta(\mathcal{Y})$ is convex. Since $p\in\Delta(\mathcal{Y})$ only assumes $n$ outputs, $p(y_1), ..., p(y_n)$, and furthermore they are subject to the constraints $0\leq p(y_i)\leq 1$ for all $i\in \{1, ..., n\}$ and $\sum_{i=1}^n p(y_i)=1$, we can define a bijection between $\Delta(\mathcal{Y})$ and $\Delta^{n-1}$, the probability simplex defined by
\begin{align}
    \Delta^{n-1}=\bigg\{p\in\mathbb{R}^n \bigg|0\leq p_i\leq 1, \sum_{i=1}^n p_i=1 \bigg\},
\end{align}
which is as well convex. We define the map $\Psi:\Delta(\mathcal{Y})\rightarrow \Delta^{n-1}$,
\begin{align}
    \Psi(p)=(p(y_1), ..., p(y_n)).
\end{align}
This map is bijective and affine with inverse map $\Psi^{-1}:\Delta^{n-1}\rightarrow \Delta(\mathcal{Y})$, given by $\Psi^{-1}(v)=p$, where $p$ is such that $p(y_i)=v_i$. Hence, in what follows we will simply identify probability mass functions $p,q$ on $\mathcal{Y}$ with vectors from $\Delta^{n-1}$.

     An issue with this, however, is that the Bregman divergence is defined on an open subset of $\mathbb{R}^n$, since the definition of the Bregman divergence contains a gradient. The problem now is that the probability simplex $\Delta^{n-1}$ as a subset of $\mathbb{R}^n$ has empty interior since its dimension is $n-1$, that means, any open ball from $\mathbb{R}^n$ cannot be fully contained in $\Delta^{n-1}$. Think of $\Delta^1$ which is the line connecting the points $(1, 0)$ and $(0,1)$. This is a 1-dimensional object embedded in the two dimensional vector space $\mathbb{R}^2$, whose open balls are 2-dimensional objects and therefore can never be contained in any line segment of $\Delta^1$. This problem arises relatively frequently in convex analysis, where it is circumvented by using the relative interior $\text{ri}(\Delta^{n-1})$. This is the topological interior of $\Delta^{n-1}$ when viewed as a subset of $\text{aff}(\Delta^{n-1})$, the smallest affine space containing $\Delta^{n-1}$. Formally the relative interior of a subset $M\subseteq\mathbb{R}^n$ is defined as
    \begin{align}
        \text{ri}(M):=\{x\in M: \textup{there exists } r>0, \textup{ such that } B_r(x)\cap\textup{aff}(M)\subseteq M\}.
    \end{align}
    So we take an open ball $B_r(x)$ from $\mathbb{R}^n$, centered at $x\in M$, that is, $B_r(x)=\{y\in\mathbb{R}^n:\|y-x\|<r\}$, and intersect it with $\textup{aff}(M)$. This is nothing else than an open ball in $\text{aff}(M)$, where $\text{aff}(M)$ is equipped with the subspace topology with respect to $\mathbb{R}^n$. More precisely, the subspace topology of $\text{aff}(M)$ induced by $\mathbb{R}^n$ is $\tau_{\text{aff}(M)}=\{\text{aff}(M)\cap U: U\in \tau_{\mathbb{R}^n}\}$ and $\text{ri}(M)\in \tau_{\text{aff}(M)}$, that is, the relative interior of $M$ is an open subset of $\text{aff}(M)$. Hence, the relative interior computes the interior of $M$ with respect to the subspace topology of $\text{aff}(M)$ instead of with respect to the topology of $\mathbb{R}^n$. It follows in particular that if $\text{aff}(M)=\mathbb{R}^n$, then $\text{ri}(M)=\text{int}(M)$. As a small remark, the relative interior is actually a special case of a more general concept in topology: Let $X$ be a topological space and $B\subseteq X$. Then, $V\subseteq B$ is called relatively open in $B$ if $V=B\cap U$, with $U$ being an open subset of $X$. That is, $V$ is relatively open in $B$ if $V\in\tau_{B}$, where $\tau_B$ is the subspace topology of $B$ induced by $X$. The interior of a subset $M\subseteq B$ relative to $B$ is the largest relatively open subset of $M$: $\text{int}_B(M)=\bigcup\{B\cap U: U\in\tau_B, B\cap U\subseteq M\}$. The relative interior is then simply the special case for $X=\mathbb{R}^n$ and $B=\text{aff}(M)$, that is, $\text{ri}(M)=\text{int}_{\text{aff}(M)}(M)$.

    In case of the probability simplex, its affine hull is
    \begin{align}
        \text{aff}(\Delta^{n-1})=\{p=\sum_{i=1}^n \lambda_i e_i:\sum_{i=1}^n \lambda_i=1\}=\{p\in\mathbb{R}^n|\sum_{i=1}^n p_i=1\},
    \end{align}
    where $e_i$, $i=1, ..., n$ are the standard basis vectors of $\mathbb{R}^n$. The relative intrior is
    \begin{align}
        \text{ri}(\Delta^{n-1})=\{p\in\mathbb{R}^n:0<p_i\leq1, \sum_{i=1}^n p_i=1\}.
    \end{align}
    This is an open subset of $\text{aff}(\Delta^{n-1})$, that is, it is an element of $\tau_{\text{aff}(\Delta^{n-1})}$, which is the subspace topology of $\text{aff}(\Delta^{n-1})$ with respect to $\mathbb{R}^n$. We have that $V\in \tau_{\text{aff}(\Delta^{n-1})}$ if for every $x\in V$, there exists $r>0$, such that $B_r(x)\cap \text{aff}(\Delta^{n-1})\subseteq V$. Note that $B_r(x)=\{y\in\mathbb{R}^n:\|y-x\|<r\}$ is an open ball from $\mathbb{R}^n$ and hence $B_r(x)\cap \text{aff}(\Delta^{n-1})=\{y\in\mathbb{R}^n:\|y-x\|<r\}\cap\{p\in\mathbb{R}^n|\sum_{i=1}^n p_i=1\}=\{y\in\mathbb{R}^n:\|y-x\|<r, \sum_{i=1}^n y_i=1\}$ is an open ball from $\text{aff}(\Delta^{n-1})$.

    The Bregman divergence is defined on an open subset $U$ of $\mathbb{R}^n$. However, as we have just stated, the open set that we want to actually work with, $\text{int}(\Delta^{n-1})$, is empty in $\mathbb{R}^n$. Thus, we work with $\text{ri}(\Delta^{n-1})$, which is non-empty but also not open in $\mathbb{R}^n$. In $\text{aff}(\Delta^{n-1})$, which is an affine space and hence parallel to a vector space, $\text{ri}(\Delta^{n-1})$ is non-empty and open. This parallel vector space, expressed in terms of $v\in\text{aff}(\Delta^{n-1})$ is given by $L=\text{aff}(\Delta^{n-1})-v=\{x\in\mathbb{R}^n:\sum_{i=1}^n x_i=0\}=\text{span}\{e_1-e_n,..., e_{n-1}-e_n\}$. It is just a tilted version of $\mathbb{R}^{n-1}$. For this reason it is obvious that $\text{aff}(\Delta^{n-1})$ and $\mathbb{R}^{n-1}$ are in one-to-one correspondence. More precisely we can define a homeomorphism, that is, a bijective continuous map with continuous inverse, $\Phi:\text{aff}(\Delta^{n-1})\rightarrow \mathbb{R}^{n-1}$, defined by
    \begin{align}
        \Phi(p_1, ..., p_{n})=(p_1, ..., p_{n-1}),
    \end{align}
    with inverse
    \begin{align}
        \Phi^{-1}(p_1, ..., p_{n-1})=(p_1, ..., p_{n-1}, 1-\sum_{i=1}^{n-1}p_i).
    \end{align}
    Homeomorphisms are the isomorphisms of topology because they and their inverses map open sets to open sets. Moreover, $\Phi$ is an affine map thus mapping convex sets to convex sets.

    Thus, we have constructed an affine homeomorphism $\Phi:\text{aff}(\Delta^{n-1})\rightarrow \mathbb{R}^{n-1}$ with $\Phi(\text{ri}(\Delta^{n-1}))=\{y\in \mathbb{R}^{n-1}:y_i>0, \sum_{i=1}^{n-1}y_i<1\}$ with $\Phi(\text{ri}(\Delta^{n-1}))$ being open and convex. Thus, if we write $B:\Delta^{n-1}\times\Delta^{n-1}\rightarrow [0, \infty)$ with $\Delta^{n-1}\subseteq \mathbb{R}^n$ for a Bregman divergence, then what is going on under the hood is that we evaluate $B$ on $\Phi(\text{ri}(\Delta^{n-1}))\times \Phi(\text{ri}(\Delta^{n-1}))$ with $\Phi(\text{ri}(\Delta^{n-1}))\subseteq\mathbb{R}^{n-1}$ open in $\mathbb{R}^{n-1}$, that is, $B:\textup{ri}(\Delta^{n-1})\times\textup{ri}(\Delta^{n-1})\rightarrow [0, \infty)$will stand for $B:\Phi(\text{ri}(\Delta^{n-1}))\times \Phi(\text{ri}(\Delta^{n-1}))\rightarrow [0, \infty)$.

    Finally we remark that $\Delta^{n-1}$, its affine hull and $\mathbb{R}^{n-1}$ are of dimension $n-1$, while, of course, $\mathbb{R}^n$ is of dimension $n$, which is precisely the reason that the simplex has empty interior in $\mathbb{R}^n$ (since every proper affine subspace of a normed vector space has empty interior).
\end{remark}





\vskip 0.2in
\bibliography{resources}

\end{document}